\documentclass{article}

\usepackage[main, final]{neurips_2026}
\usepackage{microtype}
\usepackage{amsmath,graphicx}
\usepackage{amssymb,amsfonts,amsthm}
\usepackage{mathrsfs}
\usepackage{mathtools}
\usepackage[mathscr]{eucal}
\usepackage{bbm}
\usepackage{bm}

\usepackage[dvipsnames]{xcolor}
\definecolor{darkgreen}{RGB}{9, 133, 9}
\usepackage{url}
\usepackage{hyperref}
\usepackage[capitalize,noabbrev]{cleveref}
\hypersetup{
    colorlinks,
    linkcolor={red!75!black},
    citecolor={blue!80!black},
    urlcolor={blue!80!black}
}
\usepackage{booktabs}
\usepackage{subcaption}

\usepackage{pgfplots}
\usetikzlibrary{pgfplots.groupplots}
\pgfplotsset{compat = 1.9}
\pgfkeys{/pgf/number format/.cd,1000 sep={}}
\pgfplotsset{
    NystromF1/.style={
        width=.6\linewidth,
        xlabel=$k$,
        height=3.75cm,
        xtick pos=left, ytick pos=left,
        xtick align=outside, ytick align=outside,
        every tick label/.append style={font=\tiny},
        ylabel shift = -5.75pt,
        ylabel style={font=\small},
        no markers,
    },
    NystromF1Cora/.style={
        NystromF1,
        xtick={2,25,50},
    },
    NystromF1Histogram/.style={
        NystromF1Cora,
        ylabel shift = -2pt,
        width=0.37\textwidth,height=4.1cm,
    },
    Histogram/.style={
        ybar,
        enlarge y limits=0.01,
        enlarge x limits={abs=0.6cm},
        legend style={at={(0.5,-0.15)}, anchor=north,legend columns=-1},
        symbolic x coords={$k=10$,$k=25$,$k=50$},
        xtick=data,
        xtick pos=left, ytick pos=left,
        xtick align=outside, ytick align=outside,
        every tick label/.append style={font=\small},
        ylabel shift = -5.25pt,
        ylabel style={font=\small},
        bar width=0.25cm,
        ymin=0, ymax=510,
    }
}

\usepackage{multicol}
\usepackage{multirow}
\usepackage{paralist, enumitem}

\usepackage{algorithm,algpseudocode}
\algnewcommand\algorithmicinput{\textbf{Input:}}
\algnewcommand\Input{\item[\algorithmicinput]}
\algnewcommand\algorithmicoutput{\textbf{Output:}}
\algnewcommand\Output{\item[\algorithmicoutput]}

\usepackage{thmtools, thm-restate}
\theoremstyle{plain}
\newtheorem{theorem}{Theorem}[section]
\newtheorem{proposition}[theorem]{Proposition}
\newtheorem{lemma}[theorem]{Lemma}
\newtheorem{corollary}[theorem]{Corollary}
\theoremstyle{definition}
\newtheorem{definition}[theorem]{Definition}
\newtheorem{assumption}[theorem]{Assumption}

\theoremstyle{remark}
\newtheorem{remark}[theorem]{Remark}
\Crefname{proposition}{Proposition}{Propositions}
\crefname{problem}{Problem}{Problems}
\Crefname{lemma}{Lemma}{Lemmas}
\Crefname{assumption}{Assumption}{Assumptions}

\usepackage{aliascnt}
\newaliascnt{problem}{equation}
\aliascntresetthe{problem}
\creflabelformat{problem}{#2\textup{#1}#3}
\crefrangeformat{equation}{eqs. #3(#1)#4--#5(#2)#6}

\makeatletter

\def\endproblem{\eqno \hbox{\@eqnnum}$$\@ignoretrue}
\makeatother

\makeatletter
\newif\ifinappendix
\inappendixfalse
\let\origappendix\appendix
\renewcommand{\appendix}{%
    \origappendix
    \inappendixtrue
}
\newcommand{\appendixtableofcontents}{%
    \section*{Appendix Contents}
    \begingroup
    \setcounter{tocdepth}{2}
    \@starttoc{atoc}
    \endgroup
}
\let\origsection\section
\RenewDocumentCommand{\section}{s o m}{%
    \IfBooleanTF{#1}
        {\IfNoValueTF{#2}{\origsection*{#3}}{\origsection*[#2]{#3}}}
        {%
            \IfNoValueTF{#2}{\origsection{#3}}{\origsection[#2]{#3}}%
            \ifinappendix
                \addcontentsline{atoc}{section}{\protect\numberline{\thesection}\IfNoValueTF{#2}{#3}{#2}}%
            \fi
        }%
}
\let\origsubsection\subsection
\RenewDocumentCommand{\subsection}{s o m}{%
    \IfBooleanTF{#1}
        {\IfNoValueTF{#2}{\origsubsection*{#3}}{\origsubsection*[#2]{#3}}}
        {%
            \IfNoValueTF{#2}{\origsubsection{#3}}{\origsubsection[#2]{#3}}%
            \ifinappendix
                \addcontentsline{atoc}{subsection}{\protect\numberline{\thesubsection}\IfNoValueTF{#2}{#3}{#2}}%
            \fi
        }%
}
\makeatother

\crefname{problem}{Problem}{Problems}
\crefname{algorithm}{Algorithm}{Algorithms}
\crefname{figure}{Figure}{Figures}
\crefname{proposition}{Proposition}{Propositions}
\crefname{appendix}{Appendix}{Appendix}

\usepackage[colorinlistoftodos,prependcaption,textsize=tiny,textwidth=20mm]{todonotes}
\usepackage{soul}

\usepackage{array}
\newcolumntype{H}{>{\setbox0=\hbox\bgroup}c<{\egroup}@{}} %

\newcommand{\cB}{\mathcal{B}}
\newcommand{\cC}{\mathcal{C}}
\newcommand{\cD}{\mathcal{D}}
\newcommand{\cE}{\mathcal{E}}
\newcommand{\cF}{\mathcal{F}}

\newcommand{\cO}{\mathcal{O}}

\newcommand{\cS}{\mathcal{S}}

\newcommand{\scalone}[1]{\langle \rangle}

\newcommand{\norm}[1]{\left\lVert {#1} \right\rVert}

\newcommand{\argmin}{\mathop{\mathrm{arg\,min}}}
\newcommand{\argmax}{\mathop{\mathrm{arg\,max}}}

\newcommand{\ip}[2]{\left\langle #1,#2\right\rangle}

\usepackage[utf8]{inputenc} %
\usepackage[T1]{fontenc}    %
\usepackage{hyperref}       %
\usepackage{url}            %
\usepackage{booktabs}       %
\usepackage{amsfonts}       %
\usepackage{nicefrac}       %
\usepackage{microtype}      %
\usepackage{xcolor}         %

\title{\ours: Adaptive Geometry-Aware Acceleration}

\author{%
  \parbox[t]{0.43\textwidth}{\centering\normalfont
    \textbf{Hanka Goralija}\thanks{Equal contribution.}\\
    EPFL (LIONS)\\
    \texttt{hanka.goralija@epfl.ch}
  }
  \And
  \parbox[t]{0.43\textwidth}{\centering\normalfont
    \textbf{Francesco Tonin}\footnotemark[1]\\
    EPFL (LIONS)\\
    \texttt{francesco.tonin@epfl.ch}
  }
  \AND
  \parbox[t]{0.43\textwidth}{\centering\normalfont
    \textbf{Kimon Antonakopoulos}\\
    UW Madison\\
    \texttt{kimwn84@gmail.com}
  }
  \And
  \parbox[t]{0.43\textwidth}{\centering\normalfont
    \textbf{Alp Yurtsever}\\
    Umeå University\\
    \texttt{alp.yurtsever@umu.se}
  }
  \AND
  Volkan Cevher\\
  EPFL (LIONS)\\
  \texttt{volkan.cevher@epfl.ch}
}

\usepackage{xspace}
\newcommand{\E}{\cE} %
\newcommand{\ours}{AcceleGrad\#\xspace}

\begin{document}

\maketitle

\begin{abstract}
Modern neural-network optimizers occupy a three-way design space:
online adaptivity, architecture-aware geometry, and acceleration.
We introduce \ours, an accelerated linear-coupling template that couples an adaptive anchor with a norm-induced sharp, mirror, or linear-minimization geometry branch.
The scalar-anchor specialization recovers the accelerated $\cO(1/K^2)$ rate for smooth convex objectives, while the diagonal-AdaGrad clipped-LMO training variant admits local $\mu$-Kurdyka--Lojasiewicz certificates: a generic conservative $\cO(K^{-1/4})$ rate and, in a SCION cross-entropy regime, a $\cO(K^{-1/3})$ last-iterate rate to a self-bounded mini-batch noise level.
On image classification and language modeling, the training variant improves over Euclidean AcceleGrad and remains competitive with recent non-Euclidean optimizers.
Using stochastic gradients directly in spectral oracles also reduces polar-computation time and optimizer overhead in practice.
\end{abstract}

\vspace{-3mm}
\section{Introduction}
\label{sec:introduction} \vspace{-2mm}

Modern neural-network optimizers sit inside a triangle of design choices:
adaptivity, geometry, and acceleration.
AdaGrad, RMSProp, and Adam adapt online to the observed gradient
stream~\citep{duchi2011adaptive,mcmahan2010adaptive,hinton2012neural,adam}.
Sign, spectral, and norm-constrained methods adapt a priori to the structure of
parameter blocks~\citep{carlson2015stochastic,bernstein2018signsgd,balles2020geometry,jordan2024muon,scion,clippedscion}.
Classical acceleration gives the optimal \(\cO(1/K^2)\) rate for smooth convex
optimization after \(K\) iterations~\citep{nesterov1983method}.

The dominant optimizers used in deep learning are not deployed with a smooth
convex \(\cO(1/K^2)\) guarantee.
At the same time, the methods that do carry the classical acceleration
certificate are usually Euclidean or rely on mirror maps that are not the
oracles used by current architecture-aware training methods~\citep{scion,clippedscion}.
Hence, we ask whether adaptive acceleration can be made compatible with the
geometries that modern, large-scale neural network training actually uses.

\looseness=-1
This work contends that linear coupling gives the right language for this
question.
It explains acceleration as the interaction of two different first-order
procedures: a local descent step and a global mirror or dual
step~\citep{AllenZhuOrecchia17}.
AcceleGrad couples two Euclidean updates with a shared scalar AdaGrad learning
rate: both the anchor and descent sequences move along the same gradient, only
with different coupling weights~\citep{levy2018onlineadaptivemethodsuniversality}.
It proves that scalar online adaptation is compatible with acceleration, but
not how to pair blockwise geometry with adaptive history.

The non-Euclidean training literature has a complementary gap.
The Muon, uSCION, and clipped SCION optimizers and related steepest-descent methods exploit norm
geometry and often perform well in large-scale
training~\citep{jordan2024muon,scion,clippedscion}.
They replace the Euclidean gradient direction by an architecture-aware oracle
direction.
This operation is useful for matrix layers, e.g., where spectral or
operator-norm directions can align with the block structure of the model.

\looseness=-1
In this work, we introduce \ours, an update template that provides adaptive acceleration with non-Euclidean geometries through linear coupling.
We introduce a geometry-aware branch, coupled with an adaptive anchor that learns scale online, and prove the resulting acceleration certificate for smooth convex objectives.
For neural networks, this means updating a matrix block according to how the
layer acts on activations, as opposed to by Euclidean geometry after
vectorization.
The adaptive branch regulates the contribution of gradient-based updates: it learns their scale online and accumulates the history to stabilize the coupling.

\looseness=-1
 We specialize the local theory to the
\emph{SCION-CE regime}, defined as the post-burn-in language-model cross entropy with one-hot
inputs, RMS-stabilized smooth layers, SCION~\citep{scion} block-operator constraints,
finite local reference loss \(f^\star\), and local \(\mu\)-KL growth.  This
specialization turns the noise and coupling terms into loss- and
architecture-aware quantities: cross entropy controls mini-batch noise,
adaptive clipping controls the AdaGrad trace, and SCION geometry controls the
adaptive-to-geometry width.

\looseness=-1
Following the local-window analysis of \citet{islamov2026rolebatchsize}, we assume
the post-burn-in trajectory has slack terms inside the SCION setting. 
Under these local conditions, the coupled Lyapunov
proof improves the last-iterate transient from \(K^{-1/4}\) to \(K^{-1/3}\),
with a loss- and architecture-aware floor that keeps the nonzero reference loss
explicit. 
\Cref{tab:nonconvex-rates} summarizes the resulting local non-convex rates.

\begin{table}[t]
\centering
\small
\setlength{\tabcolsep}{3pt}
\renewcommand{\arraystretch}{1.14}
\caption{Local non-convex guarantees for the diagonal-anchor clipped
linear-minimization-oracle (LMO) template.  Here
\(\delta_K=\mathbb E[f(y_K)-f^\star]\) is the expected loss gap at the final
iterate \(y_K\), relative to the possibly nonzero local reference loss
\(f^\star\).  \(K\) counts iterations, \(B\) is the mini-batch size,
\(\mu\) the local KL growth constant,
\(\sigma_{\rm g}\) the gradient-noise scale, and \(\nu_{\rm LM}\) the
architecture-dependent cross-entropy noise constant.  The feedbacks are the
current mini-batch gradient \(g_k\) or a momentum average \(\bar g_k\)
shared by both branches.
The sample budgets \(T=KB\) suffice for a target loss gap of order \(\varepsilon\);
\(\tilde\cO\) suppresses logarithmic factors.
}
\label{tab:nonconvex-rates}
\begin{tabular}{@{}
>{\raggedright\arraybackslash}p{0.20\linewidth}
>{\raggedright\arraybackslash}p{0.15\linewidth}
>{\raggedright\arraybackslash}p{0.32\linewidth}
>{\raggedright\arraybackslash}p{0.25\linewidth}@{}}
\toprule
Regime & Dual feedback & Local rates: \(\delta_K\lesssim\) & Token implication \\
\midrule
\(\mu\)-KL
&
stochastic gradient \(g_k\)
&
\(K^{-1/4}+
    \sigma_{\rm g}/(\mu\sqrt B)\)
&
\(\tilde\cO(\sigma_{\rm g}^2/(\mu^2\varepsilon^6))\)
\\
\addlinespace[2pt]
\(\mu\)-KL
&
shared momentum \(\bar g_k\)
&
\(K^{-1/4}+\sigma_{\rm g}/(\mu\sqrt B)\)
&
\(\tilde\cO(\sigma_{\rm g}^2/(\mu^2\varepsilon^6))\)
\\
\addlinespace[2pt]
\(\mu\)-KL + SCION-CE
&
stochastic gradient \(g_k\)
&
\(K^{-1/3}
    +\nu_{\rm LM}/(\mu^2B)
    +\sqrt{\nu_{\rm LM}f^\star}/(\mu\sqrt B)\)
&
\(\tilde\cO\!\left(\frac{\nu_{\rm LM}}{\mu^2}
(\varepsilon^{-4}+f^\star\varepsilon^{-5})\right)\)
\\
\addlinespace[2pt]
\(\mu\)-KL + SCION-CE
&
shared momentum \(\bar g_k\)
&
\(K^{-1/3}
    +\nu_{\rm LM}K^{-1/3}/(\mu^2B)
    +\sqrt{\nu_{\rm LM}f^\star}K^{-1/6}/(\mu\sqrt B)\)
&
\(\tilde\cO\!\left(\frac{\nu_{\rm LM}}{\mu^2}
(\varepsilon^{-3}+f^\star\varepsilon^{-4})\right)\)
\\
\bottomrule
\end{tabular}
\end{table}

Interestingly, \ours can use raw
feedback directly, invoking the spectral oracle with the current mini-batch gradient,
which is often low-rank in matrix layers.  
We also analyze the setting where raw feedback is replaced by the usual momentum estimator; in the SCION-CE regime, this setting reduces stochastic error over time,
but can increase the rank of the matrix passed to the spectral oracle.
Hence raw feedback is the practical choice and benefits from faster low-rank
orthogonalization~\citep{he2025lowrankorthogonalization}.

\vspace{-3mm}
\paragraph{Contributions.}
We make the following contributions.
\begin{itemize}[leftmargin=1.2em,itemsep=4pt,topsep=2pt,parsep=0pt]

    \item \textbf{A common template for adaptivity, geometry, and acceleration.}
    We introduce \ours, a linear-coupling framework that separates online adaptivity from the choice of update geometry.
    The anchor branch carries the AdaGrad-type adaptation.
    The geometry branch carries a norm-induced sharp operator.
    For smooth convex objectives, the accelerated
    \(\cO(K^{-2})\) rate is retained, up to the explicit norm-equivalence
    factor.

    \item \textbf{We prove the \(\mu\)-KL certificate.}
    For the diagonal-AdaGrad-anchor variant with clipped linear-minimization
    oracle (LMO) directions, we prove the conservative post-burn-in guarantee
    \(K^{-1/4}+\sigma_{\rm g}/(\mu\sqrt B)\), where \(K\) is the iteration
    count, \(B\) the mini-batch size, \(\sigma_{\rm g}\) the gradient-noise
    scale, and \(\mu\) the local KL growth constant.
    The clipped geometry builds on generalized norm
    clipping~\citep{clippedscion}; our local analysis additionally uses the
    adaptive anchor and iteration-dependent clipping schedules.

    \item \textbf{The SCION-CE local regime and noise lemma.}
    In the SCION-CE regime relevant for modern neural network training,
    we derive self-bounded mini-batch noise
    in the dual norm, with an architecture-aware constant
    \(\nu_{\rm LM}\) and explicit non-interpolating reference loss
    \(f^\star\).

    \item \textbf{A coupled Lyapunov analysis for SCION-CE.}
    Under post-burn-in local \(\mu\)-KL, standard mini-batch sampling,
    adaptive clipping, and the stated derivative and trajectory conditions,
    in the SCION-CE regime
    we certify the regularity needed by the diagonal Lyapunov analysis:
    self-bounded noise, adaptive trace control, and adaptive-to-geometry width
    control.  The resulting Lyapunov cancels the signed branch-interaction term
    and yields a last-iterate \(K^{-1/3}\) local rate to the self-bounded noise
    level with stochastic gradients; with momentum-based feedback, that noise
    level decays with \(K\).

    \item \textbf{Dual feedback with computational benefits.}
    In spectral layers, the geometry branch acts on the raw stochastic gradient rather than on a momentum-smoothed accumulator.
    Since mini-batch gradients can remain low-rank, this enables faster higher-accuracy polar-direction computation.
    We demonstrate the resulting optimizer on image classification and language modeling.
\end{itemize}

\paragraph{Related work}
Linear coupling explains acceleration by coupling a descent step with a mirror
or dual step~\citep{AllenZhuOrecchia17}.  AcceleGrad adds scalar AdaGrad
adaptation to this scheme and obtains universal convex guarantees without
knowing the smoothness scale~\citep{levy2018onlineadaptivemethodsuniversality}.
Our convex result keeps this scalar-anchor proof mechanism, but replaces the
mirror branch by an operator-aware non-Euclidean step, while also adding the diagonal adaptation.

Normed steepest descent and LMO training describe the geometry used in the
second branch~\citep{nesterov2012efficiency,carlson2015stochastic,spm,scion}.
uSCION uses norm LMOs, clipped SCION uses generalized
norm-clipping, and Muon orthogonalizes momentum accumulators in spectral
blocks~\citep{scion,clippedscion,jordan2024muon}.  Our raw-feedback variant
instead applies the spectral oracle to the current stochastic gradient, while
the momentum variant gives diminishing-noise guarantees at the cost of a
denser oracle input.

Our local non-convex analysis follows the residual \(\mu\)-KL view motivated by
the empirical local-regime evidence of \citet{islamov2026rolebatchsize}.  
The SCION-CE specialization adds the loss-specific part with cross entropy giving
self-bounded mini-batch noise and SCION geometry improving the constants, where
adaptive clipping controls the diagonal metric used by the coupling proof.
We defer additional comparisons with related work to
\Cref{app:related-work}.

\section{Preliminaries and \ours}
\label{sec:settings}

\paragraph{Notation and objective.}
Let \(\E\) be a finite-dimensional inner-product space with pairing
\(\ip{\cdot}{\cdot}\) and Euclidean norm
\(\norm{x}_2=\sqrt{\ip{x}{x}}\).  For a norm \(\norm{\cdot}\), write
\(\norm{g}_*:=\max_{\norm{u}\le1}\ip{g}{u}\) for the dual norm.  We study
\(\min_{x\in\E} f(x)\), with \(f(x)=n^{-1}\sum_{i=1}^n f_i(x)\) or the
corresponding stochastic objective.  The horizon is \(K\),
\([K]=\{0,\ldots,K-1\}\), the mini-batch size is \(B\), and
\(T=KB\) is the token/sample budget.  Expectations are denoted by
\(\mathbb E\).  In convex statements, \(x^\star\) is a minimizer and
\(\bar y_K=(\sum_{k=0}^{K-1}\alpha_k y_{k+1})/
(\sum_{k=0}^{K-1}\alpha_k)\) is the averaged output.  In local non-convex
statements, \(f^\star\) denotes a lower reference value in the analyzed basin and
\(\delta_K=\mathbb E[f(y_K)-f^\star]\).

\subsection{Problem and Parameterization}
\label{sec:problem-parameterization}

We use \(x\) for the decision variable throughout.  In the neural-network
specialization, \(x\) concatenates the trainable blocks
\(W^{(0)},\ldots,W^{(L)}\), with \(W^{(0)}\) the input/embedding block and
\(W^{(L)}\) the output projection.  For the neural-network statements, \(C_{\rm in}\) is the input
\(1\to{\rm RMS}\) radius, \(C_\infty/d\) is the output
\(1\to\infty\) radius at hidden width \(d\), and
\(C_{\rm sp}\) the common auxiliary spectral radius.  These are local-basin
radii.  The SCION-CE rates use the
corresponding block norm \(\norm{\cdot}_{\mathsf S}\) on updates and
\mbox{dual norm \(\norm{\cdot}_{\mathsf S,*}\) on gradients}.

\subsection{Basic Conditions}
\label{sec:basic-conditions}

We invoke the following two conditions.

\begin{definition}[Smoothness]
\label{def:smoothness}
A differentiable function \(f:\E\to\mathbb R\) is \(L\)-smooth with respect to
\(\norm{\cdot}\) if, for all \(x,y\in\E\),
\(f(y)\le f(x)+\ip{\nabla f(x)}{y-x}+(L/2)\norm{y-x}^2\).
\end{definition}

\begin{definition}[Local \(\mu\)-KL inequality]
\label{def:mukl}
Let \(\cS\subset\E\) be a local basin and let \(f^\star_{\cS}\) be the
reference value satisfying \(f(x)\ge f^\star_{\cS}\) on that basin.
A differentiable function \(f\) satisfies the
local \(\mu\)-Kurdyka--Lojasiewicz inequality on \(\cS\), with respect to
\(\norm{\cdot}\), if there exists \(\mu>0\) such that
\(\norm{\nabla f(x)}_*\ge\mu(f(x)-f^\star_{\cS})\) for all \(x\in\cS\).
When the basin is clear from context, we write \(f^\star\) for
\(f^\star_{\cS}\).
\end{definition}

\subsection{Geometry Oracles and Dual Feedback}
\label{sec:geometry-primitives}

The geometry branch uses norm-constrained LMOs.  For
\(\cD=\{u:\norm{u}\le1\}\), let
\(\operatorname{lmo}_{\norm{\cdot}}(g):=\argmin_{s\in\cD}\ip{g}{s}\).
Every selection \(s\in\operatorname{lmo}_{\norm{\cdot}}(g)\) satisfies
\(\norm{s}\le1\) and \(\ip{g}{s}=-\norm{g}_*\).
When the LMO is not unique, we fix a measurable selection \(s(g)\).

The scaled-LMO direction restores the dual magnitude:
\([g]^\sharp=\norm{g}_*s(g)\).
For a clipping threshold \(c\in(0,\infty]\), the clipped scaled-LMO direction is
given by
\begin{equation}
    q_c(g)
    :=
    \min\{\norm{g}_*,c\}s(g).
    \label{eq:clipped-scaled-lmo}
\end{equation}
The LMO gives the architecture-aware direction, the dual norm gives its
scale, and clipping caps this scale without changing the oracle direction; this
follows the generalized norm-clipping perspective of~\citet{clippedscion}.  When an
oracle is set-valued, statements hold for any measurable selection.

\begin{table}[t]
\centering
\small
\caption{Common geometry-oracle choices for the mirror branch.  The clipped row
uses the same linear minimization oracle (LMO) direction as the underlying norm and only caps the dual
magnitude.}
\label{tab:geometry-oracles}
\vspace{1mm}
\setlength{\tabcolsep}{3pt}
\renewcommand{\arraystretch}{1.12}
\begin{tabular}{@{}>{\raggedright\arraybackslash}p{0.14\textwidth}
>{\raggedright\arraybackslash}p{0.23\textwidth}
>{\raggedright\arraybackslash}p{0.36\textwidth}
>{\raggedright\arraybackslash}p{0.20\textwidth}@{}}
\toprule
Geometry & Norm ball & LMO direction & Dual magnitude \\
\midrule
Euclidean & \(\norm{u}_2\le1\) & \(-g/\norm{g}_2\) & \(\norm{g}_2\) \\
\(\ell_\infty\) sign & \(\norm{u}_\infty\le1\) & \(-\operatorname{sign}(g)\) & \(\norm{g}_1\) \\
Spectral & \(\norm{U}_{\mathcal S_\infty}\le1\) & \(-UV^\top\), \(g=U\Sigma V^\top\) & \(\norm{g}_{\mathcal S_1}\) \\
Column & \(\norm{U}_{1,2}\le1\) & normalized columns & \(\sum_j\norm{\operatorname{col}_j(g)}_2\) \\
Row & \(\norm{U}_{2,\infty}\le1\) & normalized rows & \(\sum_i\norm{\operatorname{row}_i(g)}_2\) \\
Clipped & any norm ball & \(q_c(g)\) in~\eqref{eq:clipped-scaled-lmo} & \(\min\{\norm{g}_*,c\}\) \\
\bottomrule
\end{tabular}
\end{table}

\Cref{tab:nonconvex-rates} describes two different approaches to the dual feedbacks as well.  The
raw-gradient method sends the current stochastic gradient
\(g_k=g(x_{k+1},\xi_k)\) to the geometry oracle, while the adaptive anchor uses
\(u_k=\operatorname{clip}_{G_{\rm ad}}(g_k)\).  In the local SCION-CE training
regime, we choose
\(G_{\rm ad}\) above the certified local sample-gradient bound, so this safeguard is
inactive on the analyzed window while still protecting the adaptive trace from
rare spikes.  The shared-momentum
variant first clips \(g_k\), then forms one EMA \(\bar g_k\), and sends
\(\bar g_k\) to both branches.  In the generic \(\mu\)-KL setting, this
substitution has no worst-case rate improvement over raw feedback; in the
SCION-CE setting, we can prove the
diminishing-floor bound in \Cref{tab:nonconvex-rates}.

\subsection{Basic \ours Template and the Acceleration Certificate}
\label{sec:template-convex}

The basic \ours is a two-branch linear-coupling template.  Each iteration forms
\[
    x_{k+1}=\tau_k z_k+(1-\tau_k)y_k,
    \qquad
    g_k=g(x_{k+1},\xi_k),
\]
then sends the same dual feedback to an adaptive anchor and a geometry branch:
\[
    z_{k+1}=z_k-\eta_z\alpha_kP_{k+1}^{-1}w_k,
    \qquad
    y_{k+1}=x_{k+1}+\eta_k^y q_k .
\]
\(P_{k+1}\) captures the scale from the gradient history and \(q_k\)
is a clipped-LMO direction.  The scalar-anchor specialization uses
the AcceleGrad scalar preconditioner~\citep{levy2018onlineadaptivemethodsuniversality}; the training specialization in
\Cref{sec:scion-ce-training} uses a diagonal AdaGrad anchor and clipped LMO
directions.  We use this branching throughout: the anchor branch learns scale and
the mirror branch carries the operator-aware non-Euclidean update.

\begin{theorem}[\ours acceleration certificate]
\label{thm:main-convex-compatibility}
Let \(f\) be convex and \(L\)-smooth with respect to a norm
\(\norm{\cdot}\), and let \(\chi\) satisfy
\(\norm{u}\le\chi\norm{u}_2\) for all \(u\).  Let \(\mathcal K\) be a compact
convex set containing a minimizer \(x^\star\), and assume
\(\sup_{z\in\mathcal K}\norm{z-x^\star}_2\le D\).  Consider the deterministic
scalar-anchor specialization of \ours, initialized at
\(x_0=y_0=z_0\in\mathcal K\), with weights
\(\alpha_k=\max\{1,(k+1)/4\}\), in which the AcceleGrad anchor update is
projected onto \(\mathcal K\), while the mirror branch uses the unclipped
sharp/scaled-LMO direction with the scalar AcceleGrad schedule in
\Cref{app:convex-acceleration-certificate}. A zero initial gradient returns
\(x_0\); otherwise the weighted average \(\bar y_K\) satisfies
\[
    f(\bar y_K)-f(x^\star)
    \le
    \cO\!\left(
        \frac{
            \chi^2LD^2
            \left(1+\log\left(1+\frac{\chi LD}{\norm{\nabla f(x_0)}_*}\right)\right)
        }{K^2}
    \right).
\]
\end{theorem}

This theorem provides an acceleration certificate for \ours.
All proofs are deferred to Appendix.
It recovers Euclidean
AcceleGrad when \(\norm{\cdot}=\norm{\cdot}_2\), and it shows that the mirror
branch can be made operator-aware without losing the classical accelerated
convex rate, up to the norm-equivalence factor in the proof.  The projection is
the same theoretical safeguard used in AcceleGrad~\citep{levy2018onlineadaptivemethodsuniversality}: it keeps the scalar-anchor iterates in \(\mathcal K\), ensuring
\(\norm{z_k-x^\star}_2\le D\).

\begin{remark}[Worst-case norm equivalence]
\label{rem:chi-square-worst-case}
The factor \(\chi^2\) is a worst-case norm-equivalence certificate and can be
large in dense adversarial instances.  
However, in the context of neural-network training, the effective geometry constants are often much smaller than the worst-case dimension bounds suggest.
Empirical local-window evidence in \citet{islamov2026rolebatchsize}, and the
low-stable-rank/nuclear-rank mechanism of
\citet{davis2026spectralgradientupdates}, both support that the effective geometry is much milder:
the spectral/operator geometry constants that matter along training
trajectories can be much smaller than worst-case dimension bounds indicate.
\end{remark}

In the sequel, we study the diagonal adaptation directly for non-convex training. %

\section{SCION-CE Mechanisms and Local Rates}
\label{sec:scion-ce-training}

We now specialize the training variant to language-model cross entropy.  The
parameter \(x\) concatenates the trainable blocks.  In the SCION-CE regime, the
untied input block uses \(1\to{\rm RMS}\) geometry, the output block uses
\(1\to\infty\) geometry, and auxiliary
matrix blocks use spectral/operator geometry, RMS normalization has a positive
denominator, activations are locally smooth, and the analyzed post-burn-in
basin satisfies local \(\mu\)-KL.  We keep the local reference loss
\(f^\star\ge0\) explicit and do not assume interpolation.

\subsection{Generic Local Baseline}
\label{sec:generic-mukl-main}

Before using the extra structure of cross entropy and SCION geometry, we provide
the generic local guarantee.  This result is useful as a baseline: it shows what
the clipped-LMO branch gives under the same residual \(\mu\)-KL viewpoint, but
before the loss, geometry, and adaptive clipping are used to improve the local
constants and the final-iterate transient.

\begin{theorem}[Generic local \(\mu\)-Kurdyka--Lojasiewicz training certificate]
\label{thm:main-generic-mukl}
Consider the diagonal-AdaGrad-anchor clipped-LMO training variant on a
post-burn-in local window of length \(K\).  Under the local
\(\mu\)-Kurdyka--Lojasiewicz inequality, smoothness, fixed-mini-batch
dual-noise, nonnegative-gap, and bounded-coupling assumptions of
\Cref{cor:mukl-bounded-rate}, use a fixed geometry threshold
\(c_k\equiv c\ge G_{\cS}\), where \(G_{\cS}\) bounds the true dual gradient
throughout the basin independently of \(K\), and choose
\(\eta^y\asymp K^{-1/2}\) under the step-size cap in that corollary. The
final local gap
\(\delta_K=\mathbb E[f(y_K)-f^\star]\) satisfies
\[
    \delta_K
    \le
    \cO\!\left(
        K^{-1/4}
        +
        \frac{\sigma_{\rm g}}{\mu\sqrt B}
    \right).
\]
\end{theorem}

This is the residual local KL viewpoint of
\citet{islamov2026rolebatchsize}, adapted here to the two-branch clipped-LMO
training dynamics.  The theorem still uses a fixed-mini-batch noise model, so
its floor is not specific to language modeling.  The next statements replace
that model by estimates that follow from the SCION-CE training geometry.

\subsection{SCION-CE Noise and Geometry Control}
\label{sec:scion-ce-noise-main}

In the following, we use the SCION-CE structure to strengthen the generic convergence guarantee by exploiting the loss structure and the geometry of the network.
We first derive a self-bounded mini-batch noise model in the SCION dual norm on a bounded region of parameter space satisfying the local smoothness assumptions.  
We then clip only the adaptive-branch feedback to control the diagonal metric learned by the AdaGrad anchor.

We keep the geometry branch on the raw gradient.  The LMO direction is scale
invariant, and the clipped scaled-LMO step controls the movement size
separately.  This separation preserves the fast spectral-oracle computation
while removing rare spikes from the adaptive scale estimate.

\paragraph{Why this SCION scaling.}
We measure activations in RMS units:
\(\norm{h}_{\rm RMS}:=\norm{h}_2/\sqrt d\) for \(h\in\mathbb R^d\).  
The SCION framework then assigns an operator norm to each parameter block according to how that
block acts on normalized activations~\citep{scion}.  This follows the broader
view that optimizer geometry should be tensor-role dependent~\citep{bernstein2024old}
and aligns with spectral scaling conditions for feature learning~\citep{yang2023spectral}.

We choose the input, auxiliary, and output norms by following how perturbations
affect the logits.  For one-hot inputs, the first layer only sees the selected
embedding row, so a row-wise RMS or \(\ell_\infty\)-compatible bound is the
natural input geometry; for dense image inputs, the analogous SCION choice is
spectral~\citep{scion}.  Auxiliary network blocks act on dense RMS-normalized hidden states, so we use
spectral \({\rm RMS}\to{\rm RMS}\) bounds to propagate perturbations.  

For the output projection, cross-entropy curvature is controlled by
the spread of logit perturbation, so SCION uses dimension-scaled
\(\ell_1\to\ell_\infty\) geometry for the last layer.
For hidden width \(d\), \(\norm{r}_1\le d\norm{r}_{\rm RMS}\),
so the Sign radius scales as \(C_\infty/d\).
This has a direct benefit for the CE loss:

\begin{theorem}[Last-layer \(\ell_1\to\ell_\infty\) control for CE]
\label{thm:main-last-layer-rms-infty}
Let \(\ell_y(z):=\log\sum_{c=1}^V\exp(z_c)-z_y\), let \(z(W)=Wr\) with \(r\in\mathbb R^d\), and assume
\(\norm{r}_{\rm RMS}\le \gamma\).  For every output-layer perturbation \(U\),
with
\(\norm{U}_{1\to\infty}:=\sup_{\norm{v}_1\le1}\norm{Uv}_\infty\),
\[
    D_{\ell_y}(z(W+U),z(W))
    \le
    \frac{d^2\gamma^2}{2}\norm{U}_{1\to\infty}^2 .
\]
Thus the cross-entropy curvature of the output block is controlled directly by
the \(\ell_1\to\ell_\infty\) norm, with no explicit vocabulary-size factor.
\end{theorem}

\begin{proof}
Write \(\delta=Ur\) and \(p=\operatorname{softmax}(z)\).  The CE Hessian is
\(\nabla^2\ell_y(z)=\operatorname{Diag}(p)-pp^\top\), so for any \(a\),
\[
    a^\top\nabla^2\ell_y(z)a
    =
    \operatorname{Var}_{c\sim p}(a_c)
    \le
    \frac14\operatorname{osc}(a)^2,
    \qquad
    \operatorname{osc}(a):=\max_c a_c-\min_c a_c .
\]
Integrating along the segment from \(z\) to \(z+\delta\) gives
\(D_{\ell_y}(z+\delta,z)\le \operatorname{osc}(\delta)^2/8\).  Since
\(\operatorname{osc}(\delta)\le2\norm{\delta}_\infty
\le2d\gamma\norm{U}_{1\to\infty}\), using \(\norm{r}_1\le d\norm{r}_{\rm RMS}\), the claim follows.
\end{proof}

This theorem is the loss-matched reason to use \(\ell_\infty\)-compatible
geometry on the output projection.  Muon-style layer splits often leave
input/output blocks to Adam-style updates while applying spectral updates to
auxiliary matrix blocks~\citep{jordan2024muon}.
In the SCION-CE scaling, the output projection is a geometry block because
\(\ell_\infty\) is the geometry seen by cross-entropy logits.

\begin{remark}[Output radius and margin]
The output radius also limits the margins the constrained class can express.
If \(\norm{W}_{1\to\infty}\le C_\infty/d\) and
\(\norm{r}_{\rm RMS}\le\gamma\), then
\(\norm{Wr}_\infty\le (C_\infty/d)\norm{r}_1\le\gamma C_\infty\);
hence any one-vs-rest logit margin is at most \(2\gamma C_\infty\).
Thus \(C_\infty\ge m/(2\gamma)\) is necessary to realize margin \(m\), but not
sufficient: the learned features must still align with the labels.  Increasing
the radius can lower the attainable \(f^\star\), while also increasing the
smoothness/noise constants below.
\end{remark}

\begin{theorem}[SCION cross-entropy self-bounded noise]
\label{thm:main-llm-noise}
On a SCION-bounded region with one-hot inputs, RMS normalization with
denominator lower bound \(\varepsilon_{\rm rms}\), bounded activation
derivatives, and output radius \(C_\infty/d\), assume the logit-derivative
and mini-batch moment conditions of
\Cref{ass:llm-logit-derivatives,ass:llm-minibatch}.
Write \(\Delta(x):=f(x)-f^\star\). With
\(\nu_{\rm LM}=\kappa_{\mathsf S}A_{\rm LM}^2/2\), where
\(A_{\rm LM}\) bounds the logit Jacobian and \(\kappa_{\mathsf S}\) is the
mini-batch type constant, the mini-batch gradient satisfies
\[
    \mathbb E\norm{g_B(x)-\nabla f(x)}_{\mathsf S,*}^2
    \le
    \frac{\nu_{\rm LM}}{B}
    \bigl(\Delta(x)+f^\star\bigr).
\]
If a margin \(m\) is realizable in the constrained basin, then
$
    f^\star\le V e^{-m}
$ for vocabulary size \(V\).
\end{theorem}

The SCION geometry and \(\varepsilon_{\rm rms}\) enter the constant
\(\nu_{\rm LM}\).
The SCION geometry controls the size of this noise constant through the logit-derivative and mini-batch moment bounds.
Bounded logits control the constants in the noise bound, whereas a small
reference loss \(f^\star\) requires an additional assumption, such as the
margin condition above.  The convergence bounds below retain an explicit
dependence on \(f^\star\).  The notation \(\Delta(x)+f^\star\) decomposes
\(f(x)\) as: the \(\Delta(x)\) part creates the multiplicative self-bounded-noise
floor, while the \(f^\star\) part creates the additive reference-loss floor.

\begin{proposition}[SCION-CE trace and width control]
\label{prop:main-scion-trace-width}
On the same local window, if the adaptive-branch feedback is clipped at
\(G_{\rm ad}\), then the diagonal AdaGrad trace satisfies
\[
    \operatorname{Tr}(D_{k+1})
    \le
    C_\delta+C_{\rm ad}\sqrt{d_{\rm eff}(k)}\,(k+1)^{3/2},
\]
where \(d_{\rm eff}(k):=(\sum_i\sqrt{a_i(k)})^2/\sum_i a_i(k)\le N_{\rm par}\)
measures the effective number of active coordinates and
\(a_i(k):=\sum_{t\le k}\alpha_t^2u_{t,i}^2\) is the accumulated weighted
squared clipped feedback in coordinate \(i\). Here \(N_{\rm par}\) counts
scalar parameters.
For the SCION product geometry, the
geometry-branch width
\(\omega_k:=\sup_{\norm{s}_{\mathsf S}\le1}\norm{s}_{D_{k+1}}^2\) obeys
\[
    \omega_k\le R_{\mathsf S}^2\operatorname{Tr}(D_{k+1})
\]
in the worst case.
More sharply, for an \(m\times n\) spectral block, the canonical partial
polar direction of an algebraic-rank-\(r\) gradient with incoherent singular
vectors has a trace bound that includes
the factor \(\mu_U\mu_V r^2/(mn)\).
This refines the width of the selected update. Here
\(C_\delta=\operatorname{Tr}(D_0)\), \(C_{\rm ad}\) is proportional to
\(G_{\rm ad}\), \(R_{\mathsf S}\) bounds oracle entries, and
\(\mu_U:=\frac mr\max_i\norm{U_{i,:}}_2^2\),
\(\mu_V:=\frac nr\max_j\norm{V_{j,:}}_2^2\) for polar factors \(U,V\).
Hence, adaptive clipping controls the AdaGrad trace, and SCION geometry controls
the squared AdaGrad norm of the clipped LMO update.
Clipping can be chosen inactive on the analyzed region given a local gradient bound.
\end{proposition}

\begin{remark}[Dimension constants in the path term]
This proposition separates two constants.  The AdaGrad trace is a property of
the clipped adaptive feedback and carries \(\sqrt{d_{\rm eff}}\).  
The SCION geometry then enters through the LMO width:
input-column and sign blocks use entrywise bounds, while low-rank incoherent spectral blocks can
be much narrower than the dense trace bound.  The \(K^{-1/3}\) exponent is
dimension-free, where the constant records both effective quantities.
The quantity \(d_{\rm eff}\) is trajectory-dependent; without an empirical or
problem-specific estimate, the worst-case certificate remains \(d_{\rm eff}\le N_{\rm par}\).
\end{remark}

\begin{remark}[Intuition for the Lyapunov proof]
The Lyapunov proof measures the distance between the two branches in the
diagonal AdaGrad metric.  Since this metric depends on accumulated squared
gradients, its growth must be controlled when bounding the SCION update.
Proposition~\ref{prop:main-scion-trace-width} provides the following control: adaptive clipping bounds the AdaGrad
trace, and SCION geometry bounds the update's squared AdaGrad norm in terms
of that trace.  These estimates control the contribution of the geometry
update to the recursion for the distance between the branches.
\end{remark}

\begin{remark}[Spike tolerance]
Adaptive clipping only requires
\(\mathbb E_k\norm{g_k-u_k}_{\mathsf S,*}\lesssim k^{-1/3}\).  Since
\(\tau_k\asymp k^{-1}\), this contributes only \(O(k^{-4/3})\), which is within
the residual budget.  Thus spikes of size \(k^{1/3}\) are harmless only when
they are sufficiently rare, for instance with conditional mass \(O(k^{-2/3})\).
\end{remark}

\subsection{Three Mechanisms: Noise, Trace, and Cancellation}
\label{sec:scion-ce-ledger}
The proof giving the \(K^{-1/3}\) exponent relies on three mechanisms beyond the AcceleGrad and SCION analyses.

First, cross entropy gives the
self-bounded noise model in \Cref{thm:main-llm-noise}, replacing the generic
variance \(\sigma_{\rm g}^2/B\) by a loss-dependent quantity.  Second,
adaptive clipping is applied only to the anchor feedback \(u_k\), so rare
gradient spikes do not dominate the AdaGrad trace in
\Cref{prop:main-scion-trace-width}; SCION product geometry then
converts the clipped-LMO path width into that same trace, with
explicit architecture and coordinate-width constants.

Third, our coupled Lyapunov function cancels the signed first-order branch
interaction.  It is built from the local gap plus a weighted diagonal-metric
branch distance and a predictable trace correction, with the distance coefficient chosen so that
\(\ip{g_k}{z_k-y_k}\) cancels between the objective recursion and the
branch-distance recursion.  After this cancellation, the remaining stochastic,
path, and metric-growth terms are controlled by the CE noise and adaptive trace
estimates above.  This makes it possible to improve the last-iterate transient from the
generic \(K^{-1/4}\) bound to \(K^{-1/3}\) on the certified local window.

\begin{remark}[Lyapunov perspective]
Our Lyapunov function combines the objective gap with the squared distance
between the adaptive and geometry anchors, measured in the diagonal AdaGrad
metric.  The coefficient of the distance term is chosen so that the signed
coupling terms cancel between the objective and distance recursions.
The remaining terms arising from metric growth and the clipped LMO update
are bounded by the AdaGrad trace estimates in
\Cref{prop:main-scion-trace-width}.
\end{remark}

\subsection{Algorithm and Local Rates}
\label{sec:scion-ce-alg-rates}

The resulting \ours optimizer keeps the branches as follows.
The adaptive anchor receives \(u_k=\operatorname{clip}_{G_{\rm ad}}(g_k)\), so
rare gradient spikes do not dominate the diagonal metric.  The geometry branch
receives the raw gradient \(g_k\), computes an LMO direction, and clips the dual norm magnitude.  This is the practical raw-feedback variant used in the
experiments.  In the following, \(\operatorname{clip}_{G_{\rm ad}}(g)
=\min\{1,G_{\rm ad}/\norm{g}_2\}g\), and
\(\Pi_{\mathcal X}^{D}\) denotes projection in the diagonal \(D\)-metric onto a
closed convex local feasible set \(\mathcal X\subseteq\cS\subseteq\E\).

\begin{algorithm}[t]
\caption{Diagonal \ours: AdaGrad anchor with clipped SCION geometry.}
\label{alg:accelegrad3}
\small
\begin{algorithmic}[1]
\State \textbf{Input:} \(K,x_0,\eta_z,\{\eta_k^y\},\{c_k\},G_{\rm ad},\delta>0,\mathcal X\)
\State \(y_0=z_0=x_0\), \(v_0=\delta^2\mathbf 1\)
\For{\(k=0,\ldots,K-1\)}
    \State \(\alpha_k=k+1\), $\tau_k = 1/\alpha_k$
    \State \(x_{k+1}=\tau_k z_k+(1-\tau_k)y_k\)
    \State sample \(g_k=g(x_{k+1},\xi_k)\), \(u_k=\operatorname{clip}_{G_{\rm ad}}(g_k)\)
    \State \(v_{k+1}=v_k+\alpha_k^2(u_k\odot u_k)\), \(D_{k+1}=\operatorname{diag}(\sqrt{v_{k+1}})\)
    \State \(z_{k+1}=\Pi_{\mathcal X}^{D_{k+1}}\!\left(z_k-\eta_z\alpha_kD_{k+1}^{-1}u_k\right)\)
    \State $s_k \in \operatorname{lmo}_{\norm{\cdot}_{\mathsf S}}(g_k)$, $m_k = \min\{\norm{g_k}_{\mathsf S,*},c_k\}$
    \State \(y_{k+1}=x_{k+1}+\eta_k^y m_k s_k\)
\EndFor
\State \textbf{Output:} \(y_K\)
\end{algorithmic}
\end{algorithm}

The projection is an optional proof safeguard as in the AcceleGrad bounded-set analysis.
The rate is certified on a post-burn-in window where the geometry
iterates remain in the local feasible set \(\mathcal X\) satisfying the SCION
norm bounds, and the branch displacement is bounded. When the raw anchor also
remains in \(\mathcal X\), the certified dynamics coincide with the raw updates.
Appendix~\ref{app:fw-averaging-variant} shows the feasibility and descent
guarantees for an active FW safeguard.

\begin{theorem}[SCION-CE last-iterate rate with raw feedback]
\label{thm:main-scion-ce-rate}
On a post-burn-in SCION-CE window, run \Cref{alg:accelegrad3}.
Assume local \(\mu\)-KL, the self-bounded cross-entropy noise conditions
above, and the trajectory and metric conditions of
\Cref{ass:telescoping-window}, with adaptive clipping satisfying
\eqref{eq:scion-ce-clipping-tail} in Appendix~\ref{app:telescoping-coupling}. Take
\(\eta_k^y=\eta_0(k+1)^{-2/3}\), \(c_k=c_0(k+1)^{-1/3}\), and
\(\mu\eta_0c_0/2>1/3\). Fix the entry index, initial gap, and metric bounds
independently of \(K,B\). Then the final gap satisfies
\[
    \mathbb E[f(y_K)-f^\star]
    \le
    \cO\!\left(
        K^{-1/3}
        +
        \frac{\nu_{\rm LM}}{\mu^2B}
        +
        \frac{\sqrt{\nu_{\rm LM}f^\star}}{\mu\sqrt B}
    \right).
\]
\end{theorem}

The \(K^{-1/3}\) term is the coupled Lyapunov transient, the term
\(\nu_{\rm LM}/(\mu^2B)\) is the multiplicative self-bounded-noise floor, and
the term involving \(f^\star\) is the additive reference-loss floor.  Equivalently, the latter is
as \(\sigma_\star/(\mu\sqrt B)\), with
\(\sigma_\star^2\le\nu_{\rm LM}f^\star\) in the direct cross-entropy specialization.

\begin{corollary}[SCION-CE token budget without interpolation]
\label{cor:main-token-budget}
For fixed local constants, including the initial gap and contraction
margin, the bound in \Cref{thm:main-scion-ce-rate} is \(O(\varepsilon)\)
with
\[
 K\asymp\varepsilon^{-3},\qquad
 B\asymp\max\left\{1,\frac{\nu_{\rm LM}}{\mu^2}
          \max\{\varepsilon^{-1},f^\star\varepsilon^{-2}\}\right\}.
\]
Consequently
\[
 T=\tilde O\!\left(\varepsilon^{-3}
   +\frac{\nu_{\rm LM}}{\mu^2}
       (\varepsilon^{-4}+f^\star\varepsilon^{-5})\right).
\]
\end{corollary}

\begin{theorem}[SCION-CE rate with shared momentum feedback]
\label{thm:main-scion-ce-momentum}
Run \Cref{alg:accelegrad3} under the SCION-CE noise conditions above
and the local conditions, initialization, and schedules of
\Cref{thm:scheduled-momentum-llm-scion}. Replace both feedback vectors
by the shared momentum estimator \(\bar g_k\), initialized at the start
of the local window, with \(1-\beta_K\asymp K^{-1/3}\). Then
\[
    \mathbb E[f(y_K)-f^\star]
    \le
    \cO\!\left(
        K^{-1/3}
        +
        \frac{\nu_{\rm LM}K^{-1/3}}{\mu^2B}
        +
        \frac{\sqrt{\nu_{\rm LM}f^\star}K^{-1/6}}{\mu\sqrt B}
    \right).
\]
Hence the fixed-mini-batch stochastic floor diminishes with \(K\), at the cost
of applying the clipped LMO to a potentially dense EMA direction.
\end{theorem}

The raw-feedback theorem results in a practical linear-algebra tool: the spectral
oracle sees the current mini-batch gradient. 
On the other hand, the momentum theorem gives the stochastic certificate reducing the floor with iterations, but it
may destroy the low-rank structure used by fast spectral routines.
The appendix also proves two separate schedule improvements:
\Cref{cor:revision-balanced-raw} gives an \(O(K^{-1/2})\) raw-feedback
transient, and \Cref{cor:momentum-longer-memory} gives \(O(K^{-1/3})\) at
fixed batch size with \(1-\beta_K\asymp K^{-2/3}\).

\section{Numerical Evidence}
\label{sec:experiments}

The experiments use the stochastic training specialization analyzed above:
diagonal AdaGrad anchor, clipped LMO geometry branch, and final-iterate output.
For image classification we use the spectral-to-spectral-to-sign
configuration; for language modeling we use the sign-to-spectral-to-sign
configuration, following~\citep{clippedscion}.  
We keep the training pipeline across optimizers and we tune the learning rate and method-specific radii under the same validation budget.
Hyperparameters are reported in~\Cref{app:hyperparameters}; experiments on smooth convex objectives are given in~\Cref{app:convex-smooth-matrix}.

\begin{figure}[!htb]
\centering
\begin{minipage}{\linewidth}
\captionsetup{type=figure}
    \centering
    \begin{subfigure}{0.315\linewidth}
        \centering
        \includegraphics[width=\linewidth]{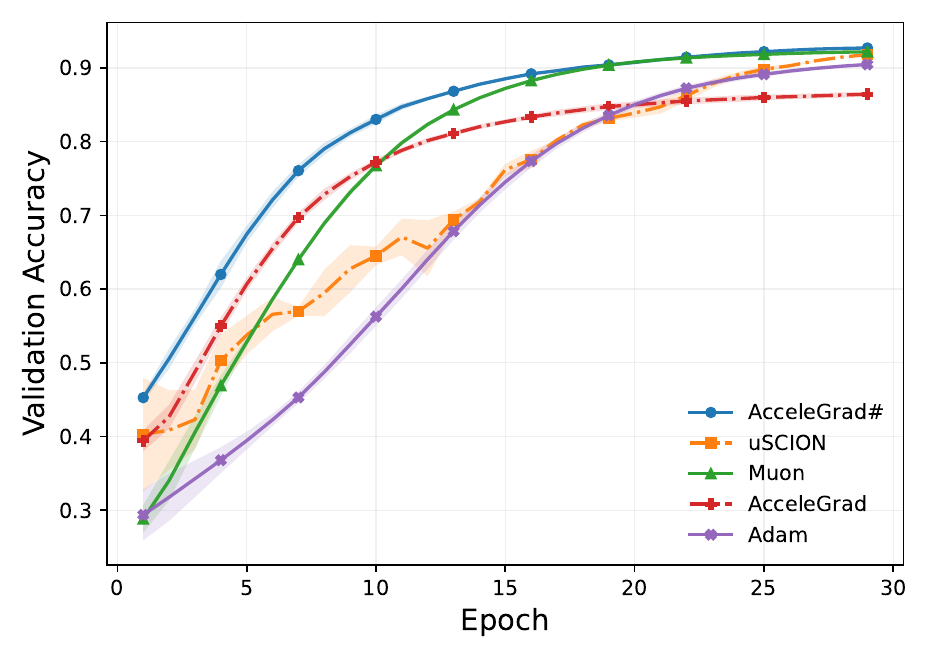}
        \caption{CIFAR accuracy \(\uparrow\).}
        \label{fig:airbench-cifar10-acc-volkan}
    \end{subfigure}
    \hfill
    \begin{subfigure}{0.315\linewidth}
        \centering
        \includegraphics[width=\linewidth]{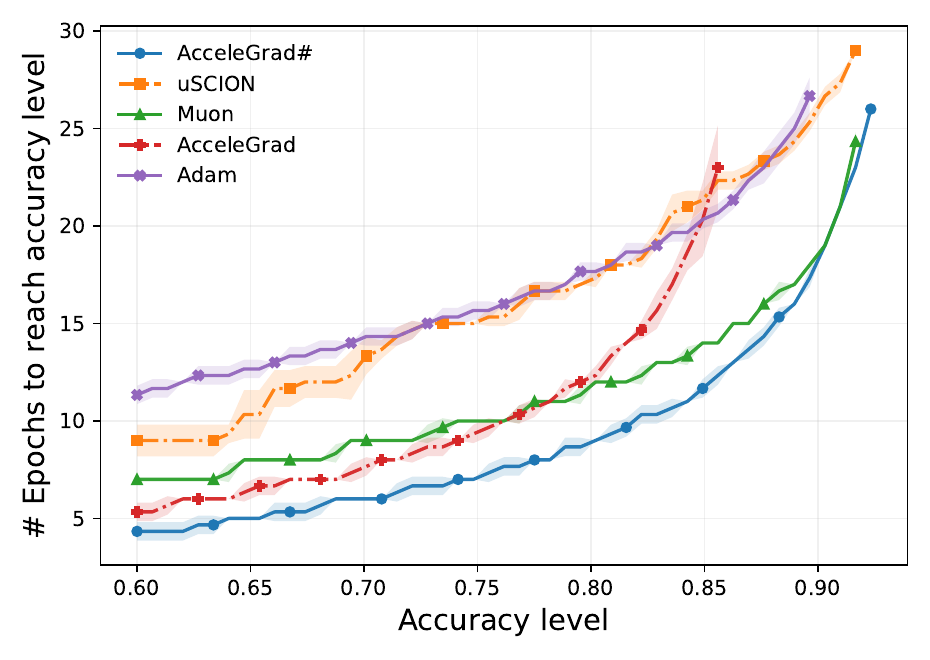}
        \caption{Epochs to target \(\downarrow\).}
        \label{fig:airbench-cifar10-epochs-volkan}
    \end{subfigure}
    \hfill
    \begin{subfigure}{0.315\linewidth}
        \centering
        \includegraphics[width=\linewidth]{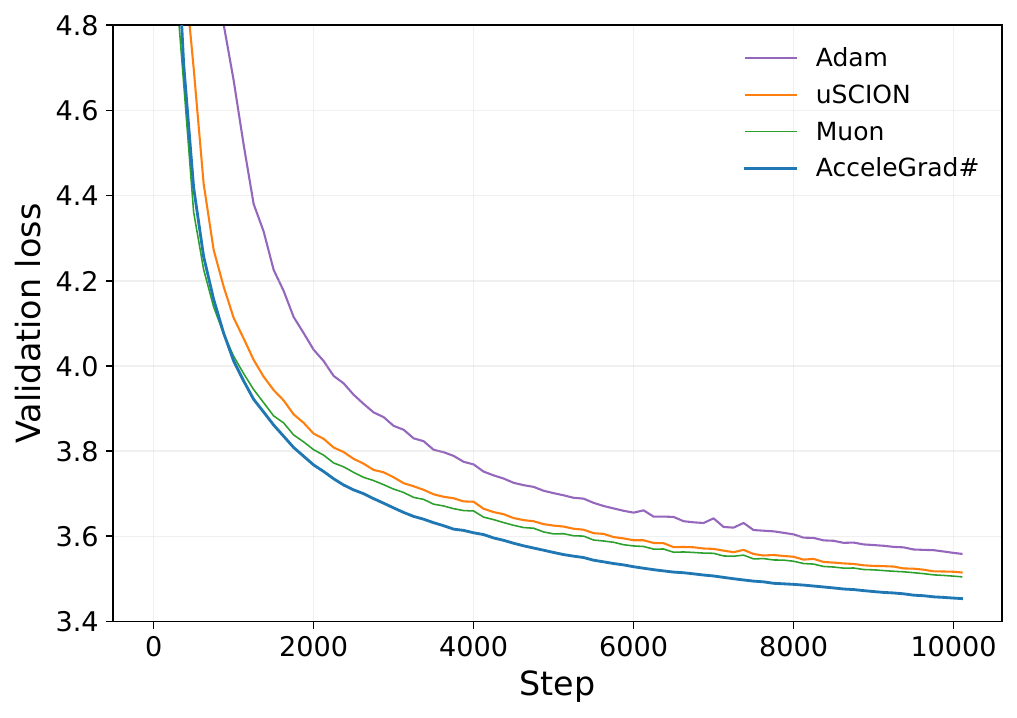}
        \caption{GPT validation loss \(\downarrow\).}
        \label{fig:nanogpt-volkan}
    \end{subfigure}
    \caption{\ours improves early optimization on image classification and is
    competitive with recent non-Euclidean optimizers in language modeling.}
    \label{fig:main-experiments-volkan}
\end{minipage}
\end{figure}

\paragraph{Image classification.}
On CIFAR-10 with a convolutional neural network, the non-Euclidean geometry branch improves the
early optimization behavior relative to Euclidean AcceleGrad and is competitive
with uSCION, Adam, and Muon.  
Replacing the Euclidean descent direction by a SCION geometry branch improves training behavior, showing improved early-stage optimization.

\begin{figure}[!htb]
\centering
\begin{minipage}[c]{0.44\linewidth}
    \captionsetup{type=figure,font=small,skip=4pt}
    \centering
    \includegraphics[width=\linewidth]{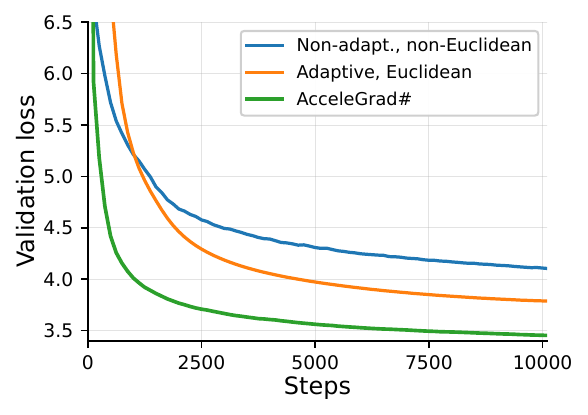}
    \caption{GPT ablation. \ours gives the best validation
    loss among the displayed runs.}
    \label{fig:gptas-ablation-adaptivity-geometry-volkan}
\end{minipage}
\hfill
\begin{minipage}[c]{0.54\linewidth}
\captionsetup{type=table,font=small,skip=4pt,singlelinecheck=false}
\centering
\caption{Raw-gradient efficiency. Target: Adam's final loss; speedup relative to uSCION.
}
\label{tab:gpt-efficiency-rebuttal-volkan}
\small
\setlength{\tabcolsep}{3pt}
\renewcommand{\arraystretch}{1.10}
\begin{tabular*}{\linewidth}{@{\extracolsep{\fill}}lccc@{}}
\toprule
Method & \shortstack{Seconds per\\100M tokens $\downarrow$}
       & \shortstack{Time to\\target (s) $\downarrow$}
       & \shortstack{Speedup\\$\uparrow$} \\
\midrule
Adam & 57.01 & 2,988.5 & $0.82\times$ \\
uSCION & 64.90 & 2,452.7 & $1\times$ \\
AcceleGrad & \textbf{56.46} & --- & --- \\
\ours & 58.26 & \textbf{1,599.3} & $\mathbf{1.53}\times$ \\
\bottomrule
\end{tabular*}
\par\vspace{7pt}
\caption{Validation loss on a 1B parameter nanoGPT model.}
\label{tab:nanogpt-1b}
\begin{tabular*}{\linewidth}{@{\hspace{12pt}\extracolsep{\fill}}cccc@{\hspace{12pt}}}
\toprule
Adam & Muon & uSCION & \ours \\
\midrule
3.1492 & 3.0995 & 3.0820 & \textbf{3.0787} \\
\bottomrule
\end{tabular*}
\end{minipage}
\end{figure}

\paragraph{Language modeling.}

\looseness=-1
We additionally evaluate on pretraining a GPT-2-type architecture~\citep{radford2019language} on FineWeb~\citep{penedo2024fineweb}.
The model uses a modernized configuration with rotary embeddings, RMSNorm instead of LayerNorm, and ReLU$^2$ activations.
\ours is competitive with SOTA non-Euclidean optimizers such as Muon.
\Cref{fig:gptas-ablation-adaptivity-geometry-volkan} isolates the key design choices: \ours outperforms both the Euclidean (AcceleGrad) and the non-adaptive baselines.
On the larger nanoGPT-1B~\citep{clippedscion}, \ours outperforms the other methods (\Cref{tab:nanogpt-1b}).

\paragraph{Raw-gradient spectral oracles.}
Raw gradients are often lower-rank compared to momentum accumulators (see~\Cref{app:low-rank-directions} for empirical demonstrations).
We exploit this by replacing Newton--Schulz computation~\citep{jordan2024muon} with a range sketch and small SVD~\citep{he2025lowrankorthogonalization}.
Unlike Muon, \ours factorizes the current gradient rather than the momentum term.
This faster oracle computation translates into practical training gains: 
on a 12-layer network, \ours processes 11.39\% more tokens than uSCION in the same amount of time and reaches the target validation loss of Adam with a 53.4\% speed-up  (\Cref{tab:gpt-efficiency-rebuttal-volkan}).

\section{Conclusion}
\label{sec:conclusion}

\ours combines online adaptivity, architecture-aware geometry, and acceleration
through linear coupling of an adaptive anchor with a norm-induced geometry branch.  The
deterministic scalar-anchor specialization retains the smooth convex
\(\cO(K^{-2})\) rate.  For the diagonal-AdaGrad training variant, the SCION-CE
analysis improves the generic local \(\cO(K^{-1/4})\) transient to
\(\cO(K^{-1/3})\) last-iterate decay toward a loss- and architecture-aware
mini-batch noise level.
The analysis combines self-bounded cross-entropy noise, adaptive trace control,
and Lyapunov cancellation of branch interactions, keeping the nonzero reference
loss explicit.  Raw
feedback can exploit low-rank gradients for faster spectral-oracle computation.
Image classification and language modeling experiments show gains over Euclidean
AcceleGrad and competitive performance against recent non-Euclidean optimizers.
In the GPT experiment, \ours reaches the target validation loss with speedups over uSCION, combining improved
optimization with lower spectral-oracle cost.

\section*{Acknowledgments}
LIONS-EPFL was supported  by the Swiss National Science Foundation (SNSF) under grant numbers 2000-1-240094 and 200021\_205011.
LIONS-EPFL was sponsored by the Army Research Office and was accomplished under Grant Number W911NF-24-1-0048.
LIONS-EPFL was supported under project ID \#37 as part of the Swiss AI Initiative, through a grant from the ETH Domain and computational resources provided by the Swiss National Supercomputing Centre (CSCS) under the Alps infrastructure.
F.T. and V.C. were supported as part of the “Swiss AI initiative” by a grant from the Swiss National Supercomputing Centre (CSCS) under project ID \#114 on Alps.
A.Y. was supported by the Wallenberg AI, Autonomous Systems and Software Program (WASP), funded by the Knut and Alice Wallenberg Foundation.

\bibliographystyle{plainnat}
\bibliography{ref_paper}

\clearpage
\appendix
\appendixtableofcontents

\section{Convex Acceleration Certificate}
\label{app:convex-acceleration-certificate}

This section proves \Cref{thm:main-convex-compatibility}.  The proof is the
AcceleGrad linear-coupling argument with one replacement: the descent branch
uses the sharp/scaled-LMO direction in the norm \(\norm{\cdot}\), while the
scalar anchor remains Euclidean.

Initialize \(x_0=y_0=z_0\in\mathcal K\).  If
\(\nabla f(x_0)=0\), return \(x_0\); convexity makes this point optimal.
Otherwise let \(G_0=\norm{\nabla f(x_0)}_*>0\), set \(H_0=G_0^2\), and use
\[
    H_{k+1}
    =
    G_0^2+\sum_{m=0}^k\alpha_m^2\norm{g_m}_*^2,
    \qquad
    \eta_k^z=\frac{2D}{\chi\sqrt{H_{k+1}}},
    \qquad
    \eta_k^y=\chi^2\eta_k^z,
\]
with the fixed AcceleGrad weights
\[
    \alpha_k=\max\{1,(k+1)/4\},\qquad \tau_k=1/\alpha_k.
\]
The two updates are
\[
\begin{aligned}
    z_{k+1}&=\Pi_{\mathcal K}\!\left(z_k-\eta_k^z\alpha_k g_k\right),\\
    y_{k+1}&=x_{k+1}+\eta_k^y\norm{g_k}_*s(g_k).
\end{aligned}
\]
Here \(\Pi_{\mathcal K}\) is Euclidean projection.  The geometry displacement
is zero when \(g_k=0\); otherwise every LMO selection has norm one.
This convex certificate analyzes the scalar-anchor specialization; the
diagonal training algorithm in \Cref{alg:accelegrad3} fixes
\(\alpha_k=k+1\) and is analyzed separately in the non-convex sections.

\begin{proof}[Proof of \Cref{thm:main-convex-compatibility}]
Let \(g_k=\nabla f(x_{k+1})\) and
\[
    x_{k+1}=\tau_kz_k+(1-\tau_k)y_k,
    \qquad
    v_{k+1}:=\tau_kz_{k+1}+(1-\tau_k)y_k .
\]
The projected Euclidean anchor step gives, for every \(u\in\mathcal K\),
\[
\begin{aligned}
    \alpha_k\ip{g_k}{z_k-u}
    &\le
    \alpha_k\ip{g_k}{z_k-z_{k+1}}
    -
    \frac{1}{2\eta_k^z}\norm{z_{k+1}-z_k}_2^2        \\
    &\quad+
    \frac{1}{2\eta_k^z}
    \left(\norm{z_k-u}_2^2-\norm{z_{k+1}-u}_2^2\right).
\end{aligned}
\]
Since \(x_{k+1}-v_{k+1}=\tau_k(z_k-z_{k+1})\), norm equivalence and
\(\eta_k^y=\chi^2\eta_k^z\) imply
\[
\begin{aligned}
    &\alpha_k\ip{g_k}{z_k-z_{k+1}}
    -
    \frac{1}{2\eta_k^z}\norm{z_{k+1}-z_k}_2^2        \\
    &\le
    \alpha_k^2
    \left(
        \ip{g_k}{x_{k+1}-v_{k+1}}
        -
        \frac{1}{2\chi^2\eta_k^z}\norm{x_{k+1}-v_{k+1}}^2
    \right).
\end{aligned}
\]
The last denominator is \(2\eta_k^y\).
By Fenchel duality for
\((2\eta_k^y)^{-1}\norm{\cdot}^2\), the sharp/scaled-LMO update is exactly the
maximizer of the last display:
\[
    y_{k+1}\in
    \argmax_y
    \left\{
        \ip{g_k}{x_{k+1}-y}
        -
        \frac{1}{2\eta_k^y}\norm{x_{k+1}-y}^2
    \right\}.
\]
Combining these inequalities with convexity,
\(x_{k+1}-z_k=(\alpha_k-1)(y_k-x_{k+1})\), and \(L\)-smoothness gives the
one-step linear-coupling inequality
\[
\begin{aligned}
    \alpha_k(f(y_{k+1})-f(u))
    &\le
    (\alpha_k^2-\alpha_k)(f(y_k)-f(y_{k+1}))        \\
    &\quad+
    \frac{1}{2\eta_k^z}
    \left(\norm{z_k-u}_2^2-\norm{z_{k+1}-u}_2^2\right)       \\
    &\quad+
    \frac{\alpha_k^2}{2}
    \left(L-\frac{1}{\eta_k^y}\right)
    \norm{y_{k+1}-x_{k+1}}^2 .
\end{aligned}
\]
Set \(u=x^\star\), \(F_k=f(y_k)-f(x^\star)\ge0\), and
\(\beta_k=\alpha_k(\alpha_k-1)\).  Write
\(S_K=\sum_{k=0}^{K-1}\alpha_kF_{k+1}\).
The chosen weights have \(\beta_0=0\) and
\(\beta_{k+1}-\beta_k\le\alpha_k/2\): the difference is zero on the
constant segment and \(\alpha_k/2-3/16\) on the affine segment.  Thus
\[
\begin{aligned}
    \sum_{k=0}^{K-1}\beta_k(F_k-F_{k+1})
    &=\sum_{k=0}^{K-2}(\beta_{k+1}-\beta_k)F_{k+1}
      -\beta_{K-1}F_K\\
    &\le S_K/2.
\end{aligned}
\]
Since \(1/\eta_k^z\) is nondecreasing and projection keeps
\(\norm{z_k-x^\star}_2\le D\), summation by parts gives
\[
\begin{aligned}
    \sum_{k=0}^{K-1}
    \frac{\norm{z_k-x^\star}_2^2-\norm{z_{k+1}-x^\star}_2^2}{2\eta_k^z}
    &\le \frac{D^2}{2\eta_{K-1}^z}\\
    &=\frac{\chi D}{4}\sqrt{H_K}.
\end{aligned}
\]
Put \(a_k=\alpha_k^2\norm{g_k}_*^2\).  The sharp step satisfies
\(\norm{y_{k+1}-x_{k+1}}=\eta_k^y\norm{g_k}_*\), so the signed final
term in the one-step bound sums to
\[
    2\chi^2LD^2\sum_{k=0}^{K-1}\frac{a_k}{H_{k+1}}
    -\chi D\sum_{k=0}^{K-1}\frac{a_k}{\sqrt{H_{k+1}}}.
\]
The scalar AdaGrad inequalities
\[
    \sum_{k=0}^{K-1}\frac{a_k}{H_{k+1}}
    \le\log\frac{H_K}{G_0^2},\qquad
    \sum_{k=0}^{K-1}\frac{a_k}{\sqrt{H_{k+1}}}
    \ge\sqrt{H_K}-G_0
\]
follow from \(1-t^{-1}\le\log t\) and
\[
    \frac{H_{k+1}-H_k}{\sqrt{H_{k+1}}}
    =(\sqrt{H_{k+1}}-\sqrt{H_k})
      \left(1+\frac{\sqrt{H_k}}{\sqrt{H_{k+1}}}\right).
\]
Combining the three sums yields
\[
    \frac{S_K}{2}
    \le\chi DG_0-\frac{3\chi D}{4}\sqrt{H_K}
      +2\chi^2LD^2\log\frac{H_K}{G_0^2}.
\]
To bound this expression, first note that global smoothness and global
optimality give
\[
    G_0^2\le2L\bigl(f(x_0)-f(x^\star)\bigr)
    \le L^2\norm{x_0-x^\star}^2
    \le\chi^2L^2D^2.
\]
The first inequality tests the smoothness model at
\(x_0+(G_0/L)s(\nabla f(x_0))\); the second tests it at \(x^\star\),
where the gradient is zero.  Thus \(G_0\le\chi LD\).
The preceding upper bound on \(S_K/2\), viewed as a function of
\(t=\sqrt{H_K}\ge G_0\), is maximized at \(t=16\chi LD/3\).  Consequently,
\[
    S_K\le8\chi^2LD^2\log\frac{16\chi LD}{3G_0}.
\]
Finally, \(\sum_{k=0}^{K-1}\alpha_k\ge K(K+1)/8\), so Jensen's
inequality gives the explicit estimate
\[
    f(\bar y_K)-f(x^\star)
    \le\frac{64\chi^2LD^2}{K(K+1)}
          \log\frac{16\chi LD}{3G_0},
\]
which implies the stated bound.  If \(L=0\) or \(D=0\), the initialized
point has zero gradient and is covered by the early return.
\end{proof}

\section{SCION-CE Proof Details}
\label{app:scion-ce-proof-details}

\subsection{SCION-CE Noise from SCION Bounds}
\label{sec:llm-ce-noise}

Cross entropy supplies a pointwise self-bounding inequality in the dual
norm used by the geometry oracle.  First-derivative bounds control the noise,
and second-derivative bounds control the optimization steps.  The output
radius bounds the logits, and a realizable margin gives an explicit
reference-loss certificate.

For a token input \(a_i\) and label \(y_i\in[V]\), write
\[
    f_i(x)=\ell_{\rm ce}(h_x(a_i),y_i),
    \qquad
    \ell_{\rm ce}(z,y)=\log\sum_{v=1}^V e^{z_v}-z_y,
    \qquad
    f(x)=\frac1n\sum_i f_i(x).
\]
We write the embedding map as
\(W^{(0)}\in\mathbb R^{d\times V}\), acting on a one-hot column; its transpose
is the usual stored embedding table.  The untied input block uses
\(1\to{\rm RMS}\) geometry, auxiliary blocks use \({\rm RMS}\to{\rm RMS}\)
operator geometry, and the output head uses dimension-scaled
\(\ell_1\to\ell_\infty\) geometry.  The corresponding normalized product
ball defines \(\norm{\cdot}_{\mathsf S}\), with dual
\(\norm{\cdot}_{\mathsf S,*}\).  For the listed matrix blocks this means
\[
    \norm{U}_{\mathsf S}
    =\max\!\left\{
       \frac{\norm{U^{(0)}}_{1\to{\rm RMS}}}{C_{\rm in}},
       \max_{1\le\ell<L}\frac{\norm{U^{(\ell)}}_{{\rm RMS}\to{\rm RMS}}}
                                 {C_{\rm sp}},
       \frac{d\,\norm{U^{(L)}}_{1\to\infty}}{C_\infty}
      \right\}.
\]
Any additional trainable blocks have explicitly specified normalized norms
in the same product.  The dual is the sum of the block support functions.

\begin{samepage}
\begin{assumption}[SCION-bounded LLM basin]
\label{ass:llm-scion-basin}
On the local basin \(\cS\), the following conditions hold.
\begin{enumerate}
    \item Token inputs are one-hot. The untied embedding and output matrices satisfy
    \[
        \norm{W^{(0)}}_{1\to{\rm RMS}}\le C_{\rm in},
        \qquad
        \norm{W^{(L)}}_{1\to\infty}\le C_\infty/d,
    \]
    where \(d\) is the hidden width presented to the output head.  Auxiliary
    matrices satisfy
    \(\norm{W^{(\ell)}}_{{\rm RMS}\to{\rm RMS}}\le C_{\rm sp}\).
    Rectangular blocks use their actual input and output RMS normalizations.
    \item The head is the linear map \(W^{(L)}r\), where \(r\) is the final
    RMS-normalized hidden vector.  Normalization denominators are
    \(({\rm RMS}(u)^2+\varepsilon_{\rm rms}^2)^{1/2}\), with
    \(\varepsilon_{\rm rms}>0\); coordinatewise normalization gains have
    maximum absolute value at most \(\gamma\).
    \item Activations are twice differentiable on the analyzed region, with
    bounded first and second derivatives.  Other trainable components and
    architecture-dependent operator bounds are included in the derivative
    constants of \Cref{ass:llm-logit-derivatives}.
    \item The reference value satisfies
    \(0\le f^\star\le\inf_{x\in\cS}f(x)\), and
    \[
        \norm{\nabla f(x)}_{\mathsf S,*}
        \ge \mu\bigl(f(x)-f^\star\bigr),
        \qquad x\in\cS .
    \]
\end{enumerate}
\end{assumption}
\end{samepage}

\begin{remark}[Input geometry and norm normalization]
\label{rem:scion-smoothness-geometry}
For one-hot inputs, the input constraint is
\[
    \norm{W^{(0)}}_{1\to{\rm RMS}}
    =\frac1{\sqrt d}\max_v\norm{W^{(0)}e_v}_2\le C_{\rm in}.
\]
Its LMO normalizes each gradient column to Euclidean radius
\(\sqrt d C_{\rm in}\), with a negative sign and zero output for a zero
column; the dual magnitude is
\(\sqrt d C_{\rm in}\sum_v\norm{G^{(0)}_{:,v}}_2\).
In the transposed stored table, these are normalized rows.
The output block uses the sign direction at radius \(C_\infty/d\).
For an \(m\times n\) auxiliary matrix,
\(\norm{W}_{{\rm RMS}\to{\rm RMS}}=\sqrt{n/m}\norm{W}_{\rm op}\),
so its spectral LMO has Euclidean operator radius
\(C_{\rm sp}\sqrt{m/n}\).  These radii specify both the dual magnitudes
and the diagonal-width constants used below.

The sign-input variant uses the entrywise input constraint
\(\norm{W^{(0)}}_{1\to\infty}\le C_{\rm in}\), which also gives
\(\norm{W^{(0)}e_v}_{\rm RMS}\le C_{\rm in}\). Its input LMO is
\(-C_{\rm in}\operatorname{sign}(G^{(0)})\), with dual magnitude
\(C_{\rm in}\norm{G^{(0)}}_1\), where the matrix \(\ell_1\) norm sums
the absolute entries. The following certificates apply to either product
norm with its corresponding derivative, type, KL, and width constants.
Setting \(C_{\rm in}=C_\infty\) recovers the common-radius
sign--spectral--sign normalization.
\end{remark}

\begin{lemma}[Derived logit cap]
\label{lem:llm-logit-cap}
Under \Cref{ass:llm-scion-basin},
\[
    \norm{h_x(a_i)}_\infty\le C_\infty\gamma,
    \qquad x\in\cS.
\]
\end{lemma}

\begin{proof}
The final hidden vector \(r_i(x)\) has RMS norm at most \(\gamma\), so
\[
    \norm{W^{(L)}r_i(x)}_\infty
    \le \frac{C_\infty}{d}\norm{r_i(x)}_1
    \le \frac{C_\infty}{d}\,d\gamma.
\]
\end{proof}

\begin{assumption}[Realizable bounded-logit margin]
\label{ass:llm-margin}
There exists \(x^\star\in\cS\) such that, for every training token,
\[
    h_{x^\star,y_i}(a_i)
    -\max_{v\ne y_i}h_{x^\star,v}(a_i)\ge m.
\]
Necessarily \(m\le2C_\infty\gamma\).
\end{assumption}

\begin{lemma}[Margin controls the reference loss]
\label{lem:llm-margin-fstar}
Under \Cref{ass:llm-scion-basin,ass:llm-margin},
\[
    f^\star\le\log\!\left(1+(V-1)e^{-m}\right)\le V e^{-m}.
\]
In particular, \(m\ge\log(V/\varepsilon_\star)\) implies
\(f^\star\le\varepsilon_\star\).
\end{lemma}

\begin{proof}
At the margin witness,
\[
    f_i(x^\star)
    =\log\!\left(1+\sum_{v\ne y_i}
        e^{h_{x^\star,v}(a_i)-h_{x^\star,y_i}(a_i)}\right)
    \le\log\!\left(1+(V-1)e^{-m}\right).
\]
Average over \(i\), use \(f^\star\le f(x^\star)\), and apply
\(\log(1+t)\le t\).
\end{proof}

\begin{remark}[Last-layer radius and attainable loss]
\label{rem:last-layer-radius-accuracy}
The logit cap \(M=C_\infty\gamma\) gives the per-token bounds
\[
    \log\!\left(1+(V-1)e^{-2M}\right)
    \le f_i(x)
    \le\log\!\left(1+(V-1)e^{2M}\right).
\]
A realizable margin \(m\ge\log(V/\varepsilon_\star)\), within the radius
scale \(m\le2C_\infty\gamma\), certifies
\(f^\star\le\varepsilon_\star\) by \Cref{lem:llm-margin-fstar}.
We retain \(f^\star\) explicitly in the stochastic rate.
\end{remark}

\begin{assumption}[Local logit derivatives in the SCION norm]
\label{ass:llm-logit-derivatives}
For each example, \(h_x(a_i)\) is twice differentiable on the analyzed region,
and finite constants \(A_{\rm LM},H_{\rm LM}\) satisfy
\[
    \operatorname{osc}\!\left(Dh_x(a_i)[u]\right)
        \le A_{\rm LM}\norm{u}_{\mathsf S},
    \qquad
    \operatorname{osc}\!\left(D^2h_x(a_i)[u,u]\right)
        \le H_{\rm LM}\norm{u}_{\mathsf S}^2
\]
for every \(x\in\cS\) and direction \(u\), where
\(\operatorname{osc}(z)=\max_v z_v-\min_v z_v\).
Every segment used below lies within the region where these bounds hold.
The constants include dependence on the architecture, depth, widths, context
length, block aggregation, component radii, and normalization parameters.
\end{assumption}

The component bounds in \Cref{ass:llm-scion-basin} provide the operator
bounds used to verify these derivatives for a specified architecture.
We keep \(A_{\rm LM}\) and \(H_{\rm LM}\) explicit, including all width,
depth, context, and normalization factors.

\begin{proposition}[Local SCION smoothness of per-token CE]
\label{prop:llm-ce-scion-smooth}
Under \Cref{ass:llm-logit-derivatives}, set
\[
    L_{\rm LM}:=\frac{A_{\rm LM}^2}{4}+2H_{\rm LM}.
\]
On every admissible segment from \(x\) to \(x+u\),
\[
    f_i(x+u)\le f_i(x)+\ip{\nabla f_i(x)}{u}
                         +\frac{L_{\rm LM}}2\norm{u}_{\mathsf S}^2,
\]
and
\[
    \norm{\nabla f_i(x+u)-\nabla f_i(x)}_{\mathsf S,*}
        \le L_{\rm LM}\norm{u}_{\mathsf S}.
\]
The upper-model inequality alone holds with the smaller constant
\(A_{\rm LM}^2/4+H_{\rm LM}\).
\end{proposition}

\begin{proof}
Let \(p=\operatorname{softmax}(h_x(a_i))\).  For logit directions \(v,w\),
\[
    \left|\operatorname{Cov}_{p}(v,w)\right|
        \le\frac14\operatorname{osc}(v)\operatorname{osc}(w),
    \qquad
    \left|\ip{p-e_{y_i}}{v}\right|
        \le(1-p_{y_i})\operatorname{osc}(v).
\]
The chain rule therefore gives
\[
    D^2f_i(x)[u,u]
    =\operatorname{Var}_{p}(Dh_x[u])
       +\ip{p-e_{y_i}}{D^2h_x[u,u]}
    \le\left(\frac{A_{\rm LM}^2}{4}+H_{\rm LM}\right)
       \norm{u}_{\mathsf S}^2.
\]
Integration proves the upper model.  In an arbitrary parameter norm,
polarization of the diagonal Hessian bound gives
\[
    \operatorname{osc}\!\left(D^2h_x[u,v]\right)
       \le2H_{\rm LM}\norm{u}_{\mathsf S}\norm{v}_{\mathsf S}.
\]
Combining this with the covariance bound controls
\(\left|D^2f_i(x)[u,v]\right|\) by
\(L_{\rm LM}\norm{u}_{\mathsf S}\norm{v}_{\mathsf S}\); integrating proves
the gradient-Lipschitz inequality.
\end{proof}

\begin{lemma}[Local gradient bound and adaptive trace]
\label{lem:llm-gradient-bound-trace}
Under \Cref{ass:llm-logit-derivatives}, one may take
\(G_{\rm LM}=A_{\rm LM}\) in
\[
    \norm{\nabla f_i(x)}_{\mathsf S,*}\le G_{\rm LM},
    \qquad x\in\cS.
\]
Let \(N_{\rm par}\) be the number of scalar parameter coordinates and set
\[
    \kappa_{2\leftarrow\mathsf S}
    :=\sup_{g\ne0}\frac{\norm{g}_2}{\norm{g}_{\mathsf S,*}}.
\]
For affine weights \(\alpha_t\le A_\alpha(t+1)\) and adaptive feedback
\(\norm{u_t}_2\le G_{\rm ad}\) for all accumulated steps,
\[
    \operatorname{Tr}(D_{k+1})
    \le \delta N_{\rm par}
       +C A_\alpha G_{\rm ad}\sqrt{d_{\rm eff}(k)}(k+1)^{3/2}.
\]
Here \(d_{\rm eff}(k)\le N_{\rm par}\) is defined in
\Cref{lem:adaptive-clipping-trace-growth}.  On a local CE window,
\(G_{\rm ad}\ge\kappa_{2\leftarrow\mathsf S}A_{\rm LM}\) makes adaptive
clipping inactive.  Earlier accumulated energy is included in the initial
trace if the bound is applied only after burn-in.
\end{lemma}

\begin{proof}
For a unit SCION direction \(u\), the chain rule yields
\[
    \left|\ip{\nabla f_i(x)}{u}\right|
    =\left|\ip{p-e_{y_i}}{Dh_x[u]}\right|
    \le(1-p_{y_i})A_{\rm LM}\le A_{\rm LM}.
\]
The same Euclidean bound
\(\kappa_{2\leftarrow\mathsf S}A_{\rm LM}\) holds for every average of
per-example gradients.  The trace estimate follows by applying
\Cref{lem:adaptive-clipping-trace-growth} to
\(v_{k+1}=v_0+\sum_{t\le k}\alpha_t^2(u_t\odot u_t)\).
\end{proof}

\begin{lemma}[Per-token self-bounding]
\label{lem:llm-per-token-self-bound}
Under the first-derivative bound in \Cref{ass:llm-logit-derivatives},
\[
    \norm{\nabla f_i(x)}_{\mathsf S,*}^2
       \le\frac{A_{\rm LM}^2}{2}f_i(x),
       \qquad x\in\cS.
\]
\end{lemma}

\begin{proof}
The preceding chain-rule calculation gives
\(\norm{\nabla f_i(x)}_{\mathsf S,*}\le A_{\rm LM}(1-p_{y_i})\).
For \(0<p\le1\),
\[
    2(1-p)^2\le-\log p,
\]
because the derivative of \(-\log p-2(1-p)^2\) is
\(-(2p-1)^2/p\le0\), and its value at \(p=1\) is zero.
Use \(f_i(x)=-\log p_{y_i}\) to obtain the pointwise bound.
\end{proof}

\begin{assumption}[Mini-batch type bound in the SCION dual norm]
\label{ass:llm-minibatch}
For \(B\) independent sampled examples at a fixed \(x\), the average
\(g_B(x)=B^{-1}\sum_{i\in\cB}\nabla f_i(x)\) is unbiased and satisfies
\[
    \mathbb E\norm{g_B(x)-\nabla f(x)}_{\mathsf S,*}^2
      \le\frac{\kappa_{\mathsf S}}B
             \mathbb E_i\norm{\nabla f_i(x)}_{\mathsf S,*}^2 .
\]
The constant \(\kappa_{\mathsf S}\) includes the geometry and distribution
dependence.
\end{assumption}

Finite-dimensional norm equivalence supplies a valid type constant for
each specified product geometry. \Cref{prop:ce-structural-certificate}
constructs this constant explicitly; distribution-specific estimates can
be substituted in the same noise bound.

\begin{proposition}[SCION-CE self-bounded noise condition]
\label{prop:llm-self-bounded-noise}
Under \Cref{ass:llm-logit-derivatives,ass:llm-minibatch}, let
\(\Delta(x)=f(x)-f^\star\) and
\[
    \nu_{\rm LM}:=\frac{\kappa_{\mathsf S}A_{\rm LM}^2}{2}.
\]
Then
\[
    \mathbb E\norm{g_B(x)-\nabla f(x)}_{\mathsf S,*}^2
       \le\frac{\nu_{\rm LM}}B\bigl(\Delta(x)+f^\star\bigr).
\]
Under \Cref{ass:llm-scion-basin,ass:llm-margin}, the right side is also bounded
by \(\nu_{\rm LM}\bigl(f(x)-f^\star+V e^{-m}\bigr)/B\).
\end{proposition}

\begin{proof}
Apply \Cref{lem:llm-per-token-self-bound} inside
\Cref{ass:llm-minibatch}, and average the losses:
\[
    \mathbb E\norm{g_B-\nabla f}_{\mathsf S,*}^2
    \le\frac{\kappa_{\mathsf S}A_{\rm LM}^2}{2B}f(x).
\]
Now use \(f(x)=\Delta(x)+f^\star\) and, when applicable,
\Cref{lem:llm-margin-fstar}.
\end{proof}

\begin{remark}[How the output radius enters the floor]
\label{rem:last-layer-radius-floor}
The output radius can change both attainable loss and the Jacobian constant.
The fixed-batch terms have the form
\[
    \frac{\nu_{\rm LM}}{\mu^2B}
       +\frac{\sqrt{\nu_{\rm LM}f^\star}}{\mu\sqrt B},
    \qquad
    \nu_{\rm LM}=\frac{\kappa_{\mathsf S}A_{\rm LM}^2}{2}.
\]
A larger \(C_\infty\) may allow a larger realizable margin, but can also
increase \(A_{\rm LM}\) or change the norm-dependent constants.  The margin
certificate bounds \(f^\star\) only when a witness exists.  We retain the
actual reference loss and all these constants in the general statement.
\end{remark}

\subsection{SCION-CE Local \texorpdfstring{\(\mu\)}{mu}-KL Consequence}
\label{sec:llm-mukl-consequence}

The conservative \(K^{-1/4}\) comparison uses a fixed geometry threshold
above a certified local gradient bound. Its quadratic descent is therefore
valid throughout the window.
The improved theorem in \Cref{app:telescoping-coupling} also permits
shrinking thresholds by treating clipped descent directly.

\begin{assumption}[Conservative SCION-CE window]
\label{ass:llm-mukl-window}
The length-\(K\) window remains in the basin of
\Cref{ass:llm-scion-basin,ass:llm-logit-derivatives}.  For this conservative
comparison only, \(u_k=g_k\) and
\[
    c_k\equiv c\ge A_{\rm LM}.
\]
The Jacobian bound gives \(\norm{\nabla f(x)}_{\mathsf S,*}\le A_{\rm LM}\)
on the entire basin. Local KL therefore implies
\(\mu\Delta_k\le A_{\rm LM}\le c\), independently of the achieved loss or
horizon. The bounded post-burn-in coupling conditions of
\Cref{cor:mukl-bounded-rate} hold, with their constants uniform on the window.
For the noise coefficient \(C\) in the proof below, choose
\(\eta^y\le\min\{\theta_{\rm orc}/L_{\rm LM},B/(C\nu_{\rm LM})\}\),
interpreting the second cap as infinity if \(\nu_{\rm LM}=0\).
Thus the scalar condition \(C\eta^y\nu_{\rm LM}/B\le1\) is a
step-size condition.
\end{assumption}

\begin{remark}[Clipping and the local certificate]
\label{rem:llm-clipping-burnin}
The conservative CE certificate uses a fixed threshold certified by the
local Jacobian bound. Geometry clipping remains available before this
window; the coupled theorem also treats active geometry clipping within
it.
\end{remark}

\begin{theorem}[Conservative SCION-CE local rate]
\label{thm:llm-self-bounded-rate}
Assume
\Cref{ass:llm-scion-basin,ass:llm-logit-derivatives,ass:llm-minibatch,ass:llm-mukl-window}.
Run \Cref{alg:accelegrad3} with fixed batch size \(B\) and
\(\eta^y\asymp K^{-1/2}\), subject to the preceding step-size caps.  With
\(\nu_{\rm LM}=\kappa_{\mathsf S}A_{\rm LM}^2/2\),
\[
    \mathbb E[f(y_K)-f^\star]
       \le\cO\!\left(K^{-1/4}
             +\frac{\nu_{\rm LM}}{\mu^2B}
             +\frac{\sqrt{\nu_{\rm LM}f^\star}}{\mu\sqrt B}\right).
\]
The constant includes the initial local gap and bounded-coupling constants.
\end{theorem}

\begin{proof}
The fixed-threshold perturbation argument of
\Cref{thm:mukl-fixed-batch-recursion}, with the variance bound from
\Cref{prop:llm-self-bounded-noise}, gives
\[
    \delta_{k+1}\le\delta_k-A\eta^y\delta_k^2
        +\frac{C\eta^y\nu_{\rm LM}}B\delta_k
        +\frac{C\eta^y\nu_{\rm LM}f^\star}B
        +C_{\rm alg}(\eta^y)^2+\frac{C_{\rm cpl}}K,
    \qquad A\asymp\mu^2.
\]
Here the query-to-\(y\) conversion is included in the bounded coupling term,
and \(\delta_k=\mathbb E\Delta_k\).  Apply
\Cref{lem:mukl-scalar-multiplicative-recursion}.  Its linear-noise and additive
fixed points give the two displayed batch terms; the remaining contributions
are \(O((\eta^yK)^{-1})\), \(O(\sqrt{\eta^y})\), and
\(O((\eta^yK)^{-1/2})\), with local constants fixed.  Substituting
\(\eta^y\asymp K^{-1/2}\) proves the claim.
\end{proof}

\begin{corollary}[Conservative target accuracy]
\label{cor:llm-token-budget}
With local and initial-gap constants fixed, the preceding bound is
\(O(\varepsilon)\) for
\[
    K\asymp\varepsilon^{-4},
    \qquad
    B\gtrsim\max\!\left\{1,\frac{\nu_{\rm LM}}{\mu^2\varepsilon},
                         \frac{\nu_{\rm LM}f^\star}{\mu^2\varepsilon^2}\right\}.
\]
Rounding \(B\) to an integer gives the sufficient budget
\[
    T=KB=\tilde\cO\!\left(\varepsilon^{-4}
          +\frac{\nu_{\rm LM}}{\mu^2}\varepsilon^{-5}
          +\frac{\nu_{\rm LM}f^\star}{\mu^2}\varepsilon^{-6}\right).
\]
These are accuracy exponents; the hidden transient constant may itself
depend on \(\mu\) and the basin parameters.
\end{corollary}

\begin{remark}[FW safeguard and the local dynamics]
\label{rem:fw-safeguard-acceleration}
Diagonal projection provides a comparison distance to every feasible
\(y_{k+1}\). For a centered norm ball, an optional FW step preserves
feasibility by averaging the query with an atom in that ball, with a
coefficient in \([0,1]\). The local raw-step rate applies on windows where
the raw updates satisfy the stated feasibility and branch-distance
conditions and these safeguards are inactive.
\end{remark}

\begin{remark}[Two branches, two roles]
\label{rem:two-branch-roles}
The geometry branch uses
\[
    q_k=m_ks_k,\qquad
    m_k=\min\{\norm{g_k}_{\mathsf S,*},c_k\},\qquad
    s_k\in\operatorname{lmo}_{\norm{\cdot}_{\mathsf S}}(g_k).
\]
It supplies the exact identity
\(\ip{g_k}{q_k}=-m_k\norm{g_k}_{\mathsf S,*}\), while its diagonal path is
bounded by
\[
    \norm{q_k}_{D_{k+1}}^2
       \le c_k^2\sup_{\norm{s}_{\mathsf S}\le1}\norm{s}_{D_{k+1}}^2.
\]
The input-column or input-sign, auxiliary spectral, and output sign blocks each contribute
their correctly normalized width.  Any sharper estimate for the actual
selected atom may be applied directly to this path term.

The adaptive branch forms
\[
    \widetilde z_{k+1}=z_k-\eta_z\alpha_kD_{k+1}^{-1}u_k,
    \qquad
    z_{k+1}=\Pi_{\mathcal X}^{D_{k+1}}(\widetilde z_{k+1}).
\]
For \(d_k=z_k-y_k\), projection bounds the new distance by that of
\((1-\tau_k)d_k-\eta_k^yq_k-\eta_z\alpha_kD_{k+1}^{-1}u_k\).
The weight \(1/(2\eta_z\alpha_k^2(1-\tau_k))\) turns its cross term into
\(-\tau_k\ip{u_k}{d_k}\).  This cancels the objective's signed coupling term
when \(u_k=g_k\); otherwise the clipped-away feedback leaves the explicitly
controlled mismatch.  The predictable trace potential in
\Cref{app:telescoping-coupling} then pays for changes in the diagonal metric.
\end{remark}

\begin{remark}[How the branches interact with cross entropy]
\label{rem:branches-ce-interaction}
The same SCION dual norm measures geometry descent, the local KL inequality,
and stochastic error.  Cross entropy provides
\[
    \norm{\nabla f_i(x)}_{\mathsf S,*}^2
       \le\frac{A_{\rm LM}^2}{2}f_i(x),
    \qquad
    \mathbb E\norm{g_B(x)-\nabla f(x)}_{\mathsf S,*}^2
       \le\frac{\nu_{\rm LM}}B\bigl(\Delta(x)+f^\star\bigr).
\]
These follow pointwise from the Jacobian and type bounds.
The second-derivative constant separately
controls smoothness errors.  The adaptive branch uses the same feedback to
build the diagonal history needed by the coupling certificate; its trace
constant includes the Euclidean norm conversion and accumulated coordinate
dimension.
\end{remark}

The conservative result gives a \(K^{-1/4}\) transient under its fixed
threshold and bounded-coupling assumptions. The predictable trace potential
in \Cref{thm:power-clipped-last-iterate} gives \(K^{-r}\) decay for
\(r\in\{1/3,1/2\}\), using \(\eta_k^y\asymp(k+1)^{-(1-r)}\) and
\(c_k\asymp(k+1)^{-r}\) under the stated contraction condition.
\Cref{thm:ce-target-rate} supplies the CE specialization.

\section{Extended Related Work}
\label{app:related-work}

\paragraph{Acceleration and linear coupling.}
The classical acceleration story begins with the heavy-ball
method~\citep{polyak1964some} and Nesterov's accelerated gradient
method~\citep{nesterov1983method}.  For smooth convex objectives, accelerated
gradient methods improve the basic first-order rate from \(\cO(1/K)\) to
\(\cO(1/K^2)\), matching the standard lower-bound
theory~\citep{nesterov2018lectures}.  We do not present this phenomenon as
ordinary momentum.  We follow the linear-coupling interpretation, where
acceleration arises by coupling a local descent step with a global mirror or
dual step~\citep{AllenZhuOrecchia17}.

\paragraph{Adaptive linear coupling.}
AcceleGrad adds an AdaGrad-style scalar rule to linear coupling and obtains
universal convex guarantees without prior knowledge of the smoothness
scale~\citep{levy2018onlineadaptivemethodsuniversality}.  This is the closest
convex ancestor of our scalar-anchor specialization.  The limitation is
geometric: AcceleGrad uses Euclidean updates and does not model the
norm-induced oracle directions now common in neural-network training.  \ours
keeps the scalar-anchor mechanism for the convex certificate, but replaces the
mirror branch by a non-Euclidean operator-aware step.

\paragraph{Online and architecture-aware adaptivity.}
AdaGrad, RMSProp, and Adam adapt from the observed gradient stream through
scalar or coordinatewise preconditioners~\citep{duchi2011adaptive,
mcmahan2010adaptive,hinton2012neural,adam}.  This is online adaptation.
Geometry-aware optimizers fix a norm or oracle before training, adapting
instead to the architecture of the parameter blocks~\citep{spm}.  Our
template separates these two forms: the anchor branch learns scale online,
while the geometry branch encodes the chosen norm.

\paragraph{Normed steepest descent and LMO training.}
Steepest descent through the sharp operator has a long convex optimization
history~\citep{nesterov2012efficiency,kelner2014almost}, with stochastic
spectral-norm geometry studied in~\citet{carlson2015stochastic}.  Recent
neural-network optimizers use sign, spectral, and modular norm geometries in
this spirit~\citep{bernstein2018signsgd,balles2020geometry,chen2023symbolic,
bernstein2024modular,jordan2024muon,scion}.  Algorithmically, our spectral
branch is closest to stochastic spectral descent: it applies the spectral
sharp/LMO map to the current stochastic gradient.  Muon~\citep{jordan2024muon}
takes a different layerwise hybrid route: Adam-style updates are used on
input/output and other non-hidden blocks, while orthogonalized spectral updates
are used on auxiliary matrix blocks.  Our shared-momentum variant is instead a
single dual-feedback hybrid: an Adam-style EMA drives the same clipped
SCION/LMO geometry in both branches.

\paragraph{SCION, clipping, and accelerated steepest descent.}
uSCION~\citep{scion} uses norm-based LMOs to obtain unconstrained
conditional-gradient training.  \ours uses the same LMO family in the geometry
branch and adds a linear-coupling certificate.  Generalized norm
clipping~\citep{clippedscion} couples steepest descent and conditional
gradients to obtain clipping under \((L_0,L_1)\)-smoothness; our local
training analysis uses the same clipped-LMO primitive together with a diagonal
adaptive anchor and iteration-dependent clipping schedules.
Adaptive-preconditioning analyses under anisotropic or matrix smoothness are
closely related: \citet{kovalev2025adaptivepreconditioning} gives a unified
analysis for AdaGrad-type preconditioning, connects DASGO with SCION, and
studies momentum acceleration.  Our coupled-Lyapunov argument uses a different
two-branch object because the adaptive preconditioner and the SCION geometry
oracle live in separate branches.
Accelerated steepest descent has also been studied in the deterministic
setting~\citep{nemirovskii1985optimal,bai2024faster}, including accelerated
\(\ell_p\) steepest descent for \(p\ge2\).  Our convex result is instead a
linear-coupling compatibility certificate for the non-Euclidean mirror branch,
and our main non-convex claims are local \(\mu\)-KL statements for the
diagonal-anchor clipped-LMO training variant.

\paragraph{Local non-convex certificates.}
The local \(\mu\)-KL viewpoint follows the residual recursion style of
\citet{islamov2026rolebatchsize}, who provide empirical evidence for such
local behavior in NanoGPT training.  We use this premise only after burn-in and
keep the coupling residuals explicit.  The SCION-CE specialization adds a
cross-entropy self-bounded noise model and a coupled Lyapunov argument that
uses the adaptive diagonal history; these ingredients are separate from the
basic convex acceleration certificate.

\section{Local \texorpdfstring{$\mu$}{mu}-KL Analysis}
\label{app:mukl-bst}

This appendix analyzes the diagonal-anchor optimizer in~\Cref{alg:accelegrad3}.
The stochastic non-convex result below keeps the nontrivial coupling weights of
the algorithm, but makes the resulting coupling defect explicit.  We first prove
a residual recursion that carries this defect as a visible term, and then
derive a fixed-mini-batch noise-floor rate under bounded post-burn-in coupling.
The
diagonal AdaGrad potential in~\Cref{lem:mukl-diag-adagrad-potential} is the
anchor tool for controlling the branch interaction.

All indices in this appendix are local-window indices.  More precisely, choose
an optimizer step \(k_{\rm loc}\), relabel \(y_{k_{\rm loc}}\) as \(y_0\), and
analyze the next \(K\) steps.  The preceding iterations are the burn-in phase.
The theorem assumes this window lies in the local basin, with entry index \(k_{\rm loc}\). Empirical support for such a local \(\mu\)-KL window in
NanoGPT training is reported by~\citet[Fig.~1]{islamov2026rolebatchsize}.

\subsection{Process and Local Quantities}

Let \(\cF_k\) denote the filtration before drawing \(\xi_k\), and write
\(\mathbb E_k[\cdot]=\mathbb E[\cdot\mid\cF_k]\).  The states and the
schedules \(\alpha_k,\tau_k,c_k,\eta_k^y\) are \(\cF_k\)-measurable, with
\(\alpha_k\ge1\), \(\tau_k=1/\alpha_k\), \(c_k\in(0,\infty]\), and
\(\eta_k^y>0\).  We assume \(\eta_z>0\), a positive initial diagonal
accumulator, and finiteness of the expectations used below.  The raw
local-window updates underlying~\Cref{alg:accelegrad3} are
\[
    x_{k+1}=\tau_k z_k+(1-\tau_k)y_k,\qquad
    g_k=g(x_{k+1},\xi_k),
    \qquad
    u_k=\operatorname{clip}_{G_{\rm ad}}(g_k),
\]
\[
    v_{k+1}=v_k+\alpha_k^2(u_k\odot u_k),\qquad
    z_{k+1}=z_k-\eta_z\alpha_k v_{k+1}^{-1/2}\odot u_k,
\]
where \(D_{k+1}=\operatorname{diag}(\sqrt{v_{k+1}})\), and
\[
    s_k\in\operatorname{lmo}_{\norm{\cdot}}(g_k),
    \qquad
    q_k=\min\{\norm{g_k}_*,c_k\}\,s_k,
    \qquad
    y_{k+1}=x_{k+1}+\eta_k^y q_k .
\]
The optional projected-anchor and FW safeguards are handled separately in
\Cref{app:fw-averaging-variant,app:telescoping-coupling}; on the certified
local windows used for the rates, the raw \(y\)-update is the active update.
The un-clipped generic statements below are recovered by taking
\(G_{\rm ad}=\infty\), or by choosing \(G_{\rm ad}\) above an almost-sure
Euclidean bound on the sampled gradients, so that \(u_k=g_k\) on the
analyzed window.
We keep the two step scales separate throughout this appendix.
The scalar \(\eta_z\) belongs to the diagonal AdaGrad anchor, while
\(\eta_k^y\) is the geometry-branch scale in the clipped LMO step.
The local non-convex certificate permits separate branch scales; the
anchor scale enters through the coupling-defect condition.
If the LMO is not unique, we fix any measurable selection as a function of
\(g_k\); the inequalities below hold pointwise for every such selection. We use
\[
    \phi_c(r):=\min\{r^2,cr\},
    \qquad
    \psi_c(u):=\phi_c(\mu u)=\min\{\mu^2u^2,c\mu u\},\qquad r,u\ge0.
\]
At \(c=\infty\), these are \(\phi_\infty(r)=r^2\) and
\(\psi_\infty(u)=\mu^2u^2\), including at zero.
When clipping is inactive, \(\phi_c(\norm{\nabla f}_*)\) is the
squared-gradient term used in the standard local \(\mu\)-KL recursion. When
clipping is active, the recursion uses linear-gradient drift above the
threshold and squared-gradient drift below it.

\begin{assumption}[Local smoothness and \(\mu\)-KL]
\label{ass:mukl-local}
The local basin \(\cS\) contains the query points and both branches throughout
the analyzed window, almost surely.  The finite reference value satisfies
\(f^\star\le\inf_{x\in\cS}f(x)\).  In particular,
\(\Delta_k:=f(y_k)-f^\star\ge0\).
On \(\cS\), \(f\) is \(L\)-smooth with respect to \(\norm{\cdot}\), with
\(L>0\), and its gradient is \(L\)-Lipschitz from
\(\norm{\cdot}\) to \(\norm{\cdot}_*\):
\[
    \norm{\nabla f(x)-\nabla f(y)}_*
    \le
    L\norm{x-y},
    \qquad x,y\in\cS.
\]
Moreover, \(f\) satisfies the local \(\mu\)-KL inequality
from~\Cref{def:mukl}:
\[
    \norm{\nabla f(x)}_*
    \ge
    \mu\bigl(f(x)-f^\star\bigr),
    \qquad x\in\cS.
\]
\end{assumption}

The locality and moment assumptions hold under the actual probability law
of the displayed dynamics. A verified basin-radius bound supplies one route
to the locality premise.

\begin{lemma}[Clipped LMO under gradient perturbations]
\label{lem:mukl-clipped-lmo-perturbation}
Let \(h,g\in\E\), \(c\in(0,\infty]\), \(e=g-h\),
\(r=\norm{h}_*\), \(\delta=\norm{e}_*\), and \(m_h=\min\{r,c\}\).
For any measurable LMO selection, put
\(q_c(g)=\min\{\norm{g}_*,c\}s(g)\) and
\(\phi_c(r)=r\min\{r,c\}\).  Then
\[
\begin{aligned}
    \ip{h}{q_c(g)}
    &\le-\phi_c(r)+3m_h\delta+\delta^2
     \le-\phi_c(r)+3r\delta+2\delta^2,\\
    \norm{q_c(g)}^2
    &\le\phi_c(r)+2m_h\delta+\delta^2.
\end{aligned}
\]
In particular, for \(\epsilon\in(0,1)\),
\[
    \ip{h}{q_c(g)}
    \le-(1-\epsilon)\phi_c(r)
       +\left(1+\frac{9}{4\epsilon}\right)\delta^2.
\]
The following bound also preserves the clipping scale in the perturbation:
\[
    \ip{h}{q_c(g)}
    \le-\frac14\phi_c(r)+24\min\{\delta^2,c\delta\}.
\]
For \(c=\infty\), the minimum in the last display is interpreted as
\(\delta^2\), including at \(\delta=0\).
\end{lemma}

\begin{proof}
Set \(t=\norm{g}_*\) and \(m=\min\{t,c\}\).  LMO optimality gives
\(\ip{g}{s(g)}=-t\), \(\norm{s(g)}\le1\), and therefore
\[
    \ip{h}{q_c(g)}\le-\phi_c(t)+m\delta.
\]
Since \(|t-r|\le\delta\), we have \(m\le m_h+\delta\).  Moreover,
\(\phi_c(r)-\phi_c(t)\le2m_h\delta\): it is nonpositive when
\(t\ge r\), while on \([0,r]\) the increasing function \(\phi_c\) has
slope at most \(2m_h\).  These facts prove the first bound.  Also
\[
    \norm{q_c(g)}^2\le m^2
    \le(m_h+\delta)^2
    \le\phi_c(r)+2m_h\delta+\delta^2.
\]
Young's inequality and \(m_h^2\le\phi_c(r)\) give the bound with
\(\epsilon\).

For the final bound, if \(\delta<r/4\), then
\(\ip{h}{s(g)}\le-r+2\delta<-r/2\) and \(m\ge3m_h/4\), so
\(\ip{h}{q_c(g)}\le-3\phi_c(r)/8\).  Otherwise \(r\le4\delta\), and
\[
\begin{aligned}
    \ip{h}{q_c(g)}
    &\le r\min\{r+\delta,c\}
     \le20\min\{\delta^2,c\delta\},\\
    \phi_c(r)/4&\le4\min\{\delta^2,c\delta\}.
\end{aligned}
\]
Adding these inequalities proves the claim, including \(r=\delta=0\).
\end{proof}

\begin{assumption}[Finite stochastic-gradient residuals]
\label{ass:mukl-oracle-quality}
Fix an analysis slack \(\theta_{\rm orc}\in(0,1]\). For
\[
    h_k:=\nabla f(x_{k+1}),
    \qquad
    e_k:=g_k-h_k,
\]
assume the conditional moments
\(\mathbb E_k\norm{e_k}_*\) and \(\mathbb E_k\norm{e_k}_*^2\) are finite. Define
\[
    \epsilon^{\rm orc}_k
    :=
    3\norm{h_k}_*\mathbb E_k\norm{e_k}_*
    +
    2\mathbb E_k\norm{e_k}_*^2,
\]
and
\[
    \sigma_{\#,k}^2
    :=
    2\min\{\norm{h_k}_*,c_k\}\mathbb E_k\norm{e_k}_*
    +
    \mathbb E_k\norm{e_k}_*^2 .
\]
\end{assumption}

By~\Cref{lem:mukl-clipped-lmo-perturbation}, this finite-residual assumption
gives the clipped-oracle bounds actually used in the proof:
\[
    \mathbb E_k\!\left[\ip{\nabla f(x_{k+1})}{q_k}\right]
    \le
    -\theta_{\rm orc}\,\phi_{c_k}\!\left(\norm{\nabla f(x_{k+1})}_*\right)
    +\epsilon^{\rm orc}_k,
\]
and
\[
    \mathbb E_k\!\left[\norm{q_k}^2\right]
    \le
    \phi_{c_k}\!\left(\norm{\nabla f(x_{k+1})}_*\right)
    +
    \sigma_{\#,k}^2.
\]
The factor \(\theta_{\rm orc}\) is analysis slack; in the deterministic sharp
case it can be taken as \(1\).  In the deterministic case, \(e_k=0\),
\(\epsilon^{\rm orc}_k=0\), and
\(\sigma_{\#,k}=0\).  The perturbation lemma is pointwise; the sampling assumptions bound
the residual moments above.

\subsection{Diagonal AdaGrad Anchor}

The diagonal anchor is the natural tool for controlling terms created by
\(x_{k+1}=\tau_kz_k+(1-\tau_k)y_k\).  The lemma below is a regret-type potential
for the \(z\)-branch. The local branch-displacement bounds connect it to
the function-value coupling defect used below. Define
\[
    D_k:=\operatorname{diag}(\sqrt{v_k}).
\]

\begin{lemma}[Diagonal AdaGrad anchor potential]
\label{lem:mukl-diag-adagrad-potential}
For the raw diagonal update above, let \(u\in\E\).  For the projected
anchor in \Cref{alg:accelegrad3}, let \(u\in\mathcal X\), where
\(\mathcal X\) is nonempty, closed, and convex.  In either case, for every
\(K\ge1\),
\[
\begin{aligned}
    \sum_{k=0}^{K-1}\alpha_k\ip{u_k}{z_k-u}
    &\le
    \frac{1}{2\eta_z}
    \sum_{k=0}^{K-1}
    \left(
        \norm{z_k-u}_{D_{k+1}}^2
        -
        \norm{z_{k+1}-u}_{D_{k+1}}^2
    \right)
    \\
    &\quad+
    \frac{\eta_z}{2}
    \sum_{k=0}^{K-1}
    \alpha_k^2\norm{u_k}_{D_{k+1}^{-1}}^2 .
\end{aligned}
\]
If, additionally, \(\norm{z_k-u}_\infty\le R_\infty\) on the local basin, then
\[
    \sum_{k=0}^{K-1}\alpha_k\ip{u_k}{z_k-u}
    \le
    \left(\frac{R_\infty^2}{2\eta_z}+\eta_z\right)
    \sum_i \sqrt{v_{K,i}} .
\]
\end{lemma}

\begin{proof}
For the raw update,
\(z_{k+1}=z_k-\eta_z\alpha_kD_{k+1}^{-1}u_k\), expanding the squared
\(D_{k+1}\)-distance gives equality in the first display.  For the projected
update and \(u\in\mathcal X\), projection optimality gives
\[
\begin{aligned}
    \alpha_k\ip{u_k}{z_k-u}
    &\le\alpha_k\ip{u_k}{z_k-z_{k+1}}
       -\frac{\norm{z_k-z_{k+1}}_{D_{k+1}}^2}{2\eta_z}\\
    &\quad+\frac{\norm{z_k-u}_{D_{k+1}}^2
                      -\norm{z_{k+1}-u}_{D_{k+1}}^2}{2\eta_z}.
\end{aligned}
\]
Weighted Young's inequality bounds the first two terms by
\(\eta_z\alpha_k^2\norm{u_k}_{D_{k+1}^{-1}}^2/2\).  Summing proves the
first display in the projected case as well.

For the second display, write \(r_k=z_k-u\). Since \(D_k\) is
coordinatewise nondecreasing,
\[
\begin{aligned}
\sum_{k=0}^{K-1}
\left(
    \norm{r_k}_{D_{k+1}}^2-\norm{r_{k+1}}_{D_{k+1}}^2
\right)
&=
\norm{r_0}_{D_1}^2-\norm{r_K}_{D_K}^2  \\
&\quad+
\sum_{k=1}^{K-1}
\left(
    \norm{r_k}_{D_{k+1}}^2-\norm{r_k}_{D_k}^2
\right)  \\
&\le R_\infty^2\sum_i\sqrt{v_{K,i}} .
\end{aligned}
\]
For the second term, the coordinatewise AdaGrad inequality
\[
    \sum_{k=0}^{K-1}
    \frac{\alpha_k^2 u_{k,i}^2}{\sqrt{v_{k+1,i}}}
    \le
    2\sqrt{v_{K,i}}
\]
follows from \(v_{k+1,i}=v_{k,i}+\alpha_k^2u_{k,i}^2\). Summing over coordinates
gives the result.
\end{proof}

\subsection{One-Step \texorpdfstring{$\mu$}{mu}-KL Recursion}

The diagonal anchor affects the analysis through a coupling defect. Define
\[
\begin{aligned}
    \varepsilon^{\rm cpl}_k
    &:=
    \left(
        \mathbb E_k[f(x_{k+1})-f^\star]
        -
        (f(y_k)-f^\star)
    \right)_+
    \\
    &\quad+
    \frac{\theta_{\rm orc}\eta_k^y}{2}
    \left(
        \psi_{c_k}(f(y_k)-f^\star)
        -
        \mathbb E_k\!\left[
            \phi_{c_k}\!\left(\norm{\nabla f(x_{k+1})}_*\right)
        \right]
    \right)_+ .
\end{aligned}
\]
This term is an explicit upper bound on the price of querying the gradient
at the coupled point \(x_{k+1}\) while measuring progress at \(y_k\).
We keep its control as a separate hypothesis below instead of treating it as a
consequence of the anchor potential alone.

The next lemma decomposes this price into checkable local quantities. It also
clarifies the role of the diagonal anchor: \Cref{lem:mukl-diag-adagrad-potential}
controls the anchor regret and trace growth. The local assumptions below give
the required distance control between the coupled query and the \(y\)-branch.

\begin{lemma}[Coupling-defect decomposition]
\label{lem:mukl-coupling-decomposition}
Assume \Cref{ass:mukl-local} holds and let
\[
    d^{\rm cpl}_k:=z_k-y_k,
    \qquad
    x_{k+1}=y_k+\tau_k d^{\rm cpl}_k .
\]
Let \(G_{\cS}\) be any finite bound on \(\norm{\nabla f(x)}_*\) on the
local basin \(\cS\), and set
\[
    \bar c_k:=\min\{c_k,G_{\cS}\},
\]
with the convention \(\min\{\infty,G_{\cS}\}=G_{\cS}\). Then, whenever
\(y_k,x_{k+1}\in\cS\),
\[
\begin{aligned}
    \varepsilon^{\rm cpl}_k
    &\le
    \left(
        \tau_k\ip{\nabla f(y_k)}{d^{\rm cpl}_k}
    \right)_+
    +
    \frac{L\tau_k^2}{2}\norm{d^{\rm cpl}_k}^2
    +
    \theta_{\rm orc}\eta_k^y \bar c_k L\tau_k\norm{d^{\rm cpl}_k}.
\end{aligned}
\]
\end{lemma}

\begin{proof}
By local smoothness at \(y_k\),
\[
    f(x_{k+1})-f(y_k)
    \le
    \tau_k\ip{\nabla f(y_k)}{d^{\rm cpl}_k}
    +
    \frac{L\tau_k^2}{2}\norm{d^{\rm cpl}_k}^2 .
\]
Taking positive parts gives the first two terms in the display.

For the descent-quantity mismatch, first note that \(\phi_c(r)=\min\{r^2,cr\}\)
is \(2\min\{c,G_{\cS}\}\)-Lipschitz on the interval
\([0,G_{\cS}]\). The local \(\mu\)-KL condition gives
\[
    \psi_{c_k}(\Delta_k)
    =
    \phi_{c_k}(\mu\Delta_k)
    \le
    \phi_{c_k}(\norm{\nabla f(y_k)}_*),
\]
because \(\phi_{c_k}\) is monotone. Therefore
\[
\begin{aligned}
    &\left(
        \psi_{c_k}(\Delta_k)
        -
        \phi_{c_k}(\norm{\nabla f(x_{k+1})}_*)
    \right)_+
    \\
    &\qquad\le
    2\bar c_k
    \left|
        \norm{\nabla f(y_k)}_*
        -
        \norm{\nabla f(x_{k+1})}_*
    \right|
    \le
    2\bar c_k L\norm{x_{k+1}-y_k}.
\end{aligned}
\]
Since \(x_{k+1}-y_k=\tau_k d^{\rm cpl}_k\), multiplying by
\(\theta_{\rm orc}\eta_k^y/2\) gives the last term.
\end{proof}

\begin{theorem}[Local \(\mu\)-KL descent for \Cref{alg:accelegrad3}]
\label{thm:mukl-diag-recursion}
Suppose \Cref{ass:mukl-local,ass:mukl-oracle-quality} hold and
\(\eta_k^y\le \theta_{\rm orc}/L\). Let \(\Delta_k:=f(y_k)-f^\star\). Then
\[
    \mathbb E_k[\Delta_{k+1}]
    \le
    \Delta_k
    -
    \frac{\theta_{\rm orc}\eta_k^y}{2}\psi_{c_k}(\Delta_k)
    +
    \eta_k^y\epsilon^{\rm orc}_k
    +
    \frac{L(\eta_k^y)^2}{2}\sigma_{\#,k}^2
    +
    \varepsilon^{\rm cpl}_k .
\]
\end{theorem}

\begin{proof}
By smoothness and \(y_{k+1}=x_{k+1}+\eta_k^y q_k\),
\[
    \mathbb E_k[f(y_{k+1})]
    \le
    \mathbb E_k[f(x_{k+1})]
    +
    \eta_k^y\mathbb E_k[\ip{\nabla f(x_{k+1})}{q_k}]
    +
    \frac{L(\eta_k^y)^2}{2}\mathbb E_k[\norm{q_k}^2].
\]
Using \Cref{ass:mukl-oracle-quality} and
\(\eta_k^y\le \theta_{\rm orc}/L\) gives
\[
    \mathbb E_k[f(y_{k+1})-f^\star]
    \le
    \mathbb E_k[f(x_{k+1})-f^\star]
    -
    \frac{\theta_{\rm orc}\eta_k^y}{2}
    \mathbb E_k\!\left[
        \phi_{c_k}(\norm{\nabla f(x_{k+1})}_*)
    \right]
    +
    \eta_k^y\epsilon^{\rm orc}_k
    +
    \frac{L(\eta_k^y)^2}{2}\sigma_{\#,k}^2.
\]
The definition of \(\varepsilon^{\rm cpl}_k\), together with the local
\(\mu\)-KL condition, replaces the query-point gap and query-point descent
quantity by \(\Delta_k\) and \(\psi_{c_k}(\Delta_k)\).
\end{proof}

\subsection{Residual Stochastic \texorpdfstring{$\mu$}{mu}-KL Rate for the Recommended Variant}

This is the corner used by the best-performing language-modeling variant:
diagonal AdaGrad in the Euclidean anchor and clipped sharp/scaled-LMO geometry
in the \(y\)-branch. The conservative bound uses a fixed threshold above
a local true-gradient bound. The one-step clipped-oracle descent recursion
and local \(\mu\)-KL inequality give the contraction. The chosen
\(\alpha_k\) and \(\tau_k=1/\alpha_k\) schedules enter through the
explicit coupling residual.

Fix a horizon \(K\), output \(y_K\), and choose
\(c_k\equiv c\ge G_{\cS}\), where
\(\sup_{x\in\cS}\norm{\nabla f(x)}_*\le G_{\cS}<\infty\), uniformly in
\(K\). Local KL at \(y_k\) and the gradient bound at the query give
\[
 0\le\mu\Delta_k\le\norm{\nabla f(y_k)}_*\le G_{\cS}\le c,
 \qquad \norm{h_k}_*\le G_{\cS}\le c.
\]
Thus \(\psi_c(\Delta_k)=\mu^2\Delta_k^2\) and
\(\phi_c(\norm{h_k}_*)=\norm{h_k}_*^2\) are consequences of a fixed
threshold. A sufficient gradient bound is
\(G_{\cS}=\norm{\nabla f(x_{\rm ref})}_*+LR\) when the basin lies within
radius \(R\) of a fixed reference point and the stated Lipschitz bound holds.
Also assume \(\eta_k^y\equiv\eta^y\le\theta_{\rm orc}/L\) and
\(\sigma_{\#,k}^2\le\sigma_\#^2\). All basin, gradient, displacement,
and initial-metric constants are uniform over the considered horizons.

\begin{lemma}[Scalar residual recursion]
\label{lem:mukl-scalar-residual-recursion}
Let \(p>0\), \(B\ge0\), and let \(\{\delta_k\}_{k\ge0}\) be nonnegative with
\[
    \delta_{k+1}\le \delta_k-p\delta_k^2+B .
\]
Then, for every \(K\ge0\),
\[
    \delta_K
    \le
    \frac{2\delta_0}{1+(p\delta_0/2)K}
    +
    2\sqrt{\frac{B}{p}}
    +
    B .
\]
\end{lemma}

\begin{proof}
Set \(s:=\sqrt{B/p}\). If \(\delta_k\ge2s\), then
\[
    \delta_{k+1}
    \le
    \delta_k-\frac{3p}{4}\delta_k^2 .
\]
Whenever \(\delta_k>2s\) and \(\delta_{k+1}>2s\), the right-hand side is
positive and the reciprocal potential satisfies
\[
    \frac{1}{\delta_{k+1}}
    \ge
    \frac{1}{\delta_k-(p/2)\delta_k^2}
    \ge
    \frac{1}{\delta_k}+\frac{p}{2}.
\]
Thus, before the sequence first enters \([0,2s]\), we have
\[
    \delta_k
    \le
    \frac{\delta_0}{1+(p\delta_0/2)k}.
\]
After the first entrance into \([0,2s]\), the next iterate is at most
\(2s+B\). This upper bound is invariant: if \(\delta_k\le2s\), then
\(\delta_{k+1}\le2s+B\), while if \(2s<\delta_k\le2s+B\), the contraction
above gives \(\delta_{k+1}\le\delta_k\le2s+B\). Combining the pre-entrance
reciprocal bound with this invariant bound gives the display.  If \(B=0\),
any zero iterate is absorbing; the reciprocal argument is used only while
the iterates are positive.
\end{proof}

\begin{lemma}[Scalar recursion with multiplicative noise]
\label{lem:mukl-scalar-multiplicative-recursion}
Let \(p>0\), \(q\ge0\), \(B\ge0\), and let
\(\{\delta_k\}_{k\ge0}\) be nonnegative with
\[
    \delta_{k+1}
    \le
    \delta_k-p\delta_k^2+q\delta_k+B .
\]
Assume \(q\le1\).  Then, for every \(K\ge0\),
\[
    \delta_K
    \le
    \frac{2\delta_0}{1+(p\delta_0/2)K}
    +
    C\left(
        \frac{q}{p}
        +
        \sqrt{\frac{B}{p}}
    \right)
    +
    B ,
\]
for a universal numerical constant \(C\).
\end{lemma}

\begin{proof}
Let
\[
    r:=
    \frac{q+\sqrt{q^2+4pB}}{2p},
    \qquad
    pr^2=qr+B .
\]
For \(\delta_k\ge2r\),
\[
    q\delta_k+B
    \le
    \frac{p}{2}\delta_k^2,
\]
because the function \(F(\delta):=(p/2)\delta^2-q\delta-B\) satisfies
\(F'(\delta)=p\delta-q\ge0\) for \(\delta\ge2r\) and
\[
    F(2r)
    =
    2pr^2-2qr-B
    =
    B
    \ge0 .
\]
Hence
\[
    \delta_{k+1}
    \le
    \delta_k-\frac{p}{2}\delta_k^2 .
\]
As in \Cref{lem:mukl-scalar-residual-recursion}, the reciprocal potential gives
the displayed transient until the first entrance into \([0,2r]\).  After such
an entrance, the interval \([0,2(1+q)r+B]\) is invariant: below \(2r\)
the next iterate is at most \(2(1+q)r+B\), and above \(2r\) it cannot
increase.  Since \(q\le1\), this endpoint is at most \(4r+B\).  If
\(q=B=0\), zero is absorbing and reciprocals are used only at positive
iterates.  Finally,
\[
    r
    \le
    \frac{q}{p}
    +
    \sqrt{\frac{B}{p}},
\]
which gives the claim with \(C=4\).
\end{proof}

\begin{theorem}[Residual stochastic local \(\mu\)-KL rate]
\label{thm:mukl-rate}
Under the conditions above, define
\(\delta_k:=\mathbb E[f(y_k)-f^\star]\) and
\[
    r_k
    :=
    \mathbb E\!\left[
        \eta^y\epsilon^{\rm orc}_k+\varepsilon^{\rm cpl}_k
    \right],
    \qquad
    \mathcal R_K:=\max_{0\le k<K}r_k .
\]
With
\[
    A:=\frac{\theta_{\rm orc}\mu^2}{2},
    \qquad
    C:=\frac{L\sigma_\#^2}{2},
\]
the local-window recursion is
\[
    \delta_{k+1}
    \le
    \delta_k
    -
    A\eta^y\delta_k^2
    +
    C(\eta^y)^2+r_k.
\]
Consequently,
\[
    B_K:=C(\eta^y)^2+\mathcal R_K
\]
satisfies
\[
    \delta_K
    \le
    \cO\!\left(
        \frac{1}{\delta_0^{-1}+A\eta^y K}
        +
        \sqrt{\frac{B_K}{A\eta^y}}
        +
        B_K
    \right),
    \label{eq:mukl-initial-gap-rate}
\]
where \(\delta_0\) is the initial gap at the beginning of the local window, with
the first term interpreted as zero when \(\delta_0=0\).
\end{theorem}

\begin{proof}
Taking total expectation in~\Cref{thm:mukl-diag-recursion} and using
\(\psi_{c_k}(\Delta_k)=\mu^2\Delta_k^2\) gives
\[
    \delta_{k+1}
    \le
    \delta_k
    -
    A\eta^y\mathbb E[\Delta_k^2]
    +
    C(\eta^y)^2+r_k.
\]
Jensen's inequality implies \(\mathbb E[\Delta_k^2]\ge\delta_k^2\), which gives
the displayed recursion.
Apply~\Cref{lem:mukl-scalar-residual-recursion} with
\(p=A\eta^y\) and \(B=B_K\).
\end{proof}

\begin{theorem}[Fixed-mini-batch local \(\mu\)-KL recursion]
\label{thm:mukl-fixed-batch-recursion}
Assume the conditions of~\Cref{thm:mukl-rate}, including the fixed
threshold \(c_k\equiv c\ge G_{\cS}\). Assume moreover
that \(\theta_{\rm orc}<1\) and that the stochastic gradient has bounded
fixed-mini-batch dual noise
\[
    \mathbb E_k\norm{e_k}_*^2
    \le
    \frac{\sigma_{\rm g}^2}{B}.
\]
Let
\[
    N_{\theta}
    :=
    \left(2+\frac{9}{4(1-\theta_{\rm orc})}\right)
    \frac{\sigma_{\rm g}^2}{B},
    \qquad
    S_B^2
    :=
    2G_{\cS}\frac{\sigma_{\rm g}}{\sqrt B}
    +
    \frac{\sigma_{\rm g}^2}{B},
\]
where \(G_{\cS}\) bounds \(\norm{\nabla f(x)}_*\) on the local basin. If
\(\eta^y\le\theta_{\rm orc}/L\), then
\[
    \delta_{k+1}
    \le
    \delta_k
    -
    A\eta^y\delta_k^2
    +
    C_B(\eta^y)^2
    +
    \eta^y N_\theta
    +
    \mathbb E[\varepsilon_k^{\rm cpl}],
    \qquad
    A:=\frac{\theta_{\rm orc}\mu^2}{2},
    \quad
    C_B:=\frac{LS_B^2}{2}.
\]
\end{theorem}

\begin{proof}
Set \(\rho_k=\norm{h_k}_*\) and \(m_k=\mathbb E_k\norm{e_k}_*\). The fixed bound \(\rho_k\le G_{\cS}\le c\) gives \(\phi_{c_k}(\rho_k)=\rho_k^2\). By
\Cref{lem:mukl-clipped-lmo-perturbation} and Young's inequality,
\[
    3\rho_km_k
    \le
    (1-\theta_{\rm orc})\rho_k^2
    +
    \frac{9}{4(1-\theta_{\rm orc})}m_k^2 .
\]
Jensen's inequality gives \(m_k^2\le\mathbb E_k\norm{e_k}_*^2\), hence
\[
    \mathbb E_k\ip{h_k}{q_k}
    \le
    -\theta_{\rm orc}\rho_k^2
    +
    N_\theta .
\]
The squared-norm bound in~\Cref{lem:mukl-clipped-lmo-perturbation}, the local
gradient bound, and the variance assumption give
\[
    \mathbb E_k\norm{q_k}^2
    \le
    \rho_k^2+S_B^2 .
\]
Applying local smoothness to the \(y\)-update and using
\(\eta^y\le\theta_{\rm orc}/L\) yields
\[
    \mathbb E_k[f(y_{k+1})]
    \le
    f(x_{k+1})
    -
    \frac{\theta_{\rm orc}\eta^y}{2}\rho_k^2
    +
    \eta^yN_\theta
    +
    \frac{L(\eta^y)^2}{2}S_B^2 .
\]
The fixed threshold bounds \(\rho_k\le G_{\cS}\le c\); local KL at
\(y_k\) also gives \(\mu\Delta_k\le G_{\cS}\le c\). Hence
\[
    \psi_{c_k}(\Delta_k)=\mu^2\Delta_k^2,
    \qquad
    \phi_{c_k}(\rho_k)=\rho_k^2 .
\]
By the definition of the coupling defect, the conversion from the query branch
to the \(y\)-branch costs at most \(\varepsilon_k^{\rm cpl}\):
\[
    f(x_{k+1})-f^\star
    -
    \frac{\theta_{\rm orc}\eta^y}{2}\rho_k^2
    \le
    \Delta_k
    -
    \frac{\theta_{\rm orc}\eta^y}{2}\mu^2\Delta_k^2
    +
    \varepsilon_k^{\rm cpl}.
\]
Taking total expectation gives the display.
\end{proof}

\begin{corollary}[Fixed-mini-batch noise floor under post-burn-in coupling]
\label{cor:mukl-bounded-rate}
Assume the conditions of~\Cref{thm:mukl-fixed-batch-recursion}. The weights
\(\tau_k\) below are the original global weights of the run, restricted to the
analyzed post-burn-in window. Suppose moreover that, throughout this window,
there are constants \(G_{\cS},D_{\cS},C_{\cS},T_\tau<\infty\) such that
\[
    \norm{\nabla f(y_k)}_*\le G_{\cS},
    \qquad
    \norm{z_k-y_k}\le D_{\cS},
    \qquad
    \bar c_k\le C_{\cS},
    \qquad
    \tau_k\le \frac{T_\tau}{K}.
\]
The last inequality holds for the affine \(\alpha_k\) schedule on a local
window of length \(K\) starting after \(\Theta(K)\) global optimizer steps;
the gradient and displacement bounds remain separate local hypotheses.
The choice
\[
    \eta^y=\min\left\{\frac{\theta_{\rm orc}}{L},K^{-1/2}\right\}
\]
gives
\[
    \delta_K
    \le
    \cO\!\left(
        K^{-1/4}
        +
        \frac{\sigma_{\rm g}}{\mu\sqrt B}
    \right)
\]
up to the initial local-gap transient in~\eqref{eq:mukl-initial-gap-rate}.
\end{corollary}

\begin{proof}
By~\Cref{lem:mukl-coupling-decomposition},
\[
\begin{aligned}
    \mathbb E[\varepsilon^{\rm cpl}_k]
    &\le
    \frac{T_\tau G_{\cS}D_{\cS}}{K}
    +
    \frac{L T_\tau^2D_{\cS}^2}{2K^2}
    +
    \frac{\theta_{\rm orc}\eta^y C_{\cS}L T_\tau D_{\cS}}{K}.
\end{aligned}
\]
For \(\eta^y\le \theta_{\rm orc}/L\), the right-hand side is \(\cO(K^{-1})\).
\Cref{thm:mukl-fixed-batch-recursion} and
\Cref{lem:mukl-scalar-residual-recursion} therefore give the same bound as
\eqref{eq:mukl-initial-gap-rate} with
\[
    B_K=C_B(\eta^y)^2+\eta^yN_\theta+\cO(K^{-1}).
\]
Substituting \(\eta^y\asymp K^{-1/2}\) and using
\(\sqrt{X+Y}\le\sqrt X+\sqrt Y\) gives a transient term of order
\(K^{-1/4}\), while the fixed-batch noise term gives
\[
    \sqrt{\frac{\eta^yN_\theta}{A\eta^y}}
    =
    \cO\!\left(\frac{\sigma_{\rm g}}{\mu\sqrt B}\right).
\]
\end{proof}

\subsection{Optional Decoupled Weight Decay on the Anchor}

The proof above treats the bounded-coupling condition in
\Cref{cor:mukl-bounded-rate} as a local hypothesis. If the practical
implementation uses decoupled weight decay on the diagonal anchor, this
hypothesis follows from a damped displacement recursion under bounded local
positions and a separately verified forcing bound. Consider the optional
anchor update
\[
    z_{k+1}
    =
    (1-\omega_k)z_k-\eta_z\alpha_kD_{k+1}^{-1}u_k,
    \qquad
    \omega_k:=\lambda_k\eta_z\alpha_k,\qquad \lambda_k\ge0 .
\]
The clipped-LMO descent proof for the \(y\)-branch is unchanged; only the
control of the coupling displacement changes.

\begin{lemma}[Damped anchor--geometry displacement]
\label{lem:mukl-wd-displacement}
Let \(d_k:=z_k-y_k\),
\(a_k:=\eta_z\alpha_kD_{k+1}^{-1}u_k\), and
\(b_k:=\eta_k^yq_k\). Suppose \(\tau_k,\omega_k\ge0\),
\(\beta_k:=\tau_k+\omega_k\le1\), and
\(\norm{y_k}\le Y_{\cS}\) on the local window. Then, for every \(k\le K\),
\[
\begin{aligned}
    \norm{d_k}
    &\le
    \norm{d_0}\prod_{i=0}^{k-1}(1-\beta_i)
    +
    Y_{\cS}
    +
    \sum_{j=0}^{k-1}
    \bigl(\norm{a_j}+\norm{b_j}\bigr)
    \prod_{i=j+1}^{k-1}(1-\beta_i),
\end{aligned}
\]
with the convention that empty products equal one.
\end{lemma}

\begin{proof}
Since \(x_{k+1}=y_k+\tau_kd_k\) and \(y_{k+1}=x_{k+1}+b_k\), the optional
weight-decayed anchor gives the exact identity
\[
    d_{k+1}
    =
    (1-\tau_k-\omega_k)d_k
    -
    \omega_k y_k
    -
    a_k
    -
    b_k .
\]
Taking norms yields
\[
    \norm{d_{k+1}}
    \le
    (1-\beta_k)\norm{d_k}
    +
    \omega_kY_{\cS}
    +
    \norm{a_k}+\norm{b_k}.
\]
Unrolling this scalar recursion gives the displayed bound, except that the
middle term is
\[
    Y_{\cS}
    \sum_{j=0}^{k-1}
    \omega_j
    \prod_{i=j+1}^{k-1}(1-\beta_i).
\]
Because \(\omega_j\le\beta_j\), this sum is bounded by
\(\sum_j\beta_j\prod_{i=j+1}^{k-1}(1-\beta_i)\le1\).
\end{proof}

Consequently, suppose the post-burn-in window uses a linearly cooled damping
profile satisfying \(\beta_i\ge c(1-i/K)\) for \(0<c\le1\).  Assume the
additional local forcing bound
\[
    \norm{\eta_z\alpha_iD_{i+1}^{-1}u_i}+\norm{\eta_i^yq_i}
    \le F_K\le C_FK^{-1/2}.
\]
For any \(k\le K\), put \(m=k-1-j\).  Then
\[
    \sum_{i=j+1}^{k-1}\beta_i
    \ge\frac{c}{K}\left(m(K-k+1)+\frac{m(m-1)}2\right)
    \ge\frac{cm^2}{2K},
\]
and hence the forcing convolution is bounded uniformly in \(k\):
\[
\begin{aligned}
    \sum_{j=0}^{k-1}F_K\prod_{i=j+1}^{k-1}(1-\beta_i)
    &\le\frac{C_F}{\sqrt K}
          \sum_{m=0}^{k-1}e^{-cm^2/(2K)}\\
    &\le C_F\left(1+\sqrt{\frac{\pi}{2c}}\right).
\end{aligned}
\]
Thus \(\norm{z_k-y_k}\le D_{\rm wd}\) throughout the window, where one may take
\(D_{\rm wd}=\norm{d_0}+Y_{\cS}+C_F(1+\sqrt{\pi/(2c)})\).
Under this forcing bound and the other local conditions of
\Cref{cor:mukl-bounded-rate}, the displacement premise follows from the
cooled decay dynamics and the rate remains
\(\cO(K^{-1/4}+\sigma_{\rm g}/(\mu\sqrt B))\).

\begin{remark}[Meaning of the stochastic-oracle residual]
The fixed-batch corollary retains the stochastic-gradient residual. The
linear perturbation term
\(\norm{h_k}_*\mathbb E_k\norm{e_k}_*\) is absorbed into the quadratic
\(\norm{h_k}_*^2\) descent term, leaving the variance floor
\(\sigma_{\rm g}/(\mu\sqrt B)\). Thus fixed mini-batches give convergence to a
local stochastic neighborhood, whose radius is explicit in the bound.
\end{remark}

\begin{remark}[Token-budget interpretation]
If a run uses a token budget \(T=BK\), the fixed-batch bound in
\Cref{cor:mukl-bounded-rate} can be read as
\(\mathbb E[\Delta_K]=
\cO((B/T)^{1/4}+\sigma_{\rm g}/(\mu\sqrt B))\). Balancing these two
terms gives the formal choice
\(B\asymp(\sigma_{\rm g}/\mu)^{4/3}T^{1/3}\) and the token-budget rate
\(\mathbb E[\Delta_K]=
\cO((\sigma_{\rm g}/\mu)^{1/3}T^{-1/6})\), in the regime where the
balanced batch choice is at least one, with the other constants fixed.
\end{remark}

\subsection{Best-Iterate Stationarity Without \texorpdfstring{$\mu$}{mu}-KL}

The local \(\mu\)-KL condition is only needed to convert gradient-size control
into objective-gap control. The same clipped-LMO descent calculation already
gives a best-iterate stationarity certificate. Define the function-value
coupling residual
\[
    \zeta_k^{\rm f}
    :=
    \left(
        \mathbb E_k[f(x_{k+1})]-f(y_k)
    \right)_+,
    \qquad
    \overline\zeta_K
    :=
    \frac1K\sum_{k=0}^{K-1}\mathbb E[\zeta_k^{\rm f}].
\]

\begin{corollary}[Best-iterate dual-stationarity]
\label{cor:mukl-stationarity}
Assume the local smoothness, lower-bound, and stochastic residual conditions
above. Let \(\theta_{\rm orc}\in(0,1)\),
and let \(G_{\cS}<\infty\) bound the true dual gradient on the basin.
Choose a fixed threshold \(c_k\equiv c\ge G_{\cS}\), assume the
fixed-mini-batch dual-noise bound, and use
\(\eta_k^y\equiv\eta^y\le\theta_{\rm orc}/L\). Then
\[
    \min_{0\le k<K}
    \mathbb E\norm{\nabla f(x_{k+1})}_*^2
    \le
    \cO\!\left(
        \frac{\mathbb E[f(y_0)-f^\star]}{\eta^yK}
        +
        \eta^y S_B^2
        +
        \frac{\sigma_{\rm g}^2}{B}
        +
        \frac{\overline\zeta_K}{\eta^y}
    \right).
\]
In particular, under the bounded post-burn-in coupling conditions of
\Cref{cor:mukl-bounded-rate}, \(\overline\zeta_K=\cO(K^{-1})\). With
\(\eta^y\asymp K^{-1/2}\),
\[
    \min_{0\le k<K}
    \mathbb E\norm{\nabla f(x_{k+1})}_*
    \le
    \cO\!\left(
        K^{-1/4}
        +
        \frac{\sigma_{\rm g}}{\sqrt B}
    \right),
\]
up to the initial-gap transient.
\end{corollary}

\begin{proof}
The smoothness and oracle-perturbation steps in the proof of
\Cref{thm:mukl-fixed-batch-recursion} give
\[
    \mathbb E_k[f(y_{k+1})]
    \le
    f(x_{k+1})
    -
    \frac{\theta_{\rm orc}\eta^y}{2}
    \norm{\nabla f(x_{k+1})}_*^2
    +
    \eta^yN_\theta
    +
    \frac{L(\eta^y)^2}{2}S_B^2 .
\]
Using \(f(x_{k+1})\le f(y_k)+\zeta_k^{\rm f}\), taking total expectations, and
summing from \(k=0\) to \(K-1\) yields
\[
    \frac{\theta_{\rm orc}\eta^y}{2}
    \sum_{k=0}^{K-1}
    \mathbb E\norm{\nabla f(x_{k+1})}_*^2
    \le
    \mathbb E[f(y_0)-f^\star]
    +
    K\eta^yN_\theta
    +
    \frac{LK(\eta^y)^2}{2}S_B^2
    +
    K\overline\zeta_K .
\]
Dividing by \(\eta^yK\) gives the squared-gradient bound. The final display
uses \(N_\theta=\cO(\sigma_{\rm g}^2/B)\), Jensen's inequality, and
\(\overline\zeta_K=\cO(K^{-1})\), which follows from the first two terms in
\Cref{lem:mukl-coupling-decomposition}.
\end{proof}

If the same bounded-coupling conditions also give
\(\tau_k\norm{z_k-y_k}=\cO(K^{-1})\), local Lipschitzness of the gradient gives
\[
    \norm{\nabla f(y_k)}_*
    \le
    \norm{\nabla f(x_{k+1})}_*
    +
    L\tau_k\norm{z_k-y_k}.
\]
Thus the same best-iterate rate holds on the \(y\)-branch, up to an
\(\cO(K^{-1})\) additive term. The \(\mu\)-KL inequality then converts this
best-iterate stationarity statement into a best-iterate objective-gap
statement, while the residual recursion in~\Cref{thm:mukl-rate} gives the
stronger last-iterate objective guarantee.

\subsection{Momentum Estimators in the Two-Branch Template}
\label{app:momentum-query}

Shared momentum reduces stochastic variance but introduces tracking error.
We first give the estimator bounds and a conservative local result, then
analyze horizon-dependent momentum in the SCION-CE setting.  The latter
argument controls clipped drift throughout the local window, with explicit
initialization and contraction conditions.

Let \(\mathcal F_k\) contain the iterates, diagonal metric, and previous EMA
state immediately before batch \(k\) is sampled, and write
\[
    h_k:=\nabla f(x_{k+1}),\qquad
    g_k=h_k+e_k,\qquad
    \mathbb E[e_k\mid\mathcal F_k]=0.
\]
Here \(x_{k+1}\) is \(\mathcal F_k\)-measurable, whereas \(g_k\) and the
updated iterates are \(\mathcal F_{k+1}\)-measurable.  Fresh batches make
\((e_k)\) a martingale-difference sequence.  Throughout this subsection, \(\mathbb E_k\) denotes conditional
expectation given \(\mathcal F_k\).

Clipping, when used, precedes averaging.  For a deterministic constant
\(\beta\in[0,1)\), put \(a=1-\beta\) and define
\[
\begin{aligned}
    u_k&=\operatorname{clip}_{G_{\rm ad}}(g_k),
    &\bar g_k&=\sum_{t=0}^k w_{k,t}u_t,
    &w_{k,t}&=\frac{a\beta^{k-t}}{1-\beta^{k+1}}.
\end{aligned}
\]
The weights sum to one, and \(\beta=0\) recovers the raw query.  The
shared-momentum variant replaces both feedback vectors in
\Cref{alg:accelegrad3} by \(\bar g_k\).  In the safeguarded local analysis,
its updates are
\[
\begin{aligned}
    v_{k+1}&=v_k+\alpha_k^2(\bar g_k\odot\bar g_k),
    &D_{k+1}&=\operatorname{diag}(\sqrt{v_{k+1}}),\\
    \widetilde z_{k+1}
    &=z_k-\eta_z\alpha_kD_{k+1}^{-1}\bar g_k,
    &z_{k+1}&=\Pi_{\mathcal X}^{D_{k+1}}(\widetilde z_{k+1}),\\
    q_k&=q_{c_k}(\bar g_k),
    &y_{k+1}&=x_{k+1}+\eta_k^yq_k.
\end{aligned}
\]
The projection is the local proof safeguard of
\Cref{ass:telescoping-window}; the unprojected variant uses
\(z_{k+1}=\widetilde z_{k+1}\).

We first suppose that adaptive clipping is inactive.  Then
\[
\begin{aligned}
    \bar g_k-h_k&=b_k^{\rm mom}+\varepsilon_k^{\rm mom},\\
    b_k^{\rm mom}&:=\sum_{t=0}^kw_{k,t}(h_t-h_k),
    &\varepsilon_k^{\rm mom}&:=\sum_{t=0}^kw_{k,t}e_t.
\end{aligned}
\]
The lag is random in general, and the old noise is already measurable at
time \(k\):
\[
    \mathbb E_k[\varepsilon_k^{\rm mom}]
    =\sum_{t<k}w_{k,t}e_t.
\]
We retain this conditional mean in the coupling analysis. If clipping is active,
the appropriate decomposition is instead
\[
    u_t-h_t
    =\underbrace{\mathbb E_t[u_t]-h_t}_{b_t^{\rm clip}}
    +\underbrace{u_t-\mathbb E_t[u_t]}_{\zeta_t}.
\]
One must then bound the averaged clipping bias and the second moments of
the martingale differences \(\zeta_t\).  The theorems below use inactive
adaptive clipping; geometry clipping remains active and is analyzed directly.

\begin{lemma}[EMA tracking error]
\label{lem:ema-tracking-error}
Assume \(\mathbb E\norm{e_t}_*^2\le\sigma_{\rm g}^2/B\).  Suppose the dual
norm satisfies the following martingale type-2 inequality, with constant
\(\kappa_{\rm mt}\), for the relevant martingale differences and deterministic
weights:
\[
    \mathbb E\norm{\sum_t a_te_t}_*^2
    \le\kappa_{\rm mt}\sum_ta_t^2\mathbb E\norm{e_t}_*^2.
\]
Then
\[
\begin{aligned}
    \mathbb E\norm{\varepsilon_k^{\rm mom}}_*^2
    &\le\frac{\kappa_{\rm mt}\sigma_{\rm g}^2}{B}s_k(\beta),\\
    s_k(\beta):=\sum_{t=0}^kw_{k,t}^2
    &=\frac{1-\beta}{1+\beta}
      \frac{1+\beta^{k+1}}{1-\beta^{k+1}}
    \le a+\frac1{k+1}.
\end{aligned}
\]
If \(\norm{\nabla f(x)-\nabla f(y)}_*\le L\norm{x-y}\) on the
queried segments and
\[
    V_0:=0,\qquad
    V_k:=\max_{0\le j<k}\norm{x_{j+2}-x_{j+1}},
\]
then, pathwise,
\[
    \norm{b_k^{\rm mom}}_*
    \le LV_k\ell_k(\beta),\qquad
    \ell_k(\beta):=\sum_{t=0}^kw_{k,t}(k-t)
    \le\frac{\beta}{1-\beta}.
\]
Consequently, if \(V_k\le\bar V\) almost surely for a deterministic
\(\bar V\),
\[
\begin{aligned}
    \mathbb E\norm{\bar g_k-h_k}_*
    &\le L\bar V\frac{\beta}{1-\beta}
      +\sigma_{\rm g}\sqrt{\frac{\kappa_{\rm mt}s_k(\beta)}B},\\
    \mathbb E\norm{\bar g_k-h_k}_*^2
    &\le2L^2\bar V^2\left(\frac{\beta}{1-\beta}\right)^2
      +\frac{2\kappa_{\rm mt}\sigma_{\rm g}^2}{B}s_k(\beta).
\end{aligned}
\]
In particular, \(s_k(\beta)\le2a\) when \(a(k+1)\ge1\).
\end{lemma}

\begin{proof}
Apply the martingale type inequality with \(a_t=w_{k,t}\), and sum the
geometric series for the exact expression for \(s_k\).  Also
\[
    s_k\le\max_tw_{k,t}
    =\frac{a}{1-(1-a)^{k+1}}
    \le a+\frac1{k+1},
\]
where the last step follows from
\((1-a)^{k+1}\le[1+a(k+1)]^{-1}\); the endpoint \(a=1\) is immediate.
Smoothness gives
\(\norm{h_t-h_k}_*\le LV_k(k-t)\).  The mean lag of the truncated
geometric weights is at most \(\beta/(1-\beta)\), proving the pathwise
bound.  The first-moment conclusion follows by the triangle inequality and
Cauchy--Schwarz; the second follows from
\(\norm{b+\varepsilon}_*^2\le2\norm{b}_*^2+2\norm{\varepsilon}_*^2\).
The variance bound is an unconditional moment estimate.
\end{proof}

\paragraph{Shared-query cancellation and its remainder.}
Let \(d_k=z_k-y_k\).  The projected-anchor comparison gives
\[
    \norm{d_{k+1}}_{D_{k+1}}^2
    \le\norm{(1-\tau_k)d_k-\eta_k^yq_k
       -\eta_z\alpha_kD_{k+1}^{-1}\bar g_k}_{D_{k+1}}^2.
\]
With \(\lambda_k=[2\eta_z\alpha_k^2(1-\tau_k)]^{-1}\), its signed
cross term is \(-\tau_k\ip{\bar g_k}{d_k}\).  The objective expansion
contains \(+\tau_k\ip{h_k}{d_k}\), leaving
\begin{equation}
\label{eq:momentum-coupling-remainder}
    \tau_k\mathbb E\ip{h_k-\bar g_k}{d_k}
    \le\tau_kD_{\mathsf S}\mathbb E\norm{\bar g_k-h_k}_*
\end{equation}
when \(\norm{d_k}\le D_{\mathsf S}\).  The common query also gives
\(\ip{\bar g_k}{q_k}\le0\). Sharing the query therefore preserves the
favorable feedback angle, and the displayed tracking bound controls the
remaining branch interaction.

\begin{lemma}[Momentum-query descent penalty]
\label{lem:momentum-query-descent-penalty}
Let \(h,g\) be arbitrary dual vectors, \(c>0\), and
\(q=q_c(g)\).  Set \(r=\norm{h}_*\), \(d=\norm{g-h}_*\), and
\(\phi_c(r)=\min\{r^2,cr\}\).  Then
\[
\begin{aligned}
    \ip{h}{q}&\le-\phi_c(r)+3cd,\\
    \ip{h}{q}&\le-\phi_c(r)+3\min\{r,c\}d+d^2
       \le-\tfrac12\phi_c(r)+\tfrac{11}{2}d^2,\\
    \norm{q}^2&\le2\phi_c(r)+2d^2.
\end{aligned}
\]
\end{lemma}

\begin{proof}
Writing \(s=\norm{g}_*\), LMO optimality gives
\(\ip{h}{q}\le-\phi_c(s)+\min\{s,c\}d\).
The function \(\phi_c\) is globally \(2c\)-Lipschitz, proving the first
bound.  More precisely,
\(\phi_c(s)\ge\phi_c(r)-2\min\{r,c\}d\): use monotonicity when
\(s\ge r\), and the derivative bound on \([s,r]\) otherwise.
Together with \(\min\{s,c\}\le\min\{r,c\}+d\), this proves the
second bound before Young's inequality.  Finally,
\(\min\{r,c\}^2\le\phi_c(r)\), and
\(\norm{q}^2\le(\min\{r,c\}+d)^2\), proving the remaining claims.
\end{proof}

\subsubsection{Generic Local \texorpdfstring{\(\mu\)}{mu}-KL Proof}

The conservative result uses a second-moment tracking hypothesis.  Its
quadratic identity follows from a fixed threshold above the local
true-gradient bound, as in the corresponding raw-gradient theorem. The
SCION-CE result below also permits shrinking thresholds by retaining clipped
drift and controlling initialization.

\begin{theorem}[Generic shared-momentum local \(\mu\)-KL rate]
\label{thm:generic-momentum-mukl}
Consider a local window \(\{s,\ldots,s+K-1\}\) satisfying
\Cref{ass:mukl-local}. Assume a horizon-independent bound
\(\sup_{x\in\cS}\norm{\nabla f(x)}_*\le G_{\cS}\) and use the fixed
threshold \(c_k\equiv c\ge G_{\cS}\). Assume the query-to-\(y\) coupling
bound of \Cref{lem:mukl-coupling-decomposition}, evaluated with
\(\theta_{\rm orc}=1/2\), has expected residual at most \(C_{\rm cpl}/K\).
The structural bounded-basin and global-weight conditions of
\Cref{cor:mukl-bounded-rate} suffice for that residual bound.  Suppose adaptive clipping is inactive
and, for a deterministic \(R_K\),
\[
    \max_{s\le k<s+K}\mathbb E\norm{\bar g_k-h_k}_*^2\le R_K^2.
\]
Use \(\eta_k^y=\eta=\min\{1/(4L),K^{-1/2}\}\).  Then, up to the initial-gap transient,
\[
    \delta_{s+K}\lesssim K^{-1/4}+\frac{R_K}{\mu},
    \qquad \delta_k:=\mathbb E[f(y_k)-f^\star].
\]
In particular, under \Cref{lem:ema-tracking-error}, if
\(V_k\le\bar V_K\) almost surely for every queried index and
\(a_K(k+1)\ge1\) on the analyzed window, this gives
\[
    \delta_{s+K}\lesssim K^{-1/4}
    +\frac1\mu\left(
       \frac{L\bar V_K}{a_K}
       +\sigma_{\rm g}\sqrt{\frac{\kappa_{\rm mt}a_K}{B}}
    \right).
\]
For fixed \(\beta\), the lag factor can be replaced by
\(\beta/(1-\beta)\), and the late-window variance factor is comparable to
\(s_\infty(\beta)=(1-\beta)/(1+\beta)\).
\end{theorem}

\begin{proof}
The second-moment bounds of \Cref{lem:momentum-query-descent-penalty},
smoothness, and \(\eta\le1/(4L)\) give, pathwise before expectation,
\[
    f(y_{k+1})\le f(x_{k+1})
      -\frac\eta4\phi_{c_k}(\norm{h_k}_*)
      +\frac{23\eta}{4}\norm{\bar g_k-h_k}_*^2.
\]
The assumed coupling bound converts the gap and descent quantity to
\(y_k\).  The fixed threshold and local KL give
\(\psi_c(\Delta_k)=\mu^2\Delta_k^2\); Jensen's inequality then gives
\[
    \delta_{k+1}\le\delta_k-A\eta\delta_k^2
       +C\eta R_K^2+\frac{C_{\rm cpl}}K,
    \qquad A\asymp\mu^2.
\]
\Cref{lem:mukl-scalar-residual-recursion} yields the displayed rate and an
initial transient of order \((\mu^2\eta K)^{-1}\).  The EMA specialization
follows from its second-moment estimate. This conservative proof controls
the query displacement and tracking error directly.
\end{proof}

\begin{remark}[Local path speed and momentum tracking]
\label{rem:generic-momentum-not-improvement}
The path-speed bound covers the history used by the EMA. The estimate
separates the lag \(L\bar V_K/a_K\) and stochastic term proportional to
\(\sqrt{a_K/B}\). In the SCION-CE regime, clipped path length and bounded
branch displacement supply the full-history tracking bound below.
\end{remark}

\subsubsection{SCION-CE Cross-Entropy Proof}

For this analysis the local clock is \(k=0,\ldots,K-1\), with EMA reset
at \(k=0\), \(\alpha_k=k+1\), and \(\tau_k=1/(k+1)\).
The coupled estimate is used only after a fixed index \(k_{\rm b}\ge1\),
so its coefficients are nonsingular.  All local bounds, initial metric
bounds, and this fixed index are uniform over the considered horizons and
batch sizes.  Each horizon uses
one constant \(a_K\) throughout the run.

\begin{lemma}[A SCION route to EMA lag stability]
\label{lem:scion-ema-lag-route}
Assume local gradient Lipschitzness
\(\norm{\nabla f(x)-\nabla f(y)}_{\mathsf S,*}\le
L_{\rm LM}\norm{x-y}_{\mathsf S}\) on the queried segments and
\(\norm{d_k}_{\mathsf S}\le D_{\mathsf S}\).  Suppose
\[
    \tau_k\le\frac{T_\tau}{k+1},\qquad
    \eta_k^yc_k\le\frac{\eta_0c_0}{k+1}.
\]
Then, for a horizon-independent constant \(C_{\rm path}\),
\[
    \norm{x_{k+1}-x_k}_{\mathsf S}
    \le\frac{C_{\rm path}}{k+1}\quad(k\ge1),
\]
and the reset EMA satisfies the uniform pathwise estimate
\[
    \norm{b_k^{\rm mom}}_{\mathsf S,*}
    \le C L_{\rm LM}C_{\rm path}
        \min\left\{1,\frac1{a_K(k+1)}\right\}.
\]
In particular, on the final half-window, \(a_K\asymp K^{-1/3}\) gives
lag \(\cO(K^{-2/3})\), while \(a_K\asymp K^{-2/3}\) gives lag
\(\cO(K^{-1/3})\).
\end{lemma}

\begin{proof}
The identity
\(x_{k+1}-x_k=\eta_{k-1}^yq_{k-1}+\tau_kd_k\) and
\(\norm{q_{k-1}}_{\mathsf S}\le c_{k-1}\) give the path bound.
Gradient Lipschitzness consequently gives
\[
    \norm{h_t-h_k}_{\mathsf S,*}
    \le L_{\rm LM}C_{\rm path}
         \sum_{j=t}^{k-1}\frac1{j+2}.
\]
Writing \(a=a_K\) and \(\beta=1-a\), exchange the finite sums to obtain
\[
\begin{aligned}
    H_k&:=\sum_{t=0}^kw_{k,t}\sum_{j=t}^{k-1}\frac1{j+2}\\
       &=\frac1{1-\beta^{k+1}}
         \sum_{j=0}^{k-1}
         \frac{\beta^{k-j}(1-\beta^{j+1})}{j+2}.
\end{aligned}
\]
If \(a(k+1)\ge1\), split the last sum at \(j=k/2\).  On the recent
half, use \((j+2)^{-1}\le C/(k+1)\) and sum the geometric series.
On the old half, use \(1-\beta^{j+1}\le a(j+1)\); its sum is bounded
by \(C\exp(-a(k+1)/2)\le C/[a(k+1)]\).  The normalization is at least
\(1-e^{-1}\).  Thus \(H_k\le C/[a(k+1)]\).
If \(a(k+1)<1\), then \(w_{k,t}\le2/(k+1)\), and the uniform average
of the harmonic lag is at most one.  This gives \(H_k\le2\) and proves
the result, including the initial part of the EMA history.
\end{proof}

\begin{lemma}[EMA-compatible self-bounded CE noise]
\label{lem:ce-ema-compatible-noise}
Assume \Cref{ass:ce-residual-noise}, the martingale type-2 inequality of
\Cref{lem:ema-tracking-error}, and the path conditions of
\Cref{lem:scion-ema-lag-route}.  Suppose also that
\(\lvert f(x)-f(x')\rvert\le G_f\norm{x-x'}_{\mathsf S}\) on the
relevant local segments.  For \(a_K(k+1)\ge1\),
\[
\begin{aligned}
    \mathbb E\norm{\varepsilon_k^{\rm mom}}_{\mathsf S,*}^2
    &\le\frac{C\kappa_{\rm mt}}B\bigg[
       a_K\nu\,\mathbb E[f(x_{k+1})-f^\star]
       +a_K\sigma_\star^2\bigg]\\
    &\quad+\frac{C\kappa_{\rm mt}\nu G_fC_{\rm path}}{B(k+1)}.
\end{aligned}
\]
With \(n=k+1\), \(\delta_k=\mathbb E[f(y_k)-f^\star]\), and
\(e_k^{\rm tr}=\bar g_k-h_k\), it follows that
\begin{equation}
\label{eq:ce-ema-first-moment}
\begin{aligned}
    \mathbb E\norm{e_k^{\rm tr}}_{\mathsf S,*}
    &\le\frac{C L_{\rm LM}C_{\rm path}}{a_Kn}
       +\sqrt{\frac{C\kappa_{\rm mt}a_K\nu}{B}}\sqrt{\delta_k}
       +\sigma_\star\sqrt{\frac{C\kappa_{\rm mt}a_K}{B}}\\
    &\quad+\sqrt{
       \frac{C\kappa_{\rm mt}\nu G_f
          (C_{\rm path}+T_\tau D_{\mathsf S})}{Bn}}.
\end{aligned}
\end{equation}
These are unconditional moment estimates.  The variance path correction is
\(\cO(\nu/(BK))\) on the final half-window.
\end{lemma}

\begin{proof}
Martingale type-2 and the raw conditional variance bound give
\[
    \mathbb E\norm{\varepsilon_k^{\rm mom}}_{\mathsf S,*}^2
    \le\frac{\kappa_{\rm mt}}B\sum_{t=0}^kw_{k,t}^2
        \mathbb E[\nu(f(x_{t+1})-f^\star)+\sigma_\star^2].
\]
Since \(\max_tw_{k,t}\le2a_K\), replace one factor of \(w_{k,t}\)
by \(2a_K\).  Lipschitzness and the path bound imply
\[
    f(x_{t+1})-f^\star
    \le f(x_{k+1})-f^\star
        +G_fC_{\rm path}\sum_{j=t}^{k-1}\frac1{j+2}.
\]
Apply the harmonic-average estimate in the preceding proof.  Finally,
\(\mathbb E[f(x_{k+1})-f^\star]
\le\delta_k+G_fT_\tau D_{\mathsf S}/n\).
The triangle inequality, the lag bound, and Cauchy--Schwarz give
\eqref{eq:ce-ema-first-moment}.  A second-moment tracking bound follows
instead from \(\mathbb E\norm{e_k^{\rm tr}}_*^2
\le2\mathbb E\norm{b_k^{\rm mom}}_*^2
+2\mathbb E\norm{\varepsilon_k^{\rm mom}}_*^2\).
\end{proof}

\begin{theorem}[Scheduled shared momentum in the SCION-CE setting]
\label{thm:scheduled-momentum-llm-scion}
Consider the reset shared-momentum variant on the local clock specified
above.  Assume local \(\mu\)-KL, the conditions of
\Cref{lem:ce-ema-compatible-noise}, and the projected-anchor, trace, and
local-feasibility conditions of \Cref{ass:ce-coupled-lyapunov}, applied to
the shared query.  Adaptive clipping is inactive.  Assume the local objective
gaps and initial trace are bounded independently of \(K\) and \(B\), and use
\[
    \eta_k^y=\eta_0(k+1)^{-2/3},\qquad
    c_k=c_0(k+1)^{-1/3},\qquad
    \lambda:=\mu\eta_0c_0>1.
\]
Fix \(\lambda'\in(1,\lambda)\), and let
\(m_K=\max\{k_{\rm b},\lceil1/a_K\rceil\}\le K/2\), increasing the
fixed \(k_{\rm b}\) if necessary.  Then
\begin{equation}
\label{eq:scheduled-momentum-full-rate}
\begin{aligned}
    \delta_K\lesssim{}&K^{-1/3}+(a_KK)^{-\lambda'}
       +\frac{L_{\rm LM}C_{\rm path}}{\mu a_KK}\\
       &+\frac{\nu a_K}{\mu^2B}
       +\frac{\sigma_\star\sqrt{a_K}}{\mu\sqrt B}
       +\frac{\sqrt\nu}{\mu\sqrt{BK}}.
\end{aligned}
\end{equation}
The implicit constants are independent of \(K,a_K,B\), but may depend on
the fixed basin and geometry constants, \(\kappa_{\rm mt}\), and the
positive margins \(\lambda-\lambda'\) and \(\lambda'-1\).

In particular, for \(a_K\asymp K^{-1/3}\) and
\(\sigma_\star^2\le\nu f^\star\),
\[
    \delta_K\lesssim K^{-1/3}
       +\frac\nu{\mu^2B}K^{-1/3}
       +\frac{\sqrt{\nu f^\star}}{\mu\sqrt B}K^{-1/6}.
\]
Thus it suffices, up to constants and integer rounding, to take
\[
    K\asymp\varepsilon^{-3},\qquad
    B\asymp\max\left\{1,
       \frac\nu{\mu^2}\max\{1,f^\star\varepsilon^{-1}\}\right\},
\]
giving
\[
    T=KB=\tilde\cO\!\left(
       \varepsilon^{-3}
       +\frac\nu{\mu^2}
        (\varepsilon^{-3}+f^\star\varepsilon^{-4})\right).
\]

\end{theorem}

\begin{proof}
Use the predictable potential from the trace argument in
\Cref{app:telescoping-coupling}.  With \(\rho_k=\alpha_k^{-2}\), put
\[
    P_k:=f(y_k)-f^\star
       +\frac{\rho_k}{2\eta_z}\norm{d_k}_{D_k}^2
       -\Gamma\rho_k S_k,
    \qquad S_k=\operatorname{Tr}(D_k),
\]
where \(\Gamma\ge R_\infty^2/(2\eta_z)+2\eta_z\).  The trace and
displacement bounds give, for a fixed \(C_H\),
\[
    0\le f(y_k)-f^\star-P_k\le H_k,
    \qquad H_k=C_H(k+1)^{-1/2}.
\]
The same trace calculation applies to \(\bar g_k\), since both branches
use that vector and \(\ip{\bar g_k}{q_k}\le0\).  Retaining the remainder
\eqref{eq:momentum-coupling-remainder}, its one-step estimate is
\[
\begin{aligned}
    \mathbb EP_{k+1}
       &\le\mathbb EP_k+\eta_k^y\mathbb E\ip{h_k}{q_k}\\
       &\quad+\tau_k\mathbb E\ip{h_k-\bar g_k}{d_k}
       +C(k+1)^{-3/2}.
\end{aligned}
\]
Here the geometry-metric term is
\(\cO((\eta_k^yc_k)^2(k+1)^{1/2})=\cO((k+1)^{-3/2})\);
the trace coefficient drift has the same order and the ordinary smoothness
terms are \(\cO((k+1)^{-2})\).

For all \(r\ge0\),
\[
    \phi_c(r)\ge cr-\frac{c^2}{4}.
\]
Indeed, below the threshold this is \((r-c/2)^2\ge0\), and above it
the claim is immediate.  Also local smoothness and \(\mu\)-KL imply
\[
    \norm{h_k}_{\mathsf S,*}
    \ge\mu(f(y_k)-f^\star)-L_{\rm LM}\tau_kD_{\mathsf S}.
\]
Apply the first bound in \Cref{lem:momentum-query-descent-penalty} and
\eqref{eq:momentum-coupling-remainder}.  Since \(H_k\) decreases,
\(M_k:=\mathbb EP_k+H_k\) obeys \(M_k\ge\delta_k\ge0\) and
\[
\begin{aligned}
    M_{k+1}&\le\left(1-\frac\lambda n\right)M_k
       +C n^{-4/3}+C n^{-3/2}\\
       &\quad+\frac{C_e}{n}\mathbb E\norm{e_k^{\rm tr}}_{\mathsf S,*},
\end{aligned}
\]
where \(n=k+1\) and \(C_e=3\eta_0c_0+T_\tau D_{\mathsf S}\).  The trace shift costs
only \(\lambda H_k/n=\cO(n^{-3/2})\).  This is a linear clipped-drift
estimate throughout the local window.

For \(k\ge m_K\), insert \eqref{eq:ce-ema-first-moment} and use
\(\delta_k\le M_k\).  Absorb its square-root gap term by
\[
    U\sqrt{M_k}
    \le(\lambda-\lambda')M_k
       +\frac{U^2}{4(\lambda-\lambda')},
    \quad U=C_e\sqrt{C\kappa_{\rm mt}a_K\nu/B}.
\]
With constants depending only on the stated fixed quantities, this gives
\begin{equation}
\label{eq:momentum-linear-comparison}
\begin{aligned}
    M_{k+1}\le\left(1-\frac{\lambda'}n\right)M_k
       &+C n^{-4/3}+C n^{-3/2}
       +\frac{C L_{\rm LM}C_{\rm path}}{a_Kn^2}\\
       &+\frac{C a_K\nu/B}{n}
       +\frac{C\sigma_\star\sqrt{a_K/B}}{n}
       +\frac{C\sqrt{\nu/B}}{n^{3/2}}.
\end{aligned}
\end{equation}
The local gap bound gives a uniform bound on \(M_{m_K}\).  Increase the fixed \(k_{\rm b}\) so
that \(1-\lambda'/n\ge0\).  For \(j<K\),
\[
    \prod_{k=j+1}^{K-1}
       \left(1-\frac{\lambda'}{k+1}\right)
    \le\left(\frac{j+2}{K+1}\right)^{\lambda'}.
\]
Unrolling \eqref{eq:momentum-linear-comparison} therefore bounds the
initial term by \(C(a_KK)^{-\lambda'}\).  The lag sum is at most
\[
    \frac{C}{a_KK^{\lambda'}}
       \sum_{j=m_K}^{K-1}(j+1)^{\lambda'-2}
    \le\frac{C}{a_KK},
\]
because \(\lambda'>1\).  The other power sums give, respectively,
\(K^{-1/3}\), \(K^{-1/2}\), \(a_K\nu/B\),
\(\sigma_\star\sqrt{a_K/B}\), and \(\sqrt{\nu/(BK)}\).
This proves \eqref{eq:scheduled-momentum-full-rate}.  Its displayed
\(\mu\) factors follow by writing
\(C_e=(\eta_0c_0)(3+T_\tau D_{\mathsf S}/(\eta_0c_0))\) and
\(\lambda=\mu\eta_0c_0\); the remaining factors are included in the
stated constants.

For \(a_K\asymp K^{-1/3}\), the initial and lag terms are lower order
than \(K^{-1/3}\).  The path-noise term can be absorbed into the displayed
deterministic and multiplicative terms by Young's inequality.  Substituting
\(\sigma_\star^2\le\nu f^\star\) gives the asserted headline rate and
the batch choice.
\end{proof}

\begin{corollary}[A longer-memory SCION-CE schedule]
\label{cor:momentum-longer-memory}
Under the conditions of \Cref{thm:scheduled-momentum-llm-scion}, choose
\(a_K\asymp K^{-2/3}\).  Then
\[
    \delta_K\lesssim K^{-1/3}
       +\frac\nu{\mu^2B}K^{-2/3}
       +\frac{\sigma_\star}{\mu\sqrt B}K^{-1/3}.
\]
For fixed batch size and fixed problem constants, this is
\(\cO(K^{-1/3})\) with explicit reference loss, hence an
\(\tilde\cO(\varepsilon^{-3})\) token exponent.  This is a guarantee
for the shared-momentum variant under the stated local safeguards and
contraction condition.
\end{corollary}

\begin{proof}
In \eqref{eq:scheduled-momentum-full-rate}, the lag is now of order
\(K^{-1/3}\), and the warmup term is
\(K^{-\lambda'/3}=o(K^{-1/3})\).  The additive-noise term has the same
\(K^{-1/3}\) order, while the multiplicative term is \(K^{-2/3}\).
Finally,
\[
    \frac{\sqrt\nu}{\mu\sqrt{BK}}
    \le\frac12K^{-1/3}
       +\frac\nu{2\mu^2B}K^{-2/3}.
\]
This gives the result, with constants that retain the lag and contraction
margins.
\end{proof}

\begin{remark}[Warmup and EMA history]
\label{rem:momentum-window-scope}
The proof starts at \(m_K\asymp1/a_K\), retains its bounded initial gap,
and sums the lag forcing using \(\lambda>\lambda'>1\). The resulting
initial contribution is \(O((a_KK)^{-\lambda'})\).
A carried EMA with uniformly bounded initial state and normalization adds
\(C_{\rm init}e^{-a_K(k+1)}\) to the tracking bound. Its convolution in
\eqref{eq:momentum-linear-comparison} has the same
\(O((a_KK)^{-\lambda'})\) order, so the rates also hold for this
initialization, with uniform initial metric and local-gap bounds.
\end{remark}

For a matrix block whose current mini-batch gradient has rank at most \(r\),
the raw spectral oracle acts on a rank-\(r\) matrix. This gives the
factorization opportunity used by the practical raw-feedback variant.

\subsubsection{FW Safeguard: Feasibility and Descent}
\label{app:fw-averaging-variant}

An optional FW step preserves feasibility by averaging a query and a
feasible oracle atom. We establish feasibility and a perturbed descent
inequality for this update. The raw-step certificates apply on local
windows where the safeguard is inactive.

Let \(\cC=\{x:\norm{x}\le R_{\cC}\}\), with \(R_{\cC}>0\), be a
closed convex centered ball of the same norm whose dual is \(\norm{\cdot}_*\).
A product of symmetric SCION block balls has this form after normalizing
its block radii and using the resulting maximum block norm.  Fix
\(\eta>0\) and \(c>0\).  Given dual feedback \(w\), which may be a
stochastic gradient or an EMA estimate, define
\[
    a(w)\in\argmin_{a\in\cC}\ip{w}{a},
    \qquad
    m(w):=\min\{\norm{w}_*,c\},
    \qquad
    \lambda:=\frac{\eta m(w)}{R_{\cC}} .
\]
When \(\eta c\le R_{\cC}\), \(\lambda\le1\).  The FW safeguard update is
\[
    y^+=(1-\lambda)x+\lambda a(w),
    \qquad
    q_{\rm FW}:=\frac{y^+-x}{\eta}
    =
    \frac{m(w)}{R_{\cC}}\bigl(a(w)-x\bigr).
\]
The normalized FW safeguard corresponds to
\(R_{\cC}=1\), \(w=g_k\), \(m(w)=m_k\), and \(a(w)=s_k\).

\begin{lemma}[FW safeguard feasibility]
\label{lem:fw-safeguard-feasibility}
If \(x\in\cC\), \(a(w)\in\cC\), and \(\eta c\le R_{\cC}\), then
\(y^+=(1-\lambda)x+\lambda a(w)\in\cC\).
\end{lemma}

\begin{proof}
Since \(m(w)\le c\), the schedule condition gives
\(0\le\lambda=\eta m(w)/R_{\cC}\le1\).  The claim follows from convexity of
\(\cC\).
\end{proof}

\begin{assumption}[FW radius slack]
\label{ass:fw-radius-slack}
On a local FW-safeguard check, the queried point satisfies \(x\in(1-\rho)\cC\)
for some \(\rho\in(0,1]\).  Equivalently, the SCION radii are chosen with
slack around the analyzed local trajectory/reference point.
\end{assumption}

\begin{lemma}[FW slack converts the gap to the dual norm]
\label{lem:fw-gap-slack}
Under \Cref{ass:fw-radius-slack}, for every \(x\in(1-\rho)\cC\) and dual
vector \(g\),
\[
    G_{\cC}(x;g)
    :=
    \max_{a\in\cC}\ip{g}{x-a}
    \ge
    \rho R_{\cC}\norm{g}_* .
\]
\end{lemma}

\begin{proof}
For a centered norm ball of radius \(R_{\cC}\),
\[
    G_{\cC}(x;g)=\ip{g}{x}+R_{\cC}\norm{g}_* .
\]
The slack condition gives
\(\ip{g}{x}\ge-\norm{x}\norm{g}_*\ge-(1-\rho)R_{\cC}\norm{g}_*\).  The
block-product SCION case follows after normalizing the block radii and applying
the same gauge argument.
\end{proof}

\begin{lemma}[Perturbed clipped FW descent]
\label{lem:fw-perturbed-descent}
Let \(h,g\in\E\), \(e=g-h\), \(r=\norm{h}_*\), and
\(\delta=\norm{e}_*\).  Assume \(x\in(1-\rho)\cC\) and \(\eta c\le R_{\cC}\).
Let \(a(g)\in\argmin_{a\in\cC}\ip{g}{a}\) and define
\[
    q_{\cC,c}(x;g)
    :=
    \frac{\min\{\norm{g}_*,c\}}{R_{\cC}}\bigl(a(g)-x\bigr).
\]
Then
\[
    \ip{h}{q_{\cC,c}(x;g)}
    \le
    -\rho\,\phi_c(r)+C_\rho(r\delta+\delta^2),
    \qquad
    \norm{q_{\cC,c}(x;g)}^2
    \le
    C_{\cC}\bigl(\phi_c(r)+r\delta+\delta^2\bigr).
\]
\end{lemma}

\begin{proof}
By \Cref{lem:fw-gap-slack},
\[
    \ip{g}{q_{\cC,c}(x;g)}
    =
    -\frac{\min\{\norm{g}_*,c\}}{R_{\cC}}G_{\cC}(x;g)
    \le
    -\rho\min\{\norm{g}_*,c\}\norm{g}_* .
\]
Also \(\norm{a(g)-x}\le2R_{\cC}\), hence
\(\norm{q_{\cC,c}(x;g)}\le2\min\{\norm{g}_*,c\}\).  The same one-dimensional
perturbation calculation as in \Cref{lem:mukl-clipped-lmo-perturbation}, using
\(|\norm{g}_*-\norm{h}_*|\le\norm{e}_*\), gives the two displays.
\end{proof}

\begin{remark}[Feasibility and FW-gap descent]
\label{rem:fw-safeguard-scope}
\Cref{lem:fw-safeguard-feasibility,lem:fw-perturbed-descent} show that active
FW steps remain feasible and retain FW-gap descent under the stated radius
slack. The main SCION-CE certificate applies to the raw geometry steps on
its certified local window.
\end{remark}

\begin{remark}[Local coupling residual]
The scalar recursion above is closely related to the local \(\mu\)-KL recursion
in~\citet{islamov2026rolebatchsize}. We use it here only as a convergence
certificate for the diagonal-anchor clipped-LMO variant. The theorem carries the coupling residual explicitly. The coupled
Lyapunov proof below controls the signed interaction through the diagonal
anchor potential and clipped-LMO path bounds.
\end{remark}

\begin{remark}[Active clipping and local smoothness]
The conservative scalar result in \Cref{thm:mukl-rate} treats a local window
where \(\psi_{c_k}(\Delta_k)=\mu^2\Delta_k^2\).  The coupled analysis below
retains the clipped drift directly and controls the local quadratic-model
error through the stated smoothness bound.
\end{remark}

\section{Coupled Lyapunov Control of the Coupling Defect}
\label{app:telescoping-coupling}

We retain the signed coupling drift and cancel it against the adaptive
anchor. A predictable potential with one trace correction suffices. The
clipped-oracle estimate below controls both active and inactive clipping
through a global inequality for the clipped descent function.

\begin{assumption}[Local trajectory and metric compatibility]
\label{ass:telescoping-window}
Fix an index \(k_0\) independent of the terminal horizon, and put \(n=k+1\).
All constants in this assumption are uniform in the horizon and batch size.
There is a closed convex set \(\mathcal X\) on which
\(\Delta(x)=f(x)-f^\star\ge0\), the quadratic upper model has constant
\(L_{\rm up}\), the gradient is \(L_{\rm lip}\)-Lipschitz from the primal to
the dual norm, and
\[
 \mu\Delta(x)\le\norm{\nabla f(x)}_*\le G,\qquad
 \operatorname{diam}_{\norm{\cdot}}(\mathcal X)\le D_{\mathcal S},\qquad
 \operatorname{diam}_{\infty}(\mathcal X)\le R_\infty.
\]
The iterates \(y_k,z_k,x_{k+1},y_{k+1}\) lie in \(\mathcal X\) almost surely
for every \(k\ge k_0\) under consideration. With \(\mathcal F_k\) denoting
information before sampling at step \(k\), \(x_{k+1}\) is predictable and
\[
 \mathbb E_k g_k=h_k:=\nabla f(x_{k+1}),\qquad
 \mathbb E_k\norm{g_k-h_k}_*^2
 \le\frac{\nu\Delta(x_{k+1})+\sigma_\star^2}{B}.
\]
Run the actual updates of \Cref{alg:accelegrad3}, with
\(\alpha_k=n\), \(\tau_k=1/n\), fixed \(\eta_z>0\), positive diagonal
\(D_{k_0}\), and scalar clipping \(u_k=\theta_k g_k\),
\(0\le\theta_k\le1\). The anchor is projected onto \(\mathcal X\) in
\(D_{k+1}\). For \(0<r<1\), use
\[
 \eta_k^y=\eta_0 n^{-(1-r)},\qquad c_k=c_0n^{-r},\qquad
 q_k=\min\{\norm{g_k}_*,c_k\}s(g_k).
\]
Here \(s(g)\) is a measurable LMO on the primal unit ball. For
\(d_k=z_k-y_k\) and \(S_k=\operatorname{Tr}(D_k)\), assume
\begin{align}
 \tau_k\mathbb E_k\ip{g_k-u_k}{d_k}
   &\le C_{\rm clip}n^{-1-b},\quad b>0, \label{eq:revision-clip-bias}\\
 S_{k+1}&\le W_T n^{3/2},\qquad
 \norm{q_k}_{D_{k+1}}^2\le W_q c_k^2n^{3/2}. \label{eq:revision-path-width}
\end{align}
The last bounds are pathwise. When adaptive clipping is inactive,
\(C_{\rm clip}=0\), and \(b\) imposes no restriction.
\end{assumption}

The trajectory conditions hold almost surely under the sampling law.
Projection enforces anchor feasibility, and the geometry iterates satisfy
the stated local slack. When the raw anchor remains in \(\mathcal X\),
projection is the identity. The schedule retains its clock from the fixed
entry index.

\begin{lemma}[Projected anchor comparison]
\label{lem:projected-anchor-comparison}
Under \Cref{ass:telescoping-window}, \(\norm{d_k}\le D_{\mathcal S}\),
\(\norm{d_k}_\infty\le R_\infty\), and
\[
 \norm{d_{k+1}}_{D_{k+1}}^2\le
 \norm{(1-\tau_k)d_k-\eta_k^yq_k-\eta_z nD_{k+1}^{-1}u_k}_{D_{k+1}}^2.
\]
\end{lemma}
\begin{proof}
The diameter bounds use membership of both branches in \(\mathcal X\).
Metric projection cannot increase the distance to
\(y_{k+1}\in\mathcal X\). Subtracting this comparator from the unprojected
anchor gives the vector in the display.
\end{proof}

\begin{lemma}[Adaptive clipping bias]
\label{lem:clipping-recovery}
If \(\mathbb E_k\norm{g_k-u_k}_*\le W_{\rm clip}n^{-b}\), then
\eqref{eq:revision-clip-bias} holds with
\(C_{\rm clip}=D_{\mathcal S}W_{\rm clip}\). Moreover
\(\ip{u_k}{q_k}\le0\).
\end{lemma}
\begin{proof}
Use duality, \(\tau_k=1/n\), and the diameter bound. Scalar clipping gives
\(\ip{u_k}{q_k}=-\theta_k\min\{\norm{g_k}_*,c_k\}\norm{g_k}_*\le0\).
\end{proof}

For the SCION-CE rate in \Cref{thm:main-scion-ce-rate}, we assume
\begin{equation}
 \mathbb E_k\norm{g_k-u_k}_{\mathsf S,*}
 \le W_{\rm clip}(k+1)^{-1/3}.
 \label{eq:scion-ce-clipping-tail}
\end{equation}
Here \(W_{\rm clip}\) is fixed independently of \(K,B\), and the bound holds
throughout the analyzed window. By \Cref{lem:clipping-recovery}, it gives
\eqref{eq:revision-clip-bias} with \(b=1/3\) and
\(C_{\rm clip}=D_{\mathcal S}W_{\rm clip}\).

\begin{lemma}[AdaGrad trace increment]
\label{lem:adagrad-trace-increment}
The update \(D_{k+1}^2=D_k^2+n^2\operatorname{diag}(u_k^2)\) satisfies
\[
 n^2\norm{u_k}_{D_{k+1}^{-1}}^2\le2(S_{k+1}-S_k).
\]
\end{lemma}
\begin{proof}
For \(a\ge b>0\), \((a-b)/\sqrt a\le2(\sqrt a-\sqrt b)\).
Apply this coordinatewise to the squared diagonal entries and sum.
\end{proof}

\begin{lemma}[Adaptive clipping implies trace growth]
\label{lem:adaptive-clipping-trace-growth}
For an accumulator initialized by \(D_0=\delta I\) in \(N\) parameter
coordinates, set \(a_i(k)=\sum_{t=0}^k(t+1)^2u_{t,i}^2\), and
\(d_{\rm eff}(k)=(\sum_i\sqrt{a_i(k)})^2/\sum_i a_i(k)\), taking zero if
the denominator vanishes. If \(\norm{u_t}_2\le G_{\rm ad}\), then
\[
 S_{k+1}\le\delta N+G_{\rm ad}\sqrt{d_{\rm eff}(k)}(k+1)^{3/2},
 \qquad d_{\rm eff}(k)\le N.
\]
A fixed initial accumulator at \(k_0\) adds its finite trace to this bound.
\end{lemma}
\begin{proof}
Use \(\sqrt{\delta^2+a_i}\le\delta+\sqrt{a_i}\) and
\(\sum_{t=0}^k(t+1)^2\le(k+1)^3\). Cauchy--Schwarz gives
\(d_{\rm eff}\le N\).
\end{proof}

\begin{lemma}[SCION oracle width is trace-controlled]
\label{lem:scion-width-trace}
Use the product ball with input radius \(C_{\rm in}\) in
\(1\to{\rm RMS}\), auxiliary radii \(C_{\rm sp}\) in
\({\rm RMS}\to{\rm RMS}\), and output radius \(C_\infty/d\) in
\(1\to\infty\). For an input block of height \(d\), auxiliary block
\(m\times n\), and output hidden width \(d\), the corresponding entry
bounds are
\[
 R_{\rm in}=\sqrt d C_{\rm in},\qquad
 R_{\rm sp}=C_{\rm sp}\sqrt{m/n},\qquad
 R_{\rm out}=C_\infty/d.
\]
Include any other blocks' entry bounds in \(R_{\mathsf S}=\max R_{\rm block}\).
For the sign-input variant of \Cref{rem:scion-smoothness-geometry}, use
\(R_{\rm in}=C_{\rm in}\).
For every atom in this product ball and every diagonal \(D\succeq0\),
\[
 \norm{s}_D^2\le R_{\mathsf S}^2\operatorname{Tr}(D),\qquad
 \omega(D):=\sup_{\norm{s}_{\mathsf S}\le1}\norm{s}_D^2
 \le R_{\mathsf S}^2\operatorname{Tr}(D).
\]
Thus \eqref{eq:revision-path-width} follows with
\(W_q=R_{\mathsf S}^2W_T\).
\end{lemma}
\begin{proof}
The input-column constraint bounds each entry by \(\sqrt d C_{\rm in}\);
the input sign constraint bounds it by \(C_{\rm in}\).
The auxiliary Euclidean operator radius is \(C_{\rm sp}\sqrt{m/n}\), which
bounds each entry; the output norm is the largest absolute entry. Sum
\(D_i s_i^2\le D_iR_{\mathsf S}^2\) over all coordinates. The product norm is
the maximum of the radius-normalized block norms; its dual is the sum of
the corresponding radius-weighted dual norms.
\end{proof}

\begin{lemma}[Width of an incoherent spectral atom]
\label{lem:spectral-incoherent-width}
For a spectral block choose the canonical partial polar LMO
\(s=-RUV^\top\), where the columns of \(U,V\) are the singular vectors for
nonzero singular values of its gradient. If its algebraic rank is \(r\) and
\[
 \max_i\norm{U_{i,:}}_2^2\le\mu_Ur/m,\qquad
 \max_j\norm{V_{j,:}}_2^2\le\mu_Vr/n,
\]
then \(\norm{s}_D^2\le R^2\mu_U\mu_Vr^2\operatorname{Tr}(D)/(mn)\).
Independently of incoherence, every spectral atom satisfies
\[
 \norm{s}_D^2\le R^2\min\left\{
 \sum_i\max_jD_{ij},\ \sum_j\max_iD_{ij}\right\}.
\]
\end{lemma}
\begin{proof}
Cauchy--Schwarz bounds each entry of \(UV^\top\) by
\(\sqrt{\mu_U\mu_V}r/\sqrt{mn}\). The second claim follows because every row
and column of an operator-norm-unit matrix has squared Euclidean norm at
most one; sum the weighted squares by rows or by columns.
\end{proof}

\begin{remark}[Spectral path refinements]
\label{rem:spectral-width-rate-constant}
\label{rem:spectral-width-not-rank-one}
Incoherence improves the actual path constant \(W_q\) for the canonical
partial polar selection. Its algebraic rank and singular-vector coherence
determine the refined trace factor. The supremum width \(\omega(D)\)
retains the uniform ball bound, and the sharper path estimate enters
through \(W_q\) in the rate constant.
\end{remark}

\begin{remark}[Trace control of anchor forcing]
\label{rem:trace-growth-vs-pointwise}
\label{rem:weight-decay-diagonal-persistence}
The trace increment pays for the self-normalized anchor forcing,
including newly active coordinates. Adaptive clipping supplies the trace
certificate, while the geometry-width bound controls the selected LMO path.
\end{remark}

\begin{lemma}[One-step Lyapunov cancellation]
\label{lem:one-step-lyapunov-cancellation}
For \(n\ge2\), put \(\rho_k=n^{-2}\),
\(\beta_k=\rho_k/(2\eta_z)\), and
\(\lambda_k=1/[2\eta_zn^2(1-\tau_k)]\). Then
\begin{align*}
 \tau_k\ip{u_k}{d_k}+\lambda_k\norm{d_{k+1}}_{D_{k+1}}^2
 &\le\beta_k\norm{d_k}_{D_{k+1}}^2
 +\frac{(\eta_k^y)^2}{2\eta_zn(1-\tau_k)}\norm{q_k}_{D_{k+1}}^2\\
 &\quad+\frac{\eta_z}{2(1-\tau_k)}\norm{u_k}_{D_{k+1}^{-1}}^2.
\end{align*}
\end{lemma}
\begin{proof}
Expand the squared norm in \Cref{lem:projected-anchor-comparison}.
Multiplication by \(\lambda_k\) cancels \(\tau_k\ip{u_k}{d_k}\).
The remaining cross term is
\(\eta_k^y\ip{u_k}{q_k}/[n(1-\tau_k)]\le0\).
For the other two vectors use
\[
 \norm{(1-\tau_k)d_k-\eta_k^yq_k}_{D_{k+1}}^2
 \le(1-\tau_k)\norm{d_k}_{D_{k+1}}^2
       +(\eta_k^y)^2\norm{q_k}_{D_{k+1}}^2/\tau_k.
\]
This gives the claimed coefficients.
\end{proof}

\begin{lemma}[Power clipping controls the path]
\label{lem:power-clipping-path}
For every \(0<r<1\) in \Cref{ass:telescoping-window},
\[
 \frac{(\eta_k^y)^2}{2\eta_zn(1-\tau_k)}\norm{q_k}_{D_{k+1}}^2
 \le \frac{W_q\eta_0^2c_0^2}{\eta_z}n^{-3/2},\qquad n\ge2.
\]
\end{lemma}
\begin{proof}
Insert \eqref{eq:revision-path-width},
\(\eta_k^yc_k=\eta_0c_0/n\), and \(1/(1-\tau_k)\le2\).
\end{proof}

\begin{proposition}[Predictable coupled potential]
\label{prop:coupled-one-step-recursion}
\label{lem:trace-augmented-lyapunov-recursion}
Choose \(\Gamma\ge R_\infty^2/(2\eta_z)+2\eta_z\) and define
\[
 P_k=\Delta(y_k)+\beta_k\norm{d_k}_{D_k}^2-\Gamma\rho_k S_k.
\]
This is \(\mathcal F_k\)-measurable, and
\(P_k\le\Delta(y_k)\le P_k+\Gamma W_Tn^{-1/2}\). Furthermore,
\begin{align}
 \mathbb E_kP_{k+1}
 &\le P_k+\eta_k^y\mathbb E_k\ip{h_k}{q_k}
       +C_Tn^{-3/2}+C_Sn^{-2}+C_{\rm clip}n^{-1-b},
       \label{eq:revision-potential-recursion}\\
 C_T&=W_q\eta_0^2c_0^2/\eta_z+2\Gamma W_T,\qquad
 C_S=(L_{\rm up}/2+L_{\rm lip})D_{\mathcal S}^2
                     +(L_{\rm up}/2)\eta_0^2c_0^2. \nonumber
\end{align}
\end{proposition}
\begin{proof}
Since \(\norm{d_k}_{D_k}^2\le R_\infty^2S_k\), the comparison with the gap
follows. Upper smoothness, followed by gradient Lipschitzness, gives
\[
 f(x_{k+1})-f(y_k)
 \le\tau_k\ip{h_k}{d_k}
       +(L_{\rm up}/2+L_{\rm lip})\tau_k^2D_{\mathcal S}^2.
\]
Apply the upper model again to the geometry step, adding
\(\eta_k^y\ip{h_k}{q_k}+(L_{\rm up}/2)(\eta_k^yc_k)^2\).
Conditional unbiasedness replaces \(\tau_k\ip{h_k}{d_k}\) by
\(\tau_k\mathbb E_k\ip{u_k}{d_k}\) plus
\eqref{eq:revision-clip-bias}. Add the cancellation lemma, using
\(\beta_{k+1}\le\lambda_k\). The metric change is bounded by
\[
 \beta_k\norm{d_k}_{D_{k+1}}^2
 \le\beta_k\norm{d_k}_{D_k}^2
   +\frac{R_\infty^2}{2\eta_z}\rho_k(S_{k+1}-S_k).
\]
The anchor term is at most
\(2\eta_z\rho_k(S_{k+1}-S_k)\) by the trace-increment lemma. Both are
absorbed by \(-\Gamma\rho_k(S_{k+1}-S_k)\). The remaining trace drift is
\[
 \Gamma(\rho_k-\rho_{k+1})S_{k+1}
 \le 2\Gamma W_Tn^{-3/2}.
\]
The path lemma completes the predictable-potential recursion.
\end{proof}

\begin{lemma}[Global clipped descent]
\label{lem:revision-global-clipped-descent}
Let \(\phi_c(t)=\min\{t^2,ct\}\). For arbitrary \(h,g\),
\[
 \ip{h}{q_c(g)}\le-\phi_c(\norm{h}_*)+3c\norm{g-h}_*
 \le-c\norm{h}_*+c^2/4+3c\norm{g-h}_*.
\]
Under \Cref{ass:telescoping-window}, this implies
\[
 \mathbb E_k\ip{h_k}{q_k}
 \le-\frac{\mu c_k}{2}\Delta(x_{k+1})+\frac{c_k^2}{4}
       +c_k\left(\frac{9\nu}{2\mu B}+\frac{3\sigma_\star}{\sqrt B}\right).
\]
\end{lemma}
\begin{proof}
The function \(\phi_c\) is globally \(2c\)-Lipschitz on \([0,\infty)\).
Use \(\ip{g}{q_c(g)}=-\phi_c(\norm{g}_*)\), duality, and
\(\norm{q_c(g)}\le c\). The inequality
\(\phi_c(t)\ge ct-c^2/4\) follows by completing a square on \(t\le c\)
and directly on \(t\ge c\). Finally use conditional Cauchy--Schwarz,
KL, and
\(3\sqrt{\nu t/B}\le\mu t/2+9\nu/(2\mu B)\).
\end{proof}

\begin{lemma}[Signed linear comparison]
\label{lem:lyapunov-barrier-induction}
Suppose a real sequence \(v_n\) obeys
\(v_{n+1}\le(1-\lambda/n)v_n+Cn^{-1-p}\) for integers
\(n\ge n_0\ge\lambda\), where \(\lambda>p>0\). Then
\[
 v_n\le An^{-p},\qquad
 A=\max\{n_0^p(v_{n_0})_+,C/(\lambda-p)\}.
\]
\end{lemma}
\begin{proof}
Induct using nonnegativity of \(1-\lambda/n\) and
\((n+1)^{-p}\ge n^{-p}-pn^{-p-1}\). This induction applies to signed
sequences because the recurrence coefficient is nonnegative.
\end{proof}

\begin{corollary}[Comparison with a stochastic floor]
\label{lem:lyapunov-multiplicative-barrier-induction}
The preceding result applied to \(v_n=m_n-H\) bounds any sequence satisfying
\(m_{n+1}-H\le(1-\lambda/n)(m_n-H)+Cn^{-1-p}\).
The initial positive excess over \(H\) determines \(A\).
\end{corollary}

\begin{theorem}[Power-clipped local last-iterate bound]
\label{thm:power-clipped-last-iterate}
Under \Cref{ass:telescoping-window}, set
\[
 H=\frac{9\nu}{\mu^2B}+\frac{6\sigma_\star}{\mu\sqrt B},\quad
 \lambda=\frac{\mu\eta_0c_0}{2},\quad
 p=\min\{r,1/2,b\}.
\]
Omit \(b\) from the minimum if \(C_{\rm clip}=0\). If \(\lambda>p\),
enlarge the fixed entry index so \(n_0=k_0+1\ge\max\{2,\lambda\}\). Then
\[
 \mathbb E\Delta(y_K)\le
 H+A(K+1)^{-p}+\Gamma W_T(K+1)^{-1/2},\qquad K\ge k_0,
\]
where, with \(m_{k_0}=\mathbb EP_{k_0}\), one valid choice is
\[
 A=\max\left\{n_0^p(m_{k_0}-H)_+,\
 \frac{\eta_0c_0^2/4+C_T+C_S+\lambda GD_{\mathcal S}+C_{\rm clip}}
      {\lambda-p}\right\}.
\]
In particular \(r=1/3\), \(b\ge1/3\), and \(\lambda>1/3\) give
\(\mathbb E\Delta(y_K)=O(K^{-1/3}+\nu/(\mu^2B)
+\sigma_\star/(\mu\sqrt B))\).
\end{theorem}
\begin{proof}
The gradient bound on the segment gives
\(\Delta(x_{k+1})\ge\Delta(y_k)-GD_{\mathcal S}/n\ge P_k-GD_{\mathcal S}/n\).
Taking total expectations in \eqref{eq:revision-potential-recursion} and
inserting clipped descent therefore yields, with \(m_k=\mathbb EP_k\),
\begin{align*}
 m_{k+1}-H
 &\le(1-\lambda/n)(m_k-H)+\frac{\eta_0c_0^2}{4}n^{-1-r}
       +C_Tn^{-3/2}\\
 &\quad+(C_S+\lambda GD_{\mathcal S})n^{-2}
       +C_{\rm clip}n^{-1-b}.
\end{align*}
Each remainder is bounded by its coefficient times \(n^{-1-p}\).
Use the signed comparison lemma and then the potential-to-gap bound.
\end{proof}

\begin{corollary}[Balanced raw-feedback schedule]
\label{cor:revision-balanced-raw}
Under the same assumptions, choose
\(\eta_k^y=\eta_0(k+1)^{-1/2}\), \(c_k=c_0(k+1)^{-1/2}\),
\(\lambda>1/2\), and either inactive adaptive clipping or \(b\ge1/2\).
Then the raw-feedback transient improves to \(O(K^{-1/2})\), with the same
floor \(H\).
\end{corollary}
\begin{proof}
Take \(r=p=1/2\) in \Cref{thm:power-clipped-last-iterate}.
\end{proof}

\begin{remark}[Constants in the local certificate]
\label{rem:telescoping-what-remains}
The local bound retains the entry potential, the contraction margin
\(\lambda-p\), the derivative constants, and the trace and geometry widths.
Fixing these quantities gives the stated iteration and sample exponents.
\end{remark}

\subsection{Scheduled Anchor Scale and Branch Compatibility}
\label{app:scheduled-anchor-scale}

This subsection gives an exponent balance for a scheduled unprojected
anchor under an explicit self-normalized forcing bound. The main local
rate uses the projected-anchor conditions in
\Cref{ass:telescoping-window}.

Consider the scheduled-anchor variant
\[
    z_{k+1}
    =
    z_k
    -
    \nu_{z,k}\alpha_kD_{k+1}^{-1}u_k,
    \qquad
    \nu_{z,k}=\nu_{z,0}(k+1)^{-p}.
\]
The geometry branch remains unchanged:
\[
    q_k=m_ks_k,
    \qquad
    m_k=\min\{\norm{g_k}_{\mathsf S,*},c_k\},
    \qquad
    s_k\in\operatorname{lmo}_{\norm{\cdot}_{\mathsf S}}(g_k).
\]

\begin{lemma}[Compatibility of the two feedback directions]
\label{lem:scion-branch-compatibility}
Let \(\cC_{\mathsf S}\) be the centrally symmetric SCION unit ball and let
\(s(g)\in\argmin_{s\in\cC_{\mathsf S}}\ip{g}{s}\).  If
\(q=m\,s(g)\) with \(m\ge0\), then \(\ip{g}{q}\le0\).  Moreover, if the
adaptive feedback is scalar-clipped, \(u=\rho g\) for some \(\rho\in[0,1]\),
then
\[
    \ip{u}{q}\le0 .
\]
\end{lemma}

\begin{proof}
Central symmetry gives
\[
    \ip{g}{s(g)}
    =
    -\max_{s\in\cC_{\mathsf S}}\ip{g}{s}
    =
    -\norm{g}_{\mathsf S,*}.
\]
Thus \(\ip{g}{q}=-m\norm{g}_{\mathsf S,*}\le0\), and
\(\ip{u}{q}=\rho\ip{g}{q}\le0\).
\end{proof}

For the SCION product geometry, this lemma applies to input-column or input-sign,
output-sign, and auxiliary spectral oracles alike.  Because the adaptive
feedback in \Cref{alg:accelegrad3} is scalar-clipped before entering the
diagonal accumulator, it preserves the feedback direction used by the
geometry oracle.  Hence the positive term \((\ip{u_k}{q_k})_+\) in
\Cref{lem:one-step-lyapunov-cancellation} vanishes on the aligned local window.

\begin{lemma}[Exponent balance for a scheduled \(z\)-scale]
\label{lem:scheduled-z-exponent-balance}
Assume \(\alpha_k\asymp k\),
\(\eta_k^y\asymp k^{-2/3}\), \(c_k\asymp k^{-1/3}\),
\(\omega_k\lesssim k^{3/2}\), and
\(\nu_{z,k}\asymp k^{-p}\).  In the scheduled-anchor analogue of
\Cref{lem:one-step-lyapunov-cancellation}, the clipped-geometry path term is
\[
    \frac{(\eta_k^y)^2}{\nu_{z,k}\alpha_k}
    \norm{q_k}_{D_{k+1}}^2
    =
    \cO(k^{-3/2+p}).
\]
Thus the displayed upper-bound exponent meets the \(k^{-4/3}\) residual
budget when \(p\le1/6\), giving a sufficient exponent condition.
\end{lemma}

\begin{proof}
The same cancellation identity holds with
\[
    \lambda_k
    =
    \frac{1}{2\nu_{z,k}\alpha_k^2(1-\tau_k)}.
\]
By SCION power clipping,
\[
    \norm{q_k}_{D_{k+1}}^2
    \le c_k^2\omega_k
    \lesssim
    k^{-2/3}k^{3/2}
    =
    k^{5/6}.
\]
Multiplying by
\((\eta_k^y)^2/(\nu_{z,k}\alpha_k)\asymp k^{-4/3+p-1}\) gives
\(k^{-3/2+p}\).
\end{proof}

\begin{lemma}[Damped displacement from a self-normalized anchor]
\label{lem:scheduled-z-damped-displacement}
Assume the schedules in \Cref{lem:scheduled-z-exponent-balance},
\(\tau_k\asymp(k+1)^{-1}\) with \(0\le\tau_k\le1\), and
\[
    \norm{\alpha_kD_{k+1}^{-1}u_k}
    \le
    A_z(k+1)^{-1/2},
    \qquad
    \norm{q_k}\le c_k .
\]
Then the scheduled-anchor recursion
\[
    d_{k+1}
    =
    (1-\tau_k)d_k
    -
    \nu_{z,k}\alpha_kD_{k+1}^{-1}u_k
    -
    \eta_k^yq_k
\]
satisfies
\[
    \norm{d_k}
    \le
    C_d\bigl(1+(k+1)^{1/2-p}\bigr).
\]
In particular, \(p=1/6\) gives \(\norm{d_k}=\cO(k^{1/3})\).
\end{lemma}

\begin{proof}
Since \(\tau_k\asymp(k+1)^{-1}\), there are constants \(C_\tau,\gamma>0\) such
that, for \(j<k\),
\[
    \prod_{t=j+1}^{k}(1-\tau_t)
    \le
    C_\tau\left(\frac{j+1}{k+1}\right)^\gamma .
\]
Unrolling the recursion gives
\[
\begin{aligned}
    \norm{d_k}
    &\le
    C_\tau(k+1)^{-\gamma}\norm{d_0}
    \\
    &\quad+
    C_\tau
    \sum_{j<k}
    \left(\frac{j+1}{k+1}\right)^\gamma
    \left(
        \nu_{z,j}\norm{\alpha_jD_{j+1}^{-1}u_j}
        +
        \eta_j^y\norm{q_j}
    \right).
\end{aligned}
\]
The geometry term is bounded by
\[
    C(k+1)^{-\gamma}
    \sum_{j<k}(j+1)^{\gamma-1}
    =
    \cO(1),
\]
because \(\eta_j^y\norm{q_j}\le \eta_j^yc_j\asymp(j+1)^{-1}\).  The adaptive
term is bounded by
\[
    C(k+1)^{-\gamma}
    \sum_{j<k}
    (j+1)^{\gamma-p-1/2}
    =
    \begin{cases}
      \cO((k+1)^{1/2-p}),&p<\gamma+1/2,\\
      \cO((k+1)^{-\gamma}\log(k+2)),&p=\gamma+1/2,\\
      \cO((k+1)^{-\gamma}),&p>\gamma+1/2.
    \end{cases}
\]
which proves the claim.
\end{proof}

\begin{corollary}[The balanced scheduled-anchor exponent]
\label{cor:balanced-scheduled-anchor-exponent}
Under the assumptions of
\Cref{lem:scheduled-z-exponent-balance,lem:scheduled-z-damped-displacement}, the
choice \(p=1/6\), i.e. \(\nu_{z,k}\asymp k^{-1/6}\), is the unique exponent
in \(0\le p\le1/2\) for which the supplied worst-case upper powers
simultaneously place
\[
    \frac{(\eta_k^y)^2}{\nu_{z,k}\alpha_k}
    \norm{q_k}_{D_{k+1}}^2,
    \qquad
    \tau_k^2\norm{d_k}^2,
    \qquad
    \eta_k^y\tau_k\norm{d_k}
\]
at the \(k^{-4/3}\) residual scale.
\end{corollary}

\begin{proof}
By \Cref{lem:scheduled-z-exponent-balance}, the geometry-path term is
\(\cO(k^{-3/2+p})\), whose upper power meets \(k^{-4/3}\) when \(p\le1/6\).  By
\Cref{lem:scheduled-z-damped-displacement},
\(\norm{d_k}=\cO(k^{1/2-p})\).  Hence
\[
    \tau_k^2\norm{d_k}^2
    =
    \cO(k^{-1-2p}),
    \qquad
    \eta_k^y\tau_k\norm{d_k}
    =
    \cO(k^{-7/6-p}).
\]
Both displayed upper powers meet \(k^{-4/3}\) when \(p\ge1/6\).  Thus \(p=1/6\) is the
balanced exponent.
\end{proof}

\begin{remark}[Scheduled-anchor exponent balance]
\label{rem:scheduled-anchor-caveat}
Under the displayed forcing premise, \(p=1/6\) places the geometry-path
and branch-displacement upper estimates at the \(k^{-4/3}\) residual scale.
The compatibility lemma supplies the favorable feedback angle. The
projected-anchor analysis in \Cref{ass:telescoping-window} controls the
weighted branch distance directly through the predictable trace potential.
\end{remark}

\section{Cross-Entropy Self-Bounded Noise: Supporting Derivation}
\label{app:ce-self-bounded-skeleton}

This section records the abstract CE noise substitution and its two local-rate
consequences. The conservative comparison uses a fixed threshold above
the local true-gradient bound.
The improved result applies the global clipped-descent theorem directly and
uses the global clipped-drift inequality. Throughout, \(\nu\) is an abstract noise
constant; the SCION specialization is
\(\nu_{\rm LM}=\kappa_{\mathsf S}A_{\rm LM}^2/2\).

\subsection{Local Neural-Network Conditions}

Let \(f_i(x)=\ell_{\rm ce}(h_x(a_i),y_i)\) and
\(f(x)=n^{-1}\sum_i f_i(x)\).  The parameter norm is
\(\norm{\cdot}_{\mathsf S}\), with dual \(\norm{\cdot}_{\mathsf S,*}\).
Local smoothness and gradient comparisons are used only along segments
contained in the region of their derivative bounds.

\begin{assumption}[Bounded SCION basin and stable components]
\label{ass:ce-scion-basin}
Token inputs are one-hot, with untied input \(1\to{\rm RMS}\) radius
\(C_{\rm in}\), or the sign-input geometry of
\Cref{rem:scion-smoothness-geometry};
auxiliary blocks have specified \({\rm RMS}\to{\rm RMS}\) radii, and the
linear output head has entrywise radius \(C_\infty/d\).  The final hidden vector is RMS-normalized,
normalization denominators are bounded below by
\(\varepsilon_{\rm rms}>0\), and coordinatewise gains are bounded.
Activations and all other components have the local derivative bounds
needed for the specified architecture.  Their dimension and depth dependence
is retained in the constants below.
\end{assumption}

\begin{assumption}[Local logit Jacobian and loss smoothness]
\label{ass:ce-local-smooth}
There are finite constants \(A_{\rm sb},L_{\rm sb}\) such that, for every
example and \(x\in\cS\),
\[
    \operatorname{osc}\!\left(Dh_x(a_i)[u]\right)
       \le A_{\rm sb}\norm{u}_{\mathsf S}.
\]
The per-example gradients are \(L_{\rm sb}\)-Lipschitz in the SCION
primal/dual norms on every admissible segment.  In particular,
\[
    f_i(x+u)\le f_i(x)+\ip{\nabla f_i(x)}{u}
                         +\frac{L_{\rm sb}}2\norm{u}_{\mathsf S}^2.
\]
\end{assumption}

\begin{remark}[How component bounds are used]
The Jacobian bound proves the pointwise self-bounding statement below.  Under
\Cref{ass:llm-logit-derivatives}, one may set
\[
    A_{\rm sb}=A_{\rm LM},
    \qquad
    L_{\rm sb}=A_{\rm LM}^2/4+2H_{\rm LM}.
\]
The Hessian decomposition in \Cref{prop:llm-ce-scion-smooth} verifies both
the upper model and gradient Lipschitzness.  Component radii and stable
normalization determine these derivatives for the specified architecture.
\end{remark}

\subsection{Self-Bounded Mini-Batch Noise}

\begin{lemma}[Per-example self-bounding]
\label{lem:ce-per-example-self-bound}
Under the Jacobian bound in \Cref{ass:ce-local-smooth},
\[
    \norm{\nabla f_i(x)}_{\mathsf S,*}^2
       \le\frac{A_{\rm sb}^2}{2}f_i(x),
       \qquad x\in\cS .
\]
\end{lemma}

\begin{proof}
For \(p=\operatorname{softmax}(h_x(a_i))\), the chain rule gives
\[
    \left|\ip{\nabla f_i(x)}{u}\right|
    \le(1-p_{y_i})\operatorname{osc}(Dh_x(a_i)[u])
    \le A_{\rm sb}(1-p_{y_i})\norm{u}_{\mathsf S}.
\]
Take the dual norm and use \(2(1-p)^2\le-\log p\), as proved in
\Cref{lem:llm-per-token-self-bound}.
\end{proof}

\begin{assumption}[Mini-batch type/variance in the SCION dual norm]
\label{ass:ce-minibatch-type}
An average of \(B\) independent sampled example gradients is unbiased and
satisfies
\[
    \mathbb E\norm{g_B(x)-\nabla f(x)}_{\mathsf S,*}^2
       \le\frac{\kappa_{\mathsf S}}B
              \mathbb E_i\norm{\nabla f_i(x)}_{\mathsf S,*}^2 .
\]
The type constant includes all geometric and distributional dependence.
If a batch contains dependent tokens, this condition must hold for the
claimed effective batch size.
\end{assumption}

\begin{lemma}[Self-bounded cross-entropy stochastic noise]
\label{lem:ce-self-bounded-noise}
Under \Cref{ass:ce-local-smooth,ass:ce-minibatch-type},
\[
    \mathbb E\norm{g_B(x)-\nabla f(x)}_{\mathsf S,*}^2
       \le\frac{\nu}{B}\bigl(\Delta(x)+f^\star\bigr),
    \qquad
    \nu:=\frac{\kappa_{\mathsf S}A_{\rm sb}^2}{2},
    \qquad
    \Delta(x):=f(x)-f^\star.
\]
\end{lemma}

\begin{proof}
Insert \Cref{lem:ce-per-example-self-bound} into the type inequality and
average \(f_i(x)\).  The result is \(\nu f(x)/B\), and
\(f(x)=\Delta(x)+f^\star\).
\end{proof}

\begin{proposition}[A sufficient SCION-CE specialization]
\label{prop:ce-structural-certificate}
Fix a finite-dimensional SCION product norm, with positive block radii,
\(N\) scalar coordinates, and a bounded closed convex set \(\mathcal X\).
On \(\mathcal X\), suppose every per-example logit map has the uniform
first- and second-derivative bounds of
\Cref{ass:llm-logit-derivatives}, with constants \(A,H\), and suppose
\[
 0\le f^\star\le f(x),\qquad
 \mu(f(x)-f^\star)\le\norm{\nabla f(x)}_{\mathsf S,*},
 \qquad x\in\mathcal X.
\]
At every query, sample \(B\) examples independently, conditionally on the
past, from the distribution defining \(f\). All constants and a starting
index \(k_0\) are fixed independently of \(K,B\). Run the updates of
\Cref{alg:accelegrad3}, initializing both branches in \(\mathcal X\),
with a positive diagonal metric satisfying
\(\operatorname{Tr}(D_{k_0})\le S_{\rm init}\). Project the adaptive anchor
onto \(\mathcal X\), and assume the raw geometry iterates remain in
\(\mathcal X\) almost surely throughout the analyzed window.

Define the finite norm-equivalence constants
\[
 a_{\mathsf S}:=\sup_{g\ne0}
       \frac{\norm{g}_{\mathsf S,*}}{\norm{g}_2},\qquad
 b_{\mathsf S}:=\sup_{g\ne0}
       \frac{\norm{g}_2}{\norm{g}_{\mathsf S,*}},\qquad
 \kappa_{\rm eq}:=a_{\mathsf S}^2b_{\mathsf S}^2.
\]
Choose \(G_{\rm ad}\ge b_{\mathsf S}A\). Then the noise, clipping, trace,
and width conditions of \Cref{ass:telescoping-window} follow with
\[
\begin{aligned}
 G&=A,& L_{\rm up}&=A^2/4+H,& L_{\rm lip}&=A^2/4+2H,\\
 \nu&=\kappa_{\rm eq}A^2/2,&
 \sigma_\star^2&=\nu f^\star,& C_{\rm clip}&=0,\\
 W_T&=S_{\rm init}+b_{\mathsf S}A\sqrt N,&
 W_q&=R_{\mathsf S}^2W_T,&
 R_{\mathsf S}&:=\sup_{\norm{s}_{\mathsf S}\le1}\norm{s}_\infty.
\end{aligned}
\]
The block entry radii in \Cref{lem:scion-width-trace} give an explicit
\(R_{\mathsf S}\). With \(\alpha_k=k+1\), \(\tau_k=(k+1)^{-1}\), fixed
\(\eta_z>0\), and
\[
 \eta_k^y=\eta_0(k+1)^{-(1-r)},\qquad
 c_k=c_0(k+1)^{-r},\qquad
 r\in\{1/3,1/2\},\qquad \mu\eta_0c_0/2>r,
\]
\Cref{thm:power-clipped-last-iterate} therefore yields
\[
 \mathbb E[f(y_K)-f^\star]
 \le \frac{9\nu}{\mu^2B}
      +\frac{6\sqrt{\nu f^\star}}{\mu\sqrt B}
      +O((K+1)^{-r}).
\]
The same norm-equivalence argument supplies a martingale type-2 factor
\(\kappa_{\rm mt}\le\kappa_{\rm eq}\); a reset normalized shared EMA
also satisfies the displayed gradient, inactive-clipping, and trace bounds
when its entire history lies in \(\mathcal X\). Its rate additionally uses
the schedule and full-history conditions of
\Cref{thm:scheduled-momentum-llm-scion}.
\end{proposition}

\begin{proof}
For a sample with true-label probability \(p_y\), the Jacobian bound gives
\(\norm{\nabla f_i(x)}_{\mathsf S,*}\le A(1-p_y)\le A\).
Since \(2(1-p_y)^2\le-\log p_y=f_i(x)\), it also gives
\(\norm{\nabla f_i(x)}_{\mathsf S,*}^2\le A^2f_i(x)/2\).
These are the pointwise inequalities of
\Cref{lem:llm-per-token-self-bound}.
Averaging bounds \(\norm{\nabla f(x)}_{\mathsf S,*}\) and
\(\norm{g_B(x)}_{\mathsf S,*}\) by \(A\).
\Cref{prop:llm-ce-scion-smooth} gives the stated two smoothness constants.
In particular, KL implies the uniform gap bound
\[
 0\le f(x)-f^\star\le A/\mu\qquad(x\in\mathcal X),
\]
which supplies uniform initial and warmup gap bounds.

For independent sample gradients \(Z_1,\ldots,Z_B\) at a predictable query,
Euclidean variance additivity and norm equivalence give, conditionally on
the past,
\[
\begin{aligned}
 \mathbb E\left\|B^{-1}\sum_{j=1}^B(Z_j-\mathbb EZ_j)
          \right\|_{\mathsf S,*}^2
 &\le\frac{a_{\mathsf S}^2}{B}
               \mathbb E\norm{Z_1-\mathbb EZ_1}_2^2\\
 &\le\frac{a_{\mathsf S}^2b_{\mathsf S}^2}{B}
               \mathbb E\norm{Z_1}_{\mathsf S,*}^2
 \le\frac{\nu}{B}f(x).
\end{aligned}
\]
Unbiasedness follows from the sampling rule. Since
\(f(x)=f(x)-f^\star+f^\star\), this is the required residual-noise bound.
For square-integrable martingale differences \(\xi_t\), Euclidean
orthogonality similarly gives
\[
 \mathbb E\Big\|\sum_t\xi_t\Big\|_{\mathsf S,*}^2
 \le a_{\mathsf S}^2\sum_t\mathbb E\norm{\xi_t}_2^2
 \le\kappa_{\rm eq}\sum_t\mathbb E\norm{\xi_t}_{\mathsf S,*}^2.
\]
These finite constants retain the dimension dependence of the norm equivalence.

The sample-gradient bound implies
\(\norm{g_k}_2\le b_{\mathsf S}A\), so adaptive clipping is inactive.
For \(n=k+1\), the diagonal update, the inequality
\(\sqrt{x+y}\le\sqrt x+\sqrt y\), and Cauchy--Schwarz imply
\[
\begin{aligned}
 \operatorname{Tr}(D_{k+1})
 &\le S_{\rm init}
      +\sqrt{N\sum_{t=k_0}^{k}(t+1)^2\norm{g_t}_2^2}\\
 &\le S_{\rm init}+b_{\mathsf S}A\sqrt N\,n^{3/2}
 \le W_Tn^{3/2}.
\end{aligned}
\]
Every selected norm-unit atom satisfies \(|s_i|\le R_{\mathsf S}\), hence
\[
 \norm{q_k}_{D_{k+1}}^2
 \le c_k^2R_{\mathsf S}^2\operatorname{Tr}(D_{k+1})
 \le W_qc_k^2n^{3/2}.
\]
A normalized reset EMA is a convex combination of the sample gradients,
so the same pointwise bound and trace calculation apply to that feedback.
Finally, boundedness of \(\mathcal X\) supplies both diameter constants;
projection supplies anchor feasibility, and convexity supplies query
feasibility. The assumed raw geometry feasibility supplies the remaining
trajectory condition. All premises of
\Cref{thm:power-clipped-last-iterate} now hold after increasing the fixed
entry index if needed to make \(k_0+1\ge\max\{2,\mu\eta_0c_0/2\}\).
Because adaptive clipping is inactive and \(r\le1/2\), its exponent is \(p=r\),
which proves the displayed rate.
\end{proof}

Thus the derivative and sampling assumptions verify the noise and trace
conditions, and the local KL and trajectory premises complete the
certificate.

\begin{remark}[Logit oscillation and CE curvature]
\label{rem:ce-logit-oscillation}
Cross entropy obeys
\[
    D_{\ell_{\rm ce}}(h+\delta,h)
       \le\frac18\operatorname{osc}(\delta)^2.
\]
Integrating the logit Hessian variance bound proves this inequality. Combined
with the local logit derivative bounds, it gives the parameter-space
smoothness constants in \Cref{prop:llm-ce-scion-smooth}.
\end{remark}

\subsection{Local \texorpdfstring{\(\mu\)}{mu}-KL Recursions with
Self-Bounded Noise}

\begin{assumption}[Self-bounded fixed-batch residual]
\label{ass:ce-residual-noise}
With \(h_k=\nabla f(x_{k+1})\), \(e_k=g_k-h_k\), and conditioning on the
history before the query gradient is sampled,
\[
    \mathbb E_k e_k=0,
    \qquad
    \mathbb E_k\norm{e_k}_{\mathsf S,*}^2
       \le\frac{\nu}{B}\bigl(f(x_{k+1})-f^\star\bigr)
                          +\frac{\sigma_\star^2}{B}.
\]
The direct CE bound permits the choice \(\sigma_\star^2=\nu f^\star\);
a smaller value may be used if separately certified.
\end{assumption}

\begin{assumption}[Local \(\mu\)-KL window]
\label{ass:ce-mukl-window}
All relevant iterates and comparison segments remain in a basin with
nonnegative gaps \(f(x)-f^\star\), bounded gradients and local gaps, and
locally Lipschitz gradients in the SCION primal/dual norms.  On this basin,
\[
    \norm{\nabla f(x)}_{\mathsf S,*}\ge\mu\bigl(f(x)-f^\star\bigr).
\]
The clipping conditions needed for the conservative and coupled proofs
are stated separately below.
\end{assumption}

\begin{lemma}[Conservative one-step recursion with self-bounded noise]
\label{lem:ce-one-step-self-bounded}
Assume \Cref{ass:ce-residual-noise,ass:ce-mukl-window}.  For this conservative
recursion, choose \(u_k=g_k\) and a fixed threshold
\[
    c_k\equiv c\ge G_{\cS},\qquad
    G_{\cS}:=\sup_{x\in\cS}\norm{\nabla f(x)}_{\mathsf S,*}<\infty,
\]
uniformly in \(K\). Use a constant step
\(\eta\le\theta_{\rm orc}/L\), as in
\Cref{thm:mukl-fixed-batch-recursion}.  Then
\[
\begin{aligned}
    \delta_{k+1}
    &\le \delta_k-A\eta\delta_k^2
          +\frac{C\eta\nu}{B}\delta_k
          +\frac{C\eta\sigma_\star^2}{B}
          +C_{\rm alg}\eta^2+r_k^{\rm cpl},
\end{aligned}
\]
where \(\delta_k=\mathbb E[f(y_k)-f^\star]\), \(A\asymp\mu^2\), and
\(r_k^{\rm cpl}\) includes the remaining query-to-\(y\) conversion.
\end{lemma}

\begin{proof}
The fixed gradient bound gives \(\norm{h_k}_{\mathsf S,*}\le G_{\cS}\le c\)
and, by local KL at \(y_k\), \(\mu\Delta_k\le G_{\cS}\le c\).
Thus \(\phi_c(\norm{h_k}_{\mathsf S,*})=\norm{h_k}_{\mathsf S,*}^2\).
The perturbation and Young inequalities in
\Cref{thm:mukl-fixed-batch-recursion} absorb the gradient-noise cross term
into a fixed fraction of this descent and a constant multiple of
\(\mathbb E_k\norm{e_k}_{\mathsf S,*}^2\).  Substitute
\Cref{ass:ce-residual-noise}.  The derived identity \(\psi_c(\Delta_k)=\mu^2\Delta_k^2\) supplies \(A\eta\Delta_k^2\); the query conversion
is included in \(r_k^{\rm cpl}\).  Take expectations and use
\(\mathbb E\Delta_k^2\ge\delta_k^2\).
\end{proof}

\begin{theorem}[Conservative rate with bounded coupling]
\label{thm:ce-current-coupling-rate}
Suppose \Cref{lem:ce-one-step-self-bounded} holds, the scalar recursion is in
its stable regime \(C\eta\nu/B\le1\), and
\[
    \max_{0\le k<K}r_k^{\rm cpl}\le C_{\rm cpl}/K.
\]
With local and initial-gap constants fixed,
\[
    \delta_K
       \le\cO\!\left(\frac1{\eta K}+\sqrt\eta
              +\frac1{\sqrt{\eta K}}
              +\frac{\nu}{\mu^2B}
              +\frac{\sigma_\star}{\mu\sqrt B}\right).
\]
Consequently, \(\eta\asymp K^{-1/2}\) yields
\[
    \delta_K
       \le\cO\!\left(K^{-1/4}
              +\frac{\nu}{\mu^2B}
              +\frac{\sigma_\star}{\mu\sqrt B}\right).
\]
The hidden transient constants may depend on \(\mu\).
\end{theorem}

\begin{proof}
Apply \Cref{lem:mukl-scalar-multiplicative-recursion} with
\[
    p=A\eta,\qquad q=C\eta\nu/B,\qquad
    B_{\rm rec}=C\eta\sigma_\star^2/B+C_{\rm alg}\eta^2+C_{\rm cpl}/K.
\]
The ratio \(q/p\) gives \(\nu/(\mu^2B)\), and the additive noise gives
\(\sigma_\star/(\mu\sqrt B)\).  The remaining fixed-point and initial-gap
terms have the displayed dependence on \(\eta\) and \(K\).
\end{proof}

\begin{assumption}[Power-clipped coupled-Lyapunov regime]
\label{ass:ce-coupled-lyapunov}
The local window satisfies \Cref{ass:telescoping-window}, including its
bounded convex certificate set, projected-anchor comparison, and adaptive
trace and geometry-width bounds. Choose a fixed adaptive threshold as in
\Cref{prop:ce-structural-certificate}, so that clipping on that branch is
inactive. For \(r\in\{1/3,1/2\}\), use
\[
    \eta_k^y=\eta_0(k+1)^{-(1-r)},\qquad
    c_k=c_0(k+1)^{-r},\qquad
    \lambda:=\frac{\mu\eta_0c_0}{2}>r.
\]
The initial index and local constants satisfy the uniformity conditions of
\Cref{thm:power-clipped-last-iterate}.
\end{assumption}

The local sample-gradient bound in \Cref{lem:llm-gradient-bound-trace}
supplies the inactive adaptive threshold. The broader power-clipped theorem
also permits an adaptive-clipping residual satisfying
\Cref{ass:telescoping-window}.

\begin{theorem}[Self-bounded coupled local rate]
\label{thm:ce-target-rate}
Under
\Cref{ass:ce-residual-noise,ass:ce-mukl-window,ass:ce-coupled-lyapunov},
the safeguarded diagonal-anchor algorithm satisfies
\[
    \delta_K\le\cO\!\left(K^{-r}
        +\frac{\nu}{\mu^2B}+\frac{\sigma_\star}{\mu\sqrt B}\right),
    \qquad r\in\{1/3,1/2\}.
\]
The constants retain the initial potential and the local derivative, trace,
and width bounds. The same result holds for raw updates satisfying these
local feasibility and displacement conditions, for which the safeguards
are inactive.
\end{theorem}

\begin{proof}
Apply \Cref{thm:power-clipped-last-iterate} with the variance bound in
\Cref{ass:ce-residual-noise}. Global clipped descent and the predictable
trace potential give a signed linear recursion with coefficient
\(1-\lambda/(k+1)\), residual \(O((k+1)^{-1-r})\), and floor
\[
    H=\frac{9\nu}{\mu^2B}+\frac{6\sigma_\star}{\mu\sqrt B}.
\]
Since \(\lambda>r\), signed comparison gives \(O(K^{-r})\) decay.
The potential-to-gap correction is \(O(K^{-1/2})\).
\end{proof}

\begin{corollary}[Batch choices with explicit reference loss]
\label{cor:ce-batch-choice}
With the local and initial constants fixed, the preceding bound is
\(O(\varepsilon)\) for
\[
    K\asymp\varepsilon^{-1/r},\qquad
    B\gtrsim\max\!\left\{1,\frac{\nu}{\mu^2\varepsilon},
                          \frac{\sigma_\star^2}{\mu^2\varepsilon^2}\right\}.
\]
Thus, with integer batch sizes, a sufficient sample budget is
\[
    T=KB=\tilde\cO\!\left(\varepsilon^{-1/r}
          +\frac{\nu}{\mu^2}\varepsilon^{-(1+1/r)}
          +\frac{\sigma_\star^2}{\mu^2}\varepsilon^{-(2+1/r)}\right).
\]
For direct CE noise, set \(\sigma_\star^2=\nu f^\star\). The \(r=1/3\)
schedule gives \Cref{cor:main-token-budget}, with exponents \(3,4,5\)
for the baseline, multiplicative, and additive terms. Balanced clipping
\(r=1/2\) improves these exponents to \(2,3,4\), respectively.
The constants retain the basin and contraction
parameters.
\end{corollary}

\section{Additional numerical results and details}
\subsection{Experimental Results on Convex Smooth Matrix Regression}
\label{app:convex-smooth-matrix}

We include additional experiments on a convex smooth matrix regression problem,
which is the setting in which accelerated rates are provable. We consider
\begin{equation}
    \min_{X \in \mathbb{R}^{d \times r}}
    f(X)
    :=
    \frac{1}{2}\|AX-B\|_F^2 ,
\end{equation}
where \(A \in \mathbb{R}^{n \times d}\), \(X \in \mathbb{R}^{d \times r}\), and
\(B \in \mathbb{R}^{n \times r}\). The matrix \(A\) is sampled with independent
standard Gaussian entries, and \(B\) is generated from a target matrix
\(X_{\mathrm{true}}\) with additive Gaussian noise. We use
\(n=200\), \(d=50\), \(r=10\), noise standard deviation \(10^{-1}\), and
initialize from \(X_0=0\). The reference solution \(X^\star\) is computed by
least squares.

For each value of \(\rho \in \{1,10,100\}\), the diameter parameter is chosen as
a multiple of the distance between the initialization and the solution. More
precisely, \(\rho\) denotes the ratio between the projection radius \(D/2\) and
the distance from \(X_0\) to \(X^\star\). Therefore, when \(\rho=1\), the solution
lies on the boundary of the feasible set, while for larger values of \(\rho\),
the solution lies strictly inside the feasible set. In all cases, the projected
feasible set contains \(X^\star\). Since \(D\) enters the adaptive stepsize,
varying \(\rho\) tests the sensitivity of the methods to the diameter estimate. For \ours, we use the spectral-norm
constrained geometry. We report the averaged-iterate residual
\begin{equation}
    f(\bar X_t)-f(X^\star).
\end{equation}

\begin{figure}[t]
    \centering
    \includegraphics[width=\linewidth]{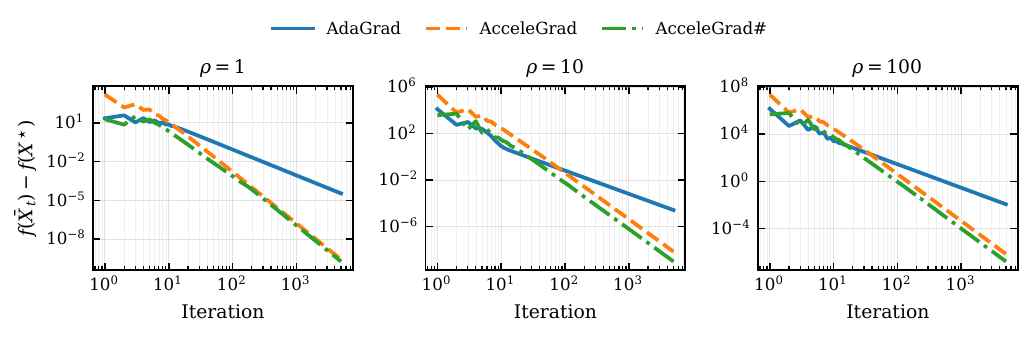}
    \caption{
    Averaged-iterate objective residuals on the convex smooth matrix regression
    problem for \(\rho \in \{1,10,100\}\). AcceleGrad and \ours exhibit
    similar empirical rates, while \ours reaches a lower residual and
    AdaGrad converges more slowly.
    }
    \label{fig:matrix-scalar-avg-grid}
\end{figure}

The results show that AcceleGrad and \ours have comparable slopes across
the three values of \(\rho\), indicating similar empirical convergence rates.
\ours achieves lower residuals throughout. AdaGrad exhibits a slower rate, as expected
for the non-accelerated baseline.

\subsection{Additional Results on Low-Rank Directions}
\label{app:low-rank-directions}
\begin{figure}[t]
    \centering
    \includegraphics[width=0.4\linewidth]{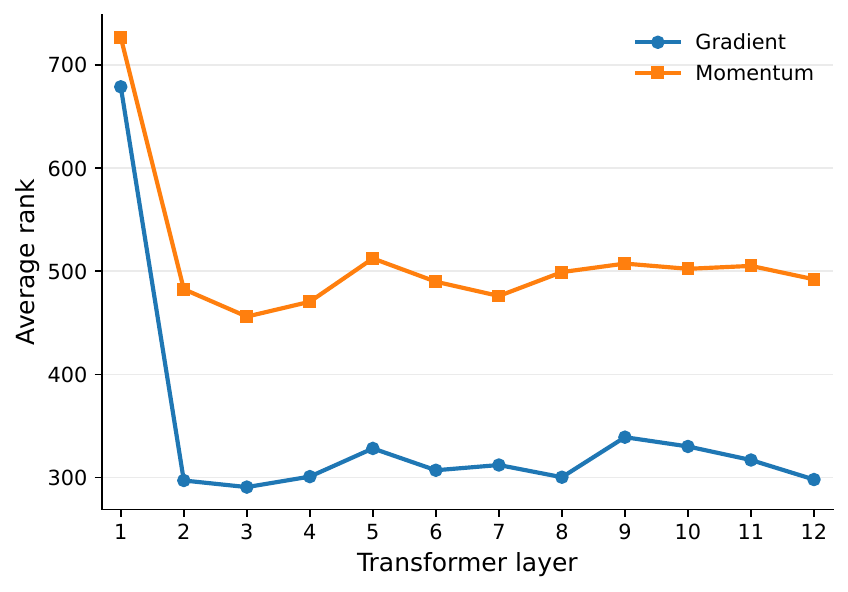}
    \caption{\ours enables lower-rank directions by directly employing gradients.}
    \label{fig:low-rank-directions-gpt}
\end{figure}

We include additional results on the low-rank directions experiment.
We consider a 12-layer transformer architecture with GPT-2 configuration trained on the FineWeb dataset for language modeling.
We compute the per-layer average rank of the updates across the training trajectory. 
The results are shown in~\Cref{fig:low-rank-directions-gpt}.
The raw gradients used by \ours have lower average rank across all layers than the momentum-smoothed directions used by the uSCION baseline, with the largest gaps in deeper layers.
This supports the low-rank polar-computation route: avoiding momentum accumulation can make the spectral direction cheaper to orthogonalize.

\subsection{Hyperparameters}
\label{app:hyperparameters}
Details of the experimental setups are provided below.
Experiments are implemented in Python using PyTorch and run on a single NVIDIA GH200 GPU for CIFAR-10 and $4 \times$ NVIDIA GH200 GPUs for language modeling experiments.
The best configuration of each method is reported.
For notational simplicity, the $2D$ parameter is absorbed into the base learning rate \(\eta_0\).
The tuning of the radii $\rho$ for each layer type for LMO-based methods and of the learning rate for all methods follow the protocol of~\citep{clippedscion}.

\begin{table}[t]
\centering
\caption{Hyperparameters used for the CIFAR-10 experiments.}
\label{tab:airbench-hyperparameters}
\setlength{\tabcolsep}{7pt}
\renewcommand{\arraystretch}{1.15}
\begin{tabular}{l|c|c|c|c|c}
\toprule
\textbf{Hyperparameter}
& \textbf{Adam}
& \textbf{Muon}
& \textbf{uSCION}
& \textbf{\ours}
& \textbf{AcceleGrad} \\
\midrule
Dataset
& \multicolumn{5}{c}{CIFAR-10} \\
Block widths
& \multicolumn{5}{c}{\((64,256,256)\)} \\
Activation
& \multicolumn{5}{c}{GELU} \\
Batch size
& \multicolumn{5}{c}{2000} \\
Epochs
& \multicolumn{5}{c}{30} \\
\midrule
Schedule
& \multicolumn{3}{c|}{linear decay}
& \multicolumn{2}{c}{adaptive} \\

Learning rate
& \(10^{-3}\)
& \(0.9\)
& \(0.05\)
& \multicolumn{2}{c}{-} \\
Base rate \(\eta_0\)
& \multicolumn{3}{c|}{-}
& \(0.002\)
& \(5.0\) \\
\midrule
Momentum
& -
& \(0.6\)
& \(0.6\)
& \multicolumn{2}{c}{-}\\

Averaging parameter $\alpha$
& \(0.9\)
& \(0.9\)
& -
& \multicolumn{2}{c}{-}\\

\midrule

Radii
& \multicolumn{2}{c|}{-}
& \multicolumn{2}{c|}{\(1/8/128\)}
& - \\
\bottomrule
\end{tabular}
\end{table}

\begin{table}[t]
\centering
\caption{Hyperparameters used for the GPT language modeling experiments.}
\label{tab:gpt-hyperparameters}
\setlength{\tabcolsep}{4.6pt}
\renewcommand{\arraystretch}{1.15}
\begin{tabular}{l|c|c|c|c|c}
\toprule
\textbf{Hyperparameter}
& \textbf{Adam}
& \textbf{Muon}
& \textbf{uSCION}
& \textbf{\ours}
& \textbf{AcceleGrad} \\
\midrule
Layers
& \multicolumn{5}{c}{3} \\
Number of heads
& \multicolumn{5}{c}{10} \\
Head dimension
& \multicolumn{5}{c}{128} \\
Number of parameters
& \multicolumn{5}{c}{123.3M} \\
Activation
& \multicolumn{5}{c}{\(\sqrt{2}\operatorname{ReLU}(x)^2\)} \\
Vocabulary size
& \multicolumn{5}{c}{50304} \\
Dataset
& \multicolumn{5}{c}{FineWeb} \\
Batch size
& \multicolumn{5}{c}{512} \\
Block size
& \multicolumn{5}{c}{1024} \\
Iterations
& \multicolumn{5}{c}{10100} \\
\midrule
Learning rate
& \(1.8\cdot 10^{-3}\)
& \(3.6\cdot 10^{-3}\)
& \(3.6\cdot 10^{-4}\)
& \multicolumn{2}{c}{-} \\
Base rate \(\eta_0\)
& \multicolumn{3}{c|}{-}
& \(3.6\cdot 10^{-4}\)
& \(3\cdot 10^{-3}\) \\
\midrule
Averaging parameter $\alpha$
& -
& \multicolumn{2}{c|}{\(0.1\)}
& -
& - \\
$\beta_1/\beta_2$
& \(0.9/0.95\)
& \multicolumn{2}{c|}{-}
& -
& -\\

Clipping threshold
& -
& \multicolumn{2}{c|}{-}
& 1
& - \\
\midrule
Muon stepsize multiplier\textsuperscript{*}
& -
& \(0.1\)
& -
& \multicolumn{2}{c}{-}\\

\midrule
Radii
& \multicolumn{2}{c|}{-}
& \multicolumn{2}{c|}{\(-/50/3000\)}
& - \\
\bottomrule
\end{tabular}

\vspace{0.4em}
\begin{minipage}{0.97\linewidth}
\footnotesize
\textsuperscript{*}Muon uses Adam for the first and last layer. The reported Muon stepsize multiplier is applied to the intermediary layers.
\end{minipage}
\end{table}

\end{document}